\ifdefined\XeTeXversion\else\pdfoutput=1\fi
\documentclass{article}
\usepackage{graphicx,booktabs,amsmath,amssymb,amsthm,microtype}
\PassOptionsToPackage{hyphens}{url}
\usepackage{hyperref}
\usepackage[preprint]{icml2027}
\hypersetup{pdfsubject={},pdfkeywords={selective prediction, reasoning, calibration}}

\newcommand{\AuthorZhong}{Haitian Zhong}
\newcommand{\AuthorXu}{Ziyang Xu}
\newcommand{\AffiliationZGC}{Zhongguancun Academy}
\newcommand{\AffiliationCASIA}{New Laboratory of Pattern Recognition (NLPR), MAIS, Institute of Automation, Chinese Academy of Sciences (CASIA)}
\newcommand{\AffiliationCUHK}{Department of Mathematics, The Chinese University of Hong Kong (CUHK)}

\usepackage{iftex}
\ifXeTeX
  \usepackage{fontspec}
\else
  \usepackage[T1]{fontenc}
\fi
\newcommand{\nCells}{6}
\newcommand{\wiki}{+0.02007}
\newcommand{\excess}{+0.00007}
\newcommand{\guard}{+0.02}
\newcommand{\selAt}{\texttt{sel@80\%}}
\newcommand{\modelNames}{Qwen3.5-9B and Gemma-4-12B-it}
\newcommand{\nGrade}{400}
\newcommand{\nMath}{1000}
\newcommand{\nOlympiad}{1000}
\newcommand{\valN}{0.9146}
\newcommand{\valO}{0.7625}
\newcommand{\valP}{0.1550}
\newcommand{\valQ}{0.2555}
\newcommand{\valR}{0.7129}
\newcommand{\valS}{0.8058}
\newcommand{\valT}{0.0067}
\newcommand{\valU}{0.9099}
\newcommand{\valV}{0.8156}
\newcommand{\valW}{0.1198}
\newcommand{\valX}{0.1896}
\newcommand{\valY}{0.7695}
\newcommand{\valZ}{0.8543}
\newcommand{\valAA}{0.8650}
\newcommand{\valAB}{0.8531}
\newcommand{\valAC}{0.0934}
\newcommand{\valAD}{0.1305}
\newcommand{\valAE}{0.8102}
\newcommand{\valAF}{0.8877}
\newcommand{\valAG}{0.8651}
\newcommand{\valAH}{0.6625}
\newcommand{\valAI}{0.2556}
\newcommand{\valAJ}{0.2135}
\newcommand{\valAK}{0.6090}
\newcommand{\valAL}{0.7121}
\newcommand{\valAM}{-0.0616}
\newcommand{\valAN}{-0.0970}
\newcommand{\valAO}{-0.0294}
\newcommand{\valAP}{0.9315}
\newcommand{\valAQ}{0.8187}
\newcommand{\valAR}{0.1313}
\newcommand{\valAS}{0.2170}
\newcommand{\valAT}{0.7906}
\newcommand{\valAU}{0.8439}
\newcommand{\valAV}{7.4e-05}
\newcommand{\valAW}{0.9228}
\newcommand{\valAX}{0.8862}
\newcommand{\valAY}{0.0739}
\newcommand{\valAZ}{0.0978}
\newcommand{\valBA}{0.8624}
\newcommand{\valBB}{0.9064}
\newcommand{\valBC}{0.9060}
\newcommand{\valBD}{0.8275}
\newcommand{\valBE}{0.0865}
\newcommand{\valBF}{0.1522}
\newcommand{\valBG}{0.7998}
\newcommand{\valBH}{0.8521}
\newcommand{\valBI}{0.9098}
\newcommand{\valBJ}{0.6963}
\newcommand{\valBK}{0.2159}
\newcommand{\valBL}{0.2658}
\newcommand{\valBM}{0.6635}
\newcommand{\valBN}{0.7271}
\newcommand{\valBO}{-0.0574}
\newcommand{\valBP}{-0.0722}
\newcommand{\valBQ}{-0.0455}
\newcommand{\valBR}{0.8956}
\newcommand{\valBS}{0.8213}
\newcommand{\valBT}{0.1621}
\newcommand{\valBU}{0.2000}
\newcommand{\valBV}{0.7932}
\newcommand{\valBW}{0.8462}
\newcommand{\valBX}{0.0059}
\newcommand{\valBY}{0.8928}
\newcommand{\valBZ}{0.8812}
\newcommand{\valCA}{0.0724}
\newcommand{\valCB}{0.0472}
\newcommand{\valCC}{0.8570}
\newcommand{\valCD}{0.9019}
\newcommand{\valCE}{0.8824}
\newcommand{\valCF}{0.7987}
\newcommand{\valCG}{0.0977}
\newcommand{\valCH}{0.1479}
\newcommand{\valCI}{0.7696}
\newcommand{\valCJ}{0.8251}
\newcommand{\valCK}{0.8880}
\newcommand{\valCL}{0.6125}
\newcommand{\valCM}{0.2993}
\newcommand{\valCN}{0.2730}
\newcommand{\valCO}{0.5783}
\newcommand{\valCP}{0.6456}
\newcommand{\valCQ}{-0.0897}
\newcommand{\valCR}{-0.1103}
\newcommand{\valCS}{-0.0702}
\newcommand{\valCT}{0.9486}
\newcommand{\valCU}{0.9250}
\newcommand{\valCV}{0.0530}
\newcommand{\valCW}{0.1001}
\newcommand{\valCX}{0.8908}
\newcommand{\valCY}{0.9491}
\newcommand{\valCZ}{0.3713}
\newcommand{\valDA}{0.9598}
\newcommand{\valDB}{0.9031}
\newcommand{\valDC}{0.0607}
\newcommand{\valDD}{0.1460}
\newcommand{\valDE}{0.8658}
\newcommand{\valDF}{0.9309}
\newcommand{\valDG}{0.8634}
\newcommand{\valDH}{0.5969}
\newcommand{\valDI}{0.2025}
\newcommand{\valDJ}{0.2404}
\newcommand{\valDK}{0.5423}
\newcommand{\valDL}{0.6492}
\newcommand{\valDM}{0.8617}
\newcommand{\valDN}{0.8469}
\newcommand{\valDO}{0.1202}
\newcommand{\valDP}{0.1923}
\newcommand{\valDQ}{0.8033}
\newcommand{\valDR}{0.8822}
\newcommand{\valDS}{0.0077}
\newcommand{\valDT}{-0.0015}
\newcommand{\valDU}{0.0171}
\newcommand{\valDV}{0.9357}
\newcommand{\valDW}{0.8225}
\newcommand{\valDX}{0.1152}
\newcommand{\valDY}{0.2082}
\newcommand{\valDZ}{0.7945}
\newcommand{\valEA}{0.8474}
\newcommand{\valEB}{2.5e-09}
\newcommand{\valEC}{0.9309}
\newcommand{\valED}{0.7338}
\newcommand{\valEE}{0.1669}
\newcommand{\valEF}{0.2547}
\newcommand{\valEG}{0.7021}
\newcommand{\valEH}{0.7632}
\newcommand{\valEI}{0.7821}
\newcommand{\valEJ}{0.7900}
\newcommand{\valEK}{0.1755}
\newcommand{\valEL}{0.1507}
\newcommand{\valEM}{0.7604}
\newcommand{\valEN}{0.8168}
\newcommand{\valEO}{0.7659}
\newcommand{\valEP}{0.4988}
\newcommand{\valEQ}{0.3604}
\newcommand{\valER}{0.2534}
\newcommand{\valES}{0.4642}
\newcommand{\valET}{0.5333}
\newcommand{\valEU}{0.0517}
\newcommand{\valEV}{0.0277}
\newcommand{\valEW}{0.0608}
\newcommand{\valEX}{0.8969}
\newcommand{\valEY}{0.7750}
\newcommand{\valEZ}{0.1602}
\newcommand{\valFA}{0.2270}
\newcommand{\valFB}{0.7448}
\newcommand{\valFC}{0.8026}
\newcommand{\valFD}{8e-13}
\newcommand{\valFE}{0.9109}
\newcommand{\valFF}{0.6500}
\newcommand{\valFG}{0.2431}
\newcommand{\valFH}{0.2860}
\newcommand{\valFI}{0.6163}
\newcommand{\valFJ}{0.6823}
\newcommand{\valFK}{0.8323}
\newcommand{\valFL}{0.8137}
\newcommand{\valFM}{0.1337}
\newcommand{\valFN}{0.2245}
\newcommand{\valFO}{0.7853}
\newcommand{\valFP}{0.8392}
\newcommand{\valFQ}{0.8179}
\newcommand{\valFR}{0.4050}
\newcommand{\valFS}{0.4223}
\newcommand{\valFT}{0.3505}
\newcommand{\valFU}{0.3715}
\newcommand{\valFV}{0.4394}
\newcommand{\valFW}{-0.0265}
\newcommand{\valFX}{-0.0538}
\newcommand{\valFY}{0.0011}
\newcommand{\valGF}{256}
\newcommand{\valGG}{0.9039}
\newcommand{\valGH}{0.6000}
\newcommand{\valGI}{---}
\newcommand{\valGJ}{---}
\newcommand{\valGK}{---}
\newcommand{\valGL}{---}
\newcommand{\valGM}{256}
\newcommand{\valGN}{0.9208}
\newcommand{\valGO}{0.6253}
\newcommand{\valGP}{---}
\newcommand{\valGQ}{---}
\newcommand{\valGR}{---}
\newcommand{\valGS}{---}
\newcommand{\valGT}{256}
\newcommand{\valGU}{0.9157}
\newcommand{\valGV}{0.5964}
\newcommand{\valGW}{0.8439}
\newcommand{\valGX}{0.5317}
\newcommand{\valGY}{0.1084}
\newcommand{\valGZ}{0.4152}
\newcommand{\valHA}{256}
\newcommand{\valHB}{0.9160}
\newcommand{\valHC}{0.6230}
\newcommand{\valHD}{0.8439}
\newcommand{\valHE}{0.5561}
\newcommand{\valHF}{0.1086}
\newcommand{\valHG}{0.3935}
\newcommand{\valHH}{256}
\newcommand{\valHI}{0.9564}
\newcommand{\valHJ}{0.5504}
\newcommand{\valHK}{0.9024}
\newcommand{\valHL}{0.5463}
\newcommand{\valHM}{0.0611}
\newcommand{\valHN}{0.4670}
\newcommand{\valHO}{256}
\newcommand{\valHP}{0.9498}
\newcommand{\valHQ}{0.5915}
\newcommand{\valHR}{0.8927}
\newcommand{\valHS}{0.5512}
\newcommand{\valHT}{0.0636}
\newcommand{\valHU}{0.4207}
\newcommand{\valKE}{1.9410}
\newcommand{\valKF}{0.1549}
\newcommand{\valKG}{0.1549}
\newcommand{\valKH}{0.0817}
\newcommand{\valKI}{0.7625}
\newcommand{\valKJ}{0.7625}
\newcommand{\valKK}{0.8688}
\newcommand{\valKL}{0.9968}
\newcommand{\valKM}{0.1201}
\newcommand{\valKN}{0.1201}
\newcommand{\valKO}{0.0765}
\newcommand{\valKP}{0.8125}
\newcommand{\valKQ}{0.8125}
\newcommand{\valKR}{0.8656}
\newcommand{\valKS}{0.0052}
\newcommand{\valKT}{-0.0048}
\newcommand{\valKU}{0.0150}
\newcommand{\valKV}{0.7137}
\newcommand{\valKW}{1.0000}
\newcommand{\valKX}{-0.0219}
\newcommand{\valKY}{0.0188}
\newcommand{\valKZ}{0.7850}
\newcommand{\valLA}{0.8643}
\newcommand{\valLB}{0.8531}
\newcommand{\valLC}{0.0962}
\newcommand{\valLD}{0.0706}
\newcommand{\valLE}{0.8102}
\newcommand{\valLF}{0.8877}
\newcommand{\valLG}{0.8075}
\newcommand{\valLH}{0.9141}
\newcommand{\valLI}{0.8688}
\newcommand{\valLJ}{0.0817}
\newcommand{\valLK}{0.1212}
\newcommand{\valLL}{0.8273}
\newcommand{\valLM}{0.9014}
\newcommand{\valLN}{0.7250}
\newcommand{\valLO}{0.9141}
\newcommand{\valLP}{0.7625}
\newcommand{\valLQ}{0.1549}
\newcommand{\valLR}{0.2667}
\newcommand{\valLS}{0.7129}
\newcommand{\valLT}{0.8058}
\newcommand{\valLU}{0.7250}
\newcommand{\valLV}{0.9141}
\newcommand{\valLW}{0.7625}
\newcommand{\valLX}{0.1549}
\newcommand{\valLY}{0.2519}
\newcommand{\valLZ}{0.7129}
\newcommand{\valMA}{0.8058}
\newcommand{\valMB}{0.8200}
\newcommand{\valMC}{0.9088}
\newcommand{\valMD}{0.8656}
\newcommand{\valME}{0.0765}
\newcommand{\valMF}{0.1017}
\newcommand{\valMG}{0.8239}
\newcommand{\valMH}{0.8987}
\newcommand{\valMI}{0.7775}
\newcommand{\valMJ}{0.9088}
\newcommand{\valMK}{0.8125}
\newcommand{\valML}{0.1201}
\newcommand{\valMM}{0.1914}
\newcommand{\valMN}{0.7661}
\newcommand{\valMO}{0.8515}
\newcommand{\valMP}{0.7775}
\newcommand{\valMQ}{0.9088}
\newcommand{\valMR}{0.8125}
\newcommand{\valMS}{0.1201}
\newcommand{\valMT}{0.1848}
\newcommand{\valMU}{0.7661}
\newcommand{\valMV}{0.8515}
\newcommand{\valMW}{1.9410}
\newcommand{\valMX}{0.1313}
\newcommand{\valMY}{0.1313}
\newcommand{\valMZ}{0.0470}
\newcommand{\valNA}{0.8175}
\newcommand{\valNB}{0.8175}
\newcommand{\valNC}{0.9062}
\newcommand{\valND}{0.9968}
\newcommand{\valNE}{0.0716}
\newcommand{\valNF}{0.0716}
\newcommand{\valNG}{0.0474}
\newcommand{\valNH}{0.8888}
\newcommand{\valNI}{0.8888}
\newcommand{\valNJ}{0.9062}
\newcommand{\valNK}{-0.0004}
\newcommand{\valNL}{-0.0062}
\newcommand{\valNM}{0.0053}
\newcommand{\valNN}{0.7137}
\newcommand{\valNO}{1.0000}
\newcommand{\valNP}{-0.0137}
\newcommand{\valNQ}{0.0137}
\newcommand{\valNR}{0.7780}
\newcommand{\valNS}{0.9065}
\newcommand{\valNT}{0.8337}
\newcommand{\valNU}{0.0859}
\newcommand{\valNV}{0.1333}
\newcommand{\valNW}{0.8064}
\newcommand{\valNX}{0.8579}
\newcommand{\valNY}{0.8370}
\newcommand{\valNZ}{0.9317}
\newcommand{\valOA}{0.9062}
\newcommand{\valOB}{0.0470}
\newcommand{\valOC}{0.0769}
\newcommand{\valOD}{0.8841}
\newcommand{\valOE}{0.9246}
\newcommand{\valOF}{0.7870}
\newcommand{\valOG}{0.9317}
\newcommand{\valOH}{0.8175}
\newcommand{\valOI}{0.1313}
\newcommand{\valOJ}{0.2132}
\newcommand{\valOK}{0.7892}
\newcommand{\valOL}{0.8427}
\newcommand{\valOM}{0.7870}
\newcommand{\valON}{0.9317}
\newcommand{\valOO}{0.8175}
\newcommand{\valOP}{0.1313}
\newcommand{\valOQ}{0.2163}
\newcommand{\valOR}{0.7892}
\newcommand{\valOS}{0.8427}
\newcommand{\valOT}{0.8450}
\newcommand{\valOU}{0.9242}
\newcommand{\valOV}{0.9062}
\newcommand{\valOW}{0.0474}
\newcommand{\valOX}{0.0466}
\newcommand{\valOY}{0.8841}
\newcommand{\valOZ}{0.9246}
\newcommand{\valPA}{0.8340}
\newcommand{\valPB}{0.9242}
\newcommand{\valPC}{0.8888}
\newcommand{\valPD}{0.0716}
\newcommand{\valPE}{0.0973}
\newcommand{\valPF}{0.8651}
\newcommand{\valPG}{0.9087}
\newcommand{\valPH}{0.8340}
\newcommand{\valPI}{0.9242}
\newcommand{\valPJ}{0.8888}
\newcommand{\valPK}{0.0716}
\newcommand{\valPL}{0.0998}
\newcommand{\valPM}{0.8651}
\newcommand{\valPN}{0.9087}
\newcommand{\valPO}{1.9410}
\newcommand{\valPP}{0.1601}
\newcommand{\valPQ}{0.1601}
\newcommand{\valPR}{0.0628}
\newcommand{\valPS}{0.8175}
\newcommand{\valPT}{0.8175}
\newcommand{\valPU}{0.8862}
\newcommand{\valPV}{0.9968}
\newcommand{\valPW}{0.0726}
\newcommand{\valPX}{0.0726}
\newcommand{\valPY}{0.0713}
\newcommand{\valPZ}{0.8762}
\newcommand{\valQA}{0.8762}
\newcommand{\valQB}{0.8688}
\newcommand{\valQC}{-0.0085}
\newcommand{\valQD}{-0.0160}
\newcommand{\valQE}{-0.0013}
\newcommand{\valQF}{0.0839}
\newcommand{\valQG}{1.0000}
\newcommand{\valQH}{-0.0012}
\newcommand{\valQI}{0.0350}
\newcommand{\valQJ}{0.7440}
\newcommand{\valQK}{0.8816}
\newcommand{\valQL}{0.7950}
\newcommand{\valQM}{0.0979}
\newcommand{\valQN}{0.1483}
\newcommand{\valQO}{0.7656}
\newcommand{\valQP}{0.8215}
\newcommand{\valQQ}{0.8280}
\newcommand{\valQR}{0.8967}
\newcommand{\valQS}{0.8862}
\newcommand{\valQT}{0.0628}
\newcommand{\valQU}{0.0360}
\newcommand{\valQV}{0.8624}
\newcommand{\valQW}{0.9064}
\newcommand{\valQX}{0.7740}
\newcommand{\valQY}{0.8967}
\newcommand{\valQZ}{0.8175}
\newcommand{\valRA}{0.1601}
\newcommand{\valRB}{0.1901}
\newcommand{\valRC}{0.7892}
\newcommand{\valRD}{0.8427}
\newcommand{\valRE}{0.7740}
\newcommand{\valRF}{0.8967}
\newcommand{\valRG}{0.8175}
\newcommand{\valRH}{0.1601}
\newcommand{\valRI}{0.2005}
\newcommand{\valRJ}{0.7892}
\newcommand{\valRK}{0.8427}
\newcommand{\valRL}{0.8010}
\newcommand{\valRM}{0.8926}
\newcommand{\valRN}{0.8688}
\newcommand{\valRO}{0.0713}
\newcommand{\valRP}{0.0851}
\newcommand{\valRQ}{0.8436}
\newcommand{\valRR}{0.8904}
\newcommand{\valRS}{0.8250}
\newcommand{\valRT}{0.8926}
\newcommand{\valRU}{0.8762}
\newcommand{\valRV}{0.0726}
\newcommand{\valRW}{0.0399}
\newcommand{\valRX}{0.8516}
\newcommand{\valRY}{0.8973}
\newcommand{\valRZ}{0.8250}
\newcommand{\valSA}{0.8926}
\newcommand{\valSB}{0.8762}
\newcommand{\valSC}{0.0726}
\newcommand{\valSD}{0.0471}
\newcommand{\valSE}{0.8516}
\newcommand{\valSF}{0.8973}
\newcommand{\valSG}{1.6200}
\newcommand{\valSH}{0.0534}
\newcommand{\valSI}{0.0534}
\newcommand{\valSJ}{0.0409}
\newcommand{\valSK}{0.9250}
\newcommand{\valSL}{0.9250}
\newcommand{\valSM}{0.9344}
\newcommand{\valSN}{3.5298}
\newcommand{\valSO}{0.0603}
\newcommand{\valSP}{0.0603}
\newcommand{\valSQ}{0.0304}
\newcommand{\valSR}{0.9094}
\newcommand{\valSS}{0.9094}
\newcommand{\valST}{0.9469}
\newcommand{\valSU}{0.0106}
\newcommand{\valSV}{0.0032}
\newcommand{\valSW}{0.0189}
\newcommand{\valSX}{0.7137}
\newcommand{\valSY}{1.0000}
\newcommand{\valSZ}{-0.0281}
\newcommand{\valTA}{0.0031}
\newcommand{\valTB}{0.5275}
\newcommand{\valTC}{0.8634}
\newcommand{\valTD}{0.5969}
\newcommand{\valTE}{0.2023}
\newcommand{\valTF}{0.4527}
\newcommand{\valTG}{0.5423}
\newcommand{\valTH}{0.6492}
\newcommand{\valTI}{0.8925}
\newcommand{\valTJ}{0.9482}
\newcommand{\valTK}{0.9344}
\newcommand{\valTL}{0.0409}
\newcommand{\valTM}{0.0744}
\newcommand{\valTN}{0.9018}
\newcommand{\valTO}{0.9567}
\newcommand{\valTP}{0.8800}
\newcommand{\valTQ}{0.9482}
\newcommand{\valTR}{0.9250}
\newcommand{\valTS}{0.0534}
\newcommand{\valTT}{0.1128}
\newcommand{\valTU}{0.8908}
\newcommand{\valTV}{0.9491}
\newcommand{\valTW}{0.8800}
\newcommand{\valTX}{0.9482}
\newcommand{\valTY}{0.9250}
\newcommand{\valTZ}{0.0534}
\newcommand{\valUA}{0.0975}
\newcommand{\valUB}{0.8908}
\newcommand{\valUC}{0.9491}
\newcommand{\valUD}{0.9075}
\newcommand{\valUE}{0.9600}
\newcommand{\valUF}{0.9469}
\newcommand{\valUG}{0.0304}
\newcommand{\valUH}{0.0814}
\newcommand{\valUI}{0.9166}
\newcommand{\valUJ}{0.9666}
\newcommand{\valUK}{0.8550}
\newcommand{\valUL}{0.9600}
\newcommand{\valUM}{0.9094}
\newcommand{\valUN}{0.0603}
\newcommand{\valUO}{0.1469}
\newcommand{\valUP}{0.8729}
\newcommand{\valUQ}{0.9362}
\newcommand{\valUR}{0.8550}
\newcommand{\valUS}{0.9600}
\newcommand{\valUT}{0.9094}
\newcommand{\valUU}{0.0603}
\newcommand{\valUV}{0.1444}
\newcommand{\valUW}{0.8729}
\newcommand{\valUX}{0.9362}
\newcommand{\valUY}{1.6200}
\newcommand{\valUZ}{0.1155}
\newcommand{\valVA}{0.1155}
\newcommand{\valVB}{0.0713}
\newcommand{\valVC}{0.8250}
\newcommand{\valVD}{0.8250}
\newcommand{\valVE}{0.8950}
\newcommand{\valVF}{3.5298}
\newcommand{\valVG}{0.1643}
\newcommand{\valVH}{0.1643}
\newcommand{\valVI}{0.0568}
\newcommand{\valVJ}{0.7362}
\newcommand{\valVK}{0.7362}
\newcommand{\valVL}{0.9175}
\newcommand{\valVM}{0.0145}
\newcommand{\valVN}{0.0025}
\newcommand{\valVO}{0.0261}
\newcommand{\valVP}{0.2142}
\newcommand{\valVQ}{0.8500}
\newcommand{\valVR}{-0.0350}
\newcommand{\valVS}{-0.0075}
\newcommand{\valVT}{0.7440}
\newcommand{\valVU}{0.7824}
\newcommand{\valVV}{0.7887}
\newcommand{\valVW}{0.1746}
\newcommand{\valVX}{0.1398}
\newcommand{\valVY}{0.7591}
\newcommand{\valVZ}{0.8156}
\newcommand{\valWA}{0.8390}
\newcommand{\valWB}{0.9354}
\newcommand{\valWC}{0.8950}
\newcommand{\valWD}{0.0713}
\newcommand{\valWE}{0.1244}
\newcommand{\valWF}{0.8718}
\newcommand{\valWG}{0.9144}
\newcommand{\valWH}{0.7790}
\newcommand{\valWI}{0.9354}
\newcommand{\valWJ}{0.8250}
\newcommand{\valWK}{0.1155}
\newcommand{\valWL}{0.2105}
\newcommand{\valWM}{0.7971}
\newcommand{\valWN}{0.8498}
\newcommand{\valWO}{0.7790}
\newcommand{\valWP}{0.9354}
\newcommand{\valWQ}{0.8250}
\newcommand{\valWR}{0.1155}
\newcommand{\valWS}{0.2067}
\newcommand{\valWT}{0.7971}
\newcommand{\valWU}{0.8498}
\newcommand{\valWV}{0.8570}
\newcommand{\valWW}{0.9317}
\newcommand{\valWX}{0.9175}
\newcommand{\valWY}{0.0568}
\newcommand{\valWZ}{0.0697}
\newcommand{\valXA}{0.8964}
\newcommand{\valXB}{0.9346}
\newcommand{\valXC}{0.6850}
\newcommand{\valXD}{0.9317}
\newcommand{\valXE}{0.7362}
\newcommand{\valXF}{0.1643}
\newcommand{\valXG}{0.2924}
\newcommand{\valXH}{0.7046}
\newcommand{\valXI}{0.7656}
\newcommand{\valXJ}{0.6850}
\newcommand{\valXK}{0.9317}
\newcommand{\valXL}{0.7362}
\newcommand{\valXM}{0.1643}
\newcommand{\valXN}{0.2495}
\newcommand{\valXO}{0.7046}
\newcommand{\valXP}{0.7656}
\newcommand{\valXQ}{1.6200}
\newcommand{\valXR}{0.1599}
\newcommand{\valXS}{0.1599}
\newcommand{\valXT}{0.0855}
\newcommand{\valXU}{0.7738}
\newcommand{\valXV}{0.7738}
\newcommand{\valXW}{0.8838}
\newcommand{\valXX}{3.5298}
\newcommand{\valXY}{0.2383}
\newcommand{\valXZ}{0.2383}
\newcommand{\valYA}{0.0595}
\newcommand{\valYB}{0.6613}
\newcommand{\valYC}{0.6613}
\newcommand{\valYD}{0.9100}
\newcommand{\valYE}{0.0260}
\newcommand{\valYF}{0.0121}
\newcommand{\valYG}{0.0406}
\newcommand{\valYH}{0.0679}
\newcommand{\valYI}{0.8500}
\newcommand{\valYJ}{-0.0475}
\newcommand{\valYK}{-0.0087}
\newcommand{\valYL}{0.7590}
\newcommand{\valYM}{0.8306}
\newcommand{\valYN}{0.8150}
\newcommand{\valYO}{0.1340}
\newcommand{\valYP}{0.1306}
\newcommand{\valYQ}{0.7866}
\newcommand{\valYR}{0.8404}
\newcommand{\valYS}{0.8250}
\newcommand{\valYT}{0.8983}
\newcommand{\valYU}{0.8838}
\newcommand{\valYV}{0.0855}
\newcommand{\valYW}{0.1248}
\newcommand{\valYX}{0.8597}
\newcommand{\valYY}{0.9041}
\newcommand{\valYZ}{0.7330}
\newcommand{\valZA}{0.8983}
\newcommand{\valZB}{0.7738}
\newcommand{\valZC}{0.1599}
\newcommand{\valZD}{0.2335}
\newcommand{\valZE}{0.7435}
\newcommand{\valZF}{0.8014}
\newcommand{\valZG}{0.7330}
\newcommand{\valZH}{0.8983}
\newcommand{\valZI}{0.7738}
\newcommand{\valZJ}{0.1599}
\newcommand{\valZK}{0.2294}
\newcommand{\valZL}{0.7435}
\newcommand{\valZM}{0.8014}
\newcommand{\valZN}{0.8550}
\newcommand{\valZO}{0.9127}
\newcommand{\valZP}{0.9100}
\newcommand{\valZQ}{0.0595}
\newcommand{\valZR}{0.0868}
\newcommand{\valZS}{0.8882}
\newcommand{\valZT}{0.9279}
\newcommand{\valZU}{0.6080}
\newcommand{\valZV}{0.9127}
\newcommand{\valZW}{0.6613}
\newcommand{\valZX}{0.2383}
\newcommand{\valZY}{0.3448}
\newcommand{\valZZ}{0.6278}
\newcommand{\valAAA}{0.6932}
\newcommand{\valAAB}{0.6080}
\newcommand{\valAAC}{0.9127}
\newcommand{\valAAD}{0.6613}
\newcommand{\valAAE}{0.2383}
\newcommand{\valAAF}{0.2883}
\newcommand{\valAAG}{0.6278}
\newcommand{\valAAH}{0.6932}
\newcommand{\eceDrop}{0.01027}
\newcommand{\rawHolmA}{4.28e-6}
\newcommand{\valAAN}{0.0052}
\newcommand{\rawHolmB}{0.0027}
\newcommand{\rawHolmC}{2.39e-5}
\newcommand{\valAAQ}{-0.0004}
\newcommand{\rawHolmD}{0.2416}
\newcommand{\rawHolmE}{2.39e-5}
\newcommand{\valAAT}{-0.0085}
\newcommand{\rawHolmF}{0.0420}
\newcommand{\olyPrmFaRaw}{54}
\newcommand{\olyPrmFrRaw}{45}
\newcommand{\olyPrmFaFit}{17}
\newcommand{\olyPrmFrFit}{88}
\newcommand{\olyRawAcc}{82.5\%}
\newcommand{\olyRawSel}{87.62\%}
\newcommand{\olyRawRisk}{0.0726}
\newcommand{\olyFitAcc}{80.1\%}
\newcommand{\olyFitSel}{86.88\%}
\newcommand{\olyFitRisk}{0.0713}
\newcommand{\rawHolmH}{0.1250}
\newcommand{\valABG}{0.0106}
\newcommand{\rawHolmI}{7.77e-5}
\newcommand{\rawHolmJ}{3.56e-9}
\newcommand{\valABJ}{0.0145}
\newcommand{\rawHolmK}{4.80e-29}
\newcommand{\rawHolmL}{3.35e-14}
\newcommand{\valABM}{0.0260}
\newcommand{\rawHolmM}{2.35e-36}
\newcommand{\qwenOrmFaRaw}{352}
\newcommand{\qwenOrmFaFit}{141}
\newcommand{\qwenOrmFaShareRaw}{95.7\%}
\newcommand{\qwenPrmFaRaw}{184}
\newcommand{\qwenPrmFaFit}{95}
\newcommand{\qwenPrmFaShareRaw}{74.2\%}
\newcommand{\gemmaOrmFaRaw}{323}
\newcommand{\gemmaOrmFaFit}{161}
\newcommand{\gemmaOrmFaShareRaw}{93.6\%}
\newcommand{\gemmaPrmFaRaw}{503}
\newcommand{\gemmaPrmFaFit}{92}
\newcommand{\gemmaPrmFaShareRaw}{98.4\%}
\newcommand{\calSize}{300}
\newcommand{\gapThreshold}{0.04}
\newcommand{\gapVerdict}{inconclusive}
\newcommand{\plattRawHolm}{2.09\times 10^{-19}}
\newcommand{\plattFullHolm}{2.35\times 10^{-36}}
\newcommand{\plattRawGain}{+24.875}
\newcommand{\maxGap}{0.02602}
\newcommand{\clusterN}{1,891}
\newcommand{\clusterDraws}{2,000}
\newcommand{\valAXZ}{0.0053}
\newcommand{\valAYA}{-0.0056}
\newcommand{\valAYB}{0.0162}
\newcommand{\valAYC}{-0.0052}
\newcommand{\valAYD}{0.0170}
\newcommand{\valAYF}{-0.0923}
\newcommand{\valAYG}{-0.0570}
\newcommand{\valAYI}{-0.0580}
\newcommand{\valAYJ}{-0.0311}
\newcommand{\valAYK}{0.1188}
\newcommand{\valAYL}{0.0361}
\newcommand{\valAYM}{0.0751}
\newcommand{\valAYN}{0.0066}
\newcommand{\valAYO}{0.0962}
\newcommand{\valAYP}{0.1445}
\newcommand{\valAYQ}{-0.0608}
\newcommand{\valAYR}{-0.0124}
\newcommand{\valAYT}{0.0075}
\newcommand{\valAYU}{0.0017}
\newcommand{\valAYV}{0.0133}
\newcommand{\valAYW}{0.0020}
\newcommand{\valAYX}{0.0133}
\newcommand{\valAYZ}{-0.0992}
\newcommand{\valAZA}{-0.0710}
\newcommand{\valAZC}{-0.0340}
\newcommand{\valAZD}{-0.0150}
\newcommand{\valAZE}{0.1089}
\newcommand{\valAZF}{0.0223}
\newcommand{\valAZG}{0.0445}
\newcommand{\valAZH}{0.0026}
\newcommand{\valAZI}{0.0552}
\newcommand{\valAZJ}{0.1243}
\newcommand{\valAZK}{-0.0767}
\newcommand{\valAZL}{-0.0075}
\newcommand{\valAZN}{0.0042}
\newcommand{\valAZO}{-0.0028}
\newcommand{\valAZP}{0.0111}
\newcommand{\valAZQ}{-0.0028}
\newcommand{\valAZR}{0.0115}
\newcommand{\valAZT}{-0.1213}
\newcommand{\valAZU}{-0.0749}
\newcommand{\valAZW}{-0.0123}
\newcommand{\valAZX}{0.0085}
\newcommand{\valAZY}{0.1486}
\newcommand{\valAZZ}{0.0115}
\newcommand{\valBAA}{0.0617}
\newcommand{\valBAB}{0.0011}
\newcommand{\valBAC}{0.0770}
\newcommand{\valBAD}{0.1530}
\newcommand{\valBAE}{-0.0866}
\newcommand{\valBAF}{-0.0107}
\newcommand{\valBAH}{-0.0118}
\newcommand{\valBAI}{-0.0218}
\newcommand{\valBAJ}{-0.0018}
\newcommand{\valBAK}{-0.0221}
\newcommand{\valBAL}{-0.0024}
\newcommand{\valBAN}{-0.0181}
\newcommand{\valBAO}{-0.0075}
\newcommand{\valBAQ}{-0.0415}
\newcommand{\valBAR}{-0.0206}
\newcommand{\valBAS}{0.0252}
\newcommand{\valBAT}{0.0281}
\newcommand{\valBAU}{0.0209}
\newcommand{\valBAV}{0.0200}
\newcommand{\valBAW}{0.0412}
\newcommand{\valBAX}{0.0532}
\newcommand{\valBAY}{-0.0122}
\newcommand{\valBAZ}{-0.0002}
\newcommand{\valBBB}{0.0037}
\newcommand{\valBBC}{-0.0055}
\newcommand{\valBBD}{0.0128}
\newcommand{\valBBE}{-0.0054}
\newcommand{\valBBF}{0.0137}
\newcommand{\valBBH}{-0.0522}
\newcommand{\valBBI}{-0.0367}
\newcommand{\valBBK}{-0.1243}
\newcommand{\valBBL}{-0.0918}
\newcommand{\valBBM}{0.0761}
\newcommand{\valBBN}{0.0394}
\newcommand{\valBBO}{0.0555}
\newcommand{\valBBP}{0.0158}
\newcommand{\valBBQ}{0.0783}
\newcommand{\valBBR}{0.1105}
\newcommand{\valBBS}{-0.0382}
\newcommand{\valBBT}{-0.0060}
\newcommand{\valBBV}{-0.0144}
\newcommand{\valBBW}{-0.0276}
\newcommand{\valBBX}{-0.0012}
\newcommand{\valBBY}{-0.0279}
\newcommand{\valBBZ}{-0.0015}
\newcommand{\valBCB}{-0.0874}
\newcommand{\valBCC}{-0.0618}
\newcommand{\valBCE}{-0.2049}
\newcommand{\valBCF}{-0.1543}
\newcommand{\valBCG}{0.1097}
\newcommand{\valBCH}{0.0502}
\newcommand{\valBCI}{0.0718}
\newcommand{\valBCJ}{0.0136}
\newcommand{\valBCK}{0.1013}
\newcommand{\valBCL}{0.1452}
\newcommand{\valBCM}{-0.0591}
\newcommand{\valBCN}{-0.0153}
\newcommand{\orderLow}{79.5\%}
\newcommand{\orderHigh}{98.3\%}
\newcommand{\clusterOrm}{6}
\newcommand{\clusterPrm}{5}
\newcommand{\valBCW}{0.9141}
\newcommand{\valBCX}{0.8871}
\newcommand{\valBCY}{0.9411}
\newcommand{\valBCZ}{0.8849}
\newcommand{\valBDA}{0.9402}
\newcommand{\valBDB}{0.0817}
\newcommand{\valBDC}{0.0817}
\newcommand{\valBDD}{0.0751}
\newcommand{\valBDE}{0.0066}
\newcommand{\valBDF}{0.9088}
\newcommand{\valBDG}{0.8801}
\newcommand{\valBDH}{0.9375}
\newcommand{\valBDI}{0.8777}
\newcommand{\valBDJ}{0.9360}
\newcommand{\valBDK}{0.0765}
\newcommand{\valBDL}{0.0765}
\newcommand{\valBDM}{0.0699}
\newcommand{\valBDN}{0.0066}
\newcommand{\valBDO}{0.8643}
\newcommand{\valBDP}{0.8280}
\newcommand{\valBDQ}{0.9006}
\newcommand{\valBDR}{0.8259}
\newcommand{\valBDS}{0.9002}
\newcommand{\valBDT}{0.1368}
\newcommand{\valBDU}{0.1473}
\newcommand{\valBDV}{0.1173}
\newcommand{\valBDW}{0.0301}
\newcommand{\valBDX}{0.0498}
\newcommand{\valBDY}{0.0229}
\newcommand{\valBDZ}{0.0767}
\newcommand{\valBEA}{0.0241}
\newcommand{\valBEB}{0.0784}
\newcommand{\valBEC}{0.9317}
\newcommand{\valBED}{0.9174}
\newcommand{\valBEE}{0.9460}
\newcommand{\valBEF}{0.9172}
\newcommand{\valBEG}{0.9453}
\newcommand{\valBEH}{0.0470}
\newcommand{\valBEI}{0.0470}
\newcommand{\valBEJ}{0.0445}
\newcommand{\valBEK}{0.0026}
\newcommand{\valBEL}{0.9242}
\newcommand{\valBEM}{0.9086}
\newcommand{\valBEN}{0.9398}
\newcommand{\valBEO}{0.9085}
\newcommand{\valBEP}{0.9385}
\newcommand{\valBEQ}{0.0474}
\newcommand{\valBER}{0.0474}
\newcommand{\valBES}{0.0469}
\newcommand{\valBET}{0.0006}
\newcommand{\valBEU}{0.9065}
\newcommand{\valBEV}{0.8884}
\newcommand{\valBEW}{0.9246}
\newcommand{\valBEX}{0.8880}
\newcommand{\valBEY}{0.9232}
\newcommand{\valBEZ}{0.0659}
\newcommand{\valBFA}{0.0677}
\newcommand{\valBFB}{0.0671}
\newcommand{\valBFC}{0.0006}
\newcommand{\valBFD}{0.0252}
\newcommand{\valBFE}{0.0121}
\newcommand{\valBFF}{0.0383}
\newcommand{\valBFG}{0.0118}
\newcommand{\valBFH}{0.0382}
\newcommand{\valBFI}{0.8967}
\newcommand{\valBFJ}{0.8771}
\newcommand{\valBFK}{0.9164}
\newcommand{\valBFL}{0.8759}
\newcommand{\valBFM}{0.9148}
\newcommand{\valBFN}{0.0628}
\newcommand{\valBFO}{0.0628}
\newcommand{\valBFP}{0.0617}
\newcommand{\valBFQ}{0.0011}
\newcommand{\valBFR}{0.8926}
\newcommand{\valBFS}{0.8726}
\newcommand{\valBFT}{0.9126}
\newcommand{\valBFU}{0.8722}
\newcommand{\valBFV}{0.9110}
\newcommand{\valBFW}{0.0713}
\newcommand{\valBFX}{0.0713}
\newcommand{\valBFY}{0.0682}
\newcommand{\valBFZ}{0.0031}
\newcommand{\valBGA}{0.8816}
\newcommand{\valBGB}{0.8606}
\newcommand{\valBGC}{0.9025}
\newcommand{\valBGD}{0.8585}
\newcommand{\valBGE}{0.9015}
\newcommand{\valBGF}{0.0774}
\newcommand{\valBGG}{0.0763}
\newcommand{\valBGH}{0.0739}
\newcommand{\valBGI}{0.0024}
\newcommand{\valBGJ}{0.0152}
\newcommand{\valBGK}{0.0002}
\newcommand{\valBGL}{0.0301}
\newcommand{\valBGM}{0.0002}
\newcommand{\valBGN}{0.0305}
\newcommand{\valBGO}{0.9482}
\newcommand{\valBGP}{0.9262}
\newcommand{\valBGQ}{0.9702}
\newcommand{\valBGR}{0.9243}
\newcommand{\valBGS}{0.9690}
\newcommand{\valBGT}{0.0411}
\newcommand{\valBGU}{0.0409}
\newcommand{\valBGV}{0.0209}
\newcommand{\valBGW}{0.0200}
\newcommand{\valBGX}{0.9600}
\newcommand{\valBGY}{0.9412}
\newcommand{\valBGZ}{0.9788}
\newcommand{\valBHA}{0.9395}
\newcommand{\valBHB}{0.9779}
\newcommand{\valBHC}{0.0303}
\newcommand{\valBHD}{0.0304}
\newcommand{\valBHE}{0.0176}
\newcommand{\valBHF}{0.0128}
\newcommand{\valBHG}{0.8634}
\newcommand{\valBHH}{0.8264}
\newcommand{\valBHI}{0.9003}
\newcommand{\valBHJ}{0.8257}
\newcommand{\valBHK}{0.8982}
\newcommand{\valBHL}{0.1854}
\newcommand{\valBHM}{0.1307}
\newcommand{\valBHN}{0.0323}
\newcommand{\valBHO}{0.0984}
\newcommand{\valBHP}{0.0848}
\newcommand{\valBHQ}{0.0531}
\newcommand{\valBHR}{0.1165}
\newcommand{\valBHS}{0.0543}
\newcommand{\valBHT}{0.1185}
\newcommand{\valBHU}{0.9354}
\newcommand{\valBHV}{0.9205}
\newcommand{\valBHW}{0.9503}
\newcommand{\valBHX}{0.9199}
\newcommand{\valBHY}{0.9497}
\newcommand{\valBHZ}{0.0720}
\newcommand{\valBIA}{0.0713}
\newcommand{\valBIB}{0.0555}
\newcommand{\valBIC}{0.0158}
\newcommand{\valBID}{0.9317}
\newcommand{\valBIE}{0.9162}
\newcommand{\valBIF}{0.9472}
\newcommand{\valBIG}{0.9158}
\newcommand{\valBIH}{0.9469}
\newcommand{\valBII}{0.0563}
\newcommand{\valBIJ}{0.0568}
\newcommand{\valBIK}{0.0410}
\newcommand{\valBIL}{0.0158}
\newcommand{\valBIM}{0.7824}
\newcommand{\valBIN}{0.7529}
\newcommand{\valBIO}{0.8119}
\newcommand{\valBIP}{0.7523}
\newcommand{\valBIQ}{0.8107}
\newcommand{\valBIR}{0.2278}
\newcommand{\valBIS}{0.3048}
\newcommand{\valBIT}{0.1687}
\newcommand{\valBIU}{0.1361}
\newcommand{\valBIV}{0.1530}
\newcommand{\valBIW}{0.1241}
\newcommand{\valBIX}{0.1819}
\newcommand{\valBIY}{0.1247}
\newcommand{\valBIZ}{0.1815}
\newcommand{\valBJA}{0.8983}
\newcommand{\valBJB}{0.8769}
\newcommand{\valBJC}{0.9196}
\newcommand{\valBJD}{0.8756}
\newcommand{\valBJE}{0.9171}
\newcommand{\valBJF}{0.0864}
\newcommand{\valBJG}{0.0855}
\newcommand{\valBJH}{0.0718}
\newcommand{\valBJI}{0.0136}
\newcommand{\valBJJ}{0.9127}
\newcommand{\valBJK}{0.8936}
\newcommand{\valBJL}{0.9318}
\newcommand{\valBJM}{0.8922}
\newcommand{\valBJN}{0.9302}
\newcommand{\valBJO}{0.0593}
\newcommand{\valBJP}{0.0595}
\newcommand{\valBJQ}{0.0496}
\newcommand{\valBJR}{0.0098}
\newcommand{\valBJS}{0.8306}
\newcommand{\valBJT}{0.8027}
\newcommand{\valBJU}{0.8586}
\newcommand{\valBJV}{0.8013}
\newcommand{\valBJW}{0.8577}
\newcommand{\valBJX}{0.3184}
\newcommand{\valBJY}{0.3990}
\newcommand{\valBJZ}{0.1759}
\newcommand{\valBKA}{0.2231}
\newcommand{\valBKB}{0.0676}
\newcommand{\valBKC}{0.0417}
\newcommand{\valBKD}{0.0936}
\newcommand{\valBKE}{0.0413}
\newcommand{\valBKF}{0.0944}
\newcommand{\shiftBound}{0.00093}
\newcommand{\bootDraws}{2000}
\newcommand{\ciLevel}{95\%}
\newcommand{\cleanOrmWiki}{-0.00941}
\newcommand{\cleanOrmCal}{-0.00060}
\newcommand{\cleanPrmWiki}{+0.01077}
\newcommand{\cleanPrmCal}{-0.01361}
\newcommand{\cleanGsmKOrmRaw}{92.5}
\newcommand{\cleanGsmKOrmFit}{93.1}
\newcommand{\cleanGsmKOrmGain}{+0.6}
\newcommand{\cleanGsmKOrmDelta}{-0.015}
\newcommand{\cleanGsmKOrmHolm}{2.15e-2}
\newcommand{\cleanGsmKOrmShift}{0.03923}
\newcommand{\cleanGsmKOrmRisk}{0.03833}
\newcommand{\cleanGsmKPrmRaw}{90.3}
\newcommand{\cleanGsmKPrmFit}{95.3}
\newcommand{\cleanGsmKPrmGain}{+5.0}
\newcommand{\cleanGsmKPrmDelta}{-0.031}
\newcommand{\cleanGsmKPrmHolm}{4.92e-5}
\newcommand{\cleanGsmKPrmShift}{0.02781}
\newcommand{\cleanGsmKPrmRisk}{0.02767}
\newcommand{\cleanGsmKPrmGap}{+0.0107}
\newcommand{\cleanGsmKPrmMinRaw}{0.203}
\newcommand{\cleanGsmKPrmMin}{0.129}
\newcommand{\cleanMathOrmRaw}{82.25}
\newcommand{\cleanMathOrmFit}{90.00}
\newcommand{\cleanMathOrmGain}{+7.75}
\newcommand{\cleanMathOrmDelta}{-0.052}
\newcommand{\cleanMathOrmHolm}{6.51e-12}
\newcommand{\cleanMathOrmShift}{0.06719}
\newcommand{\cleanMathOrmRisk}{0.06460}
\newcommand{\cleanMathPrmRaw}{74.00}
\newcommand{\cleanMathPrmFit}{92.25}
\newcommand{\cleanMathPrmGain}{+18.25}
\newcommand{\cleanMathPrmDelta}{-0.111}
\newcommand{\cleanMathPrmHolm}{4.89e-28}
\newcommand{\cleanMathPrmShift}{0.05308}
\newcommand{\cleanMathPrmRisk}{0.05275}
\newcommand{\cleanMathPrmGap}{+0.0118}
\newcommand{\cleanMathPrmMinRaw}{0.175}
\newcommand{\cleanMathPrmMin}{0.310}
\newcommand{\cleanOlympiadbenchOrmRaw}{76.75}
\newcommand{\cleanOlympiadbenchOrmFit}{89.25}
\newcommand{\cleanOlympiadbenchOrmGain}{+12.50}
\newcommand{\cleanOlympiadbenchOrmDelta}{-0.083}
\newcommand{\cleanOlympiadbenchOrmHolm}{3.23e-16}
\newcommand{\cleanOlympiadbenchOrmShift}{0.08027}
\newcommand{\cleanOlympiadbenchOrmRisk}{0.07764}
\newcommand{\cleanOlympiadbenchPrmRaw}{65.88}
\newcommand{\cleanOlympiadbenchPrmFit}{90.38}
\newcommand{\cleanOlympiadbenchPrmGain}{+24.50}
\newcommand{\cleanOlympiadbenchPrmDelta}{-0.178}
\newcommand{\cleanOlympiadbenchPrmHolm}{6.42e-35}
\newcommand{\cleanOlympiadbenchPrmShift}{0.06042}
\newcommand{\cleanOlympiadbenchPrmRisk}{0.06036}
\newcommand{\cleanOlympiadbenchPrmGap}{+0.0173}
\newcommand{\cleanOlympiadbenchPrmMinRaw}{0.131}
\newcommand{\cleanOlympiadbenchPrmMin}{0.398}
\newcommand{\cleanN}{2,400}
\newcommand{\cleanCalN}{300}
\newcommand{\cleanLR}{3\times 10^{-6}}
\newcommand{\cleanLRText}{3.00e-6}
\newcommand{\cleanWD}{0.1}
\newcommand{\cleanNull}{0.0}
\newcommand{\cleanValid}{1.000}
\newcommand{\cleanTrunc}{0.000}
\newcommand{\cleanShift}{0.00263}
\newcommand{\cleanTrainN}{128}
\newcommand{\cleanTrainOverlap}{99}
\newcommand{\cleanCalOverlap}{203}
\newcommand{\valBNE}{13}
\newcommand{\valBNF}{0.0732}
\newcommand{\valBNG}{-0.0658}
\newcommand{\valBNH}{-0.0322}
\newcommand{\valBNI}{74.6}
\newcommand{\valBNJ}{90.2}
\newcommand{\valBNK}{83.0}
\newcommand{\valBNL}{80.2}
\newcommand{\valBNM}{85.8}
\newcommand{\valBNN}{83.0}
\newcommand{\valBNO}{6}
\newcommand{\valBNP}{0.0843}
\newcommand{\valBNQ}{-0.0841}
\newcommand{\valBNR}{-0.0554}
\newcommand{\valBNS}{86.9}
\newcommand{\valBNT}{95.1}
\newcommand{\valBNU}{91.1}
\newcommand{\valBNV}{90.3}
\newcommand{\valBNW}{91.8}
\newcommand{\valBNX}{91.1}
\newcommand{\valBNY}{3}
\newcommand{\valBNZ}{0.0973}
\newcommand{\valBOA}{-0.0989}
\newcommand{\valBOB}{-0.0533}
\newcommand{\valBOC}{83.4}
\newcommand{\valBOD}{93.6}
\newcommand{\valBOE}{89.0}
\newcommand{\valBOF}{85.4}
\newcommand{\valBOG}{92.7}
\newcommand{\valBOH}{89.2}
\newcommand{\valBOI}{0.8115}
\newcommand{\valBOJ}{-1.5751}
\newcommand{\valBOK}{0.2841}
\newcommand{\valBOL}{-2.2412}
\newcommand{\valBOM}{-1.1144}
\newcommand{\valBON}{1.9410}
\newcommand{\valBOO}{0.2469}
\newcommand{\valBOP}{1.4504}
\newcommand{\valBOQ}{2.4092}
\newcommand{\valBOR}{1.0442}
\newcommand{\valBOS}{-1.0409}
\newcommand{\valBOT}{0.2674}
\newcommand{\valBOU}{-1.6455}
\newcommand{\valBOV}{-0.5911}
\newcommand{\valBOW}{0.9968}
\newcommand{\valBOX}{0.1847}
\newcommand{\valBOY}{0.6199}
\newcommand{\valBOZ}{1.3458}
\newcommand{\valBPB}{206}
\newcommand{\valBPC}{0.0124}
\newcommand{\valBPD}{-0.0177}
\newcommand{\valBPE}{-0.0072}
\newcommand{\valBPF}{95.0}
\newcommand{\valBPG}{100.0}
\newcommand{\valBPH}{98.3}
\newcommand{\valBPI}{98.1}
\newcommand{\valBPJ}{98.6}
\newcommand{\valBPK}{98.4}
\newcommand{\valBPL}{123}
\newcommand{\valBPM}{0.0443}
\newcommand{\valBPN}{-0.0399}
\newcommand{\valBPO}{-0.0248}
\newcommand{\valBPP}{81.2}
\newcommand{\valBPQ}{90.9}
\newcommand{\valBPR}{86.4}
\newcommand{\valBPS}{84.1}
\newcommand{\valBPT}{88.6}
\newcommand{\valBPU}{86.4}
\newcommand{\valBPV}{89}
\newcommand{\valBPW}{0.0744}
\newcommand{\valBPX}{-0.0566}
\newcommand{\valBPY}{-0.0319}
\newcommand{\valBPZ}{73.9}
\newcommand{\valBQA}{84.8}
\newcommand{\valBQB}{79.5}
\newcommand{\valBQC}{78.7}
\newcommand{\valBQD}{80.2}
\newcommand{\valBQE}{79.6}
\newcommand{\valBQF}{0.3860}
\newcommand{\valBQG}{-0.6254}
\newcommand{\valBQH}{0.2259}
\newcommand{\valBQI}{-1.1141}
\newcommand{\valBQJ}{-0.2312}
\newcommand{\valBQK}{1.6200}
\newcommand{\valBQL}{0.5118}
\newcommand{\valBQM}{0.6203}
\newcommand{\valBQN}{2.5864}
\newcommand{\valBQO}{0.4659}
\newcommand{\valBQP}{-1.6445}
\newcommand{\valBQQ}{0.3174}
\newcommand{\valBQR}{-2.3893}
\newcommand{\valBQS}{-1.1531}
\newcommand{\valBQT}{3.5298}
\newcommand{\valBQU}{0.4082}
\newcommand{\valBQV}{2.7284}
\newcommand{\valBQW}{4.3007}
\newcommand{\gemmaGsmkShareHi}{100.0024}
\newcommand{\pathRange}{78.71--98.58\%}
\newcommand{\tieRange}{79.55--98.35\%}
\newcommand{\resampleSeed}{82}
\newcommand{\diffWins}{6}
\newcommand{\clusterMin}{[0.00001, 0.03070]}
\newcommand{\clusterLast}{[-0.00302, 0.01122]}
\newcommand{\exampleOrmRaw}{0.0534}
\newcommand{\examplePrmRaw}{0.0603}
\newcommand{\exampleOrmPlatt}{0.0409}
\newcommand{\examplePrmPlatt}{0.0304}
\newcommand{\qwenBase}{9.19}
\newcommand{\gemmaBase}{804.36}
\newcommand{\trainN}{128}
\newcommand{\updatesN}{16}
\newcommand{\batchN}{8}
\newcommand{\valBRP}{79}
\newcommand{\valBRQ}{128}
\newcommand{\valBRR}{300}
\newcommand{\valBRS}{2400}
\newcommand{\valBRT}{16}
\newcommand{\valBRU}{8}
\newcommand{\adapterRank}{4}
\newcommand{\adapterScale}{8}
\newcommand{\adapterDrop}{0}
\newcommand{\gradClip}{1}
\newcommand{\wikiWindows}{32}
\newcommand{\wikiLength}{512}
\newcommand{\valBSB}{82}
\newcommand{\valBSC}{128}
\newcommand{\valBSD}{300}
\newcommand{\valBSE}{2400}
\newcommand{\valBSF}{16}
\newcommand{\valBSG}{8}
\newcommand{\valBSH}{97}
\newcommand{\valBSI}{128}
\newcommand{\valBSJ}{300}
\newcommand{\valBSK}{2400}
\newcommand{\valBSL}{16}
\newcommand{\valBSM}{8}
\newcommand{\valBTG}{0.9141}
\newcommand{\valBTH}{0.1549}
\newcommand{\valBTI}{0.0817}
\newcommand{\valBTJ}{-0.0923}
\newcommand{\valBTK}{-0.0561}
\newcommand{\valBTL}{0.8688}
\newcommand{\valBTM}{0.0052}
\newcommand{\valBTO}{0.9088}
\newcommand{\valBTP}{0.1201}
\newcommand{\valBTQ}{0.0765}
\newcommand{\valBTR}{-0.0583}
\newcommand{\valBTS}{-0.0303}
\newcommand{\valBTT}{0.8656}
\newcommand{\valBTU}{0.9317}
\newcommand{\valBTV}{0.1313}
\newcommand{\valBTW}{0.0470}
\newcommand{\valBTX}{-0.0997}
\newcommand{\valBTY}{-0.0707}
\newcommand{\valBTZ}{0.9062}
\newcommand{\valBUA}{-0.0004}
\newcommand{\valBUB}{0.9242}
\newcommand{\valBUC}{0.0716}
\newcommand{\valBUD}{0.0474}
\newcommand{\valBUE}{-0.0342}
\newcommand{\valBUF}{-0.0153}
\newcommand{\valBUG}{0.9062}
\newcommand{\valBUH}{0.8967}
\newcommand{\valBUI}{0.1601}
\newcommand{\valBUJ}{0.0628}
\newcommand{\valBUK}{-0.1204}
\newcommand{\valBUL}{-0.0756}
\newcommand{\valBUM}{0.8862}
\newcommand{\valBUN}{-0.0085}
\newcommand{\valBUO}{0.8926}
\newcommand{\valBUP}{0.0726}
\newcommand{\valBUQ}{0.0713}
\newcommand{\valBUR}{-0.0115}
\newcommand{\valBUS}{0.0081}
\newcommand{\valBUT}{0.8688}
\newcommand{\valBUV}{0.9482}
\newcommand{\valBUW}{0.0534}
\newcommand{\valBUX}{0.0409}
\newcommand{\valBUY}{-0.0185}
\newcommand{\valBUZ}{-0.0071}
\newcommand{\valBVA}{0.9344}
\newcommand{\valBVB}{0.0106}
\newcommand{\valBVD}{0.9600}
\newcommand{\valBVE}{0.0603}
\newcommand{\valBVF}{0.0304}
\newcommand{\valBVG}{-0.0414}
\newcommand{\valBVH}{-0.0196}
\newcommand{\valBVI}{0.9469}
\newcommand{\valBVJ}{0.9354}
\newcommand{\valBVK}{0.1155}
\newcommand{\valBVL}{0.0713}
\newcommand{\valBVM}{-0.0524}
\newcommand{\valBVN}{-0.0369}
\newcommand{\valBVO}{0.8950}
\newcommand{\valBVP}{0.0145}
\newcommand{\valBVQ}{0.9317}
\newcommand{\valBVR}{0.1643}
\newcommand{\valBVS}{0.0568}
\newcommand{\valBVT}{-0.1256}
\newcommand{\valBVU}{-0.0916}
\newcommand{\valBVV}{0.9175}
\newcommand{\valBVW}{0.8983}
\newcommand{\valBVX}{0.1599}
\newcommand{\valBVY}{0.0855}
\newcommand{\valBVZ}{-0.0877}
\newcommand{\valBWA}{-0.0621}
\newcommand{\valBWB}{0.8838}
\newcommand{\valBWC}{0.0260}
\newcommand{\valBWD}{0.9127}
\newcommand{\valBWE}{0.2383}
\newcommand{\valBWF}{0.0595}
\newcommand{\valBWG}{-0.2067}
\newcommand{\valBWH}{-0.1530}
\newcommand{\valBWI}{0.9100}
\newcommand{\valBXY}{0.9060}
\newcommand{\valBXZ}{0.9065}
\newcommand{\valBYA}{---}
\newcommand{\valBYB}{0.8275}
\newcommand{\valBYC}{0.8337}
\newcommand{\valBYD}{---}
\newcommand{\valBYE}{0.0865}
\newcommand{\valBYF}{0.0859}
\newcommand{\valBYG}{---}
\newcommand{\valBYH}{0.7987}
\newcommand{\valBYI}{0.7950}
\newcommand{\valBYJ}{---}
\newcommand{\valBYK}{0.8156}
\newcommand{\valBYL}{0.8125}
\newcommand{\valBYM}{0.8125}
\newcommand{\valBYN}{0.1550}
\newcommand{\valBYO}{0.1549}
\newcommand{\valBYP}{0.1549}
\newcommand{\valBYQ}{0.2555}
\newcommand{\valBYR}{0.2667}
\newcommand{\valBYS}{0.2519}
\newcommand{\qwenGsmRawRisk}{0.1549}
\newcommand{\qwenGsmFrRisk}{0.0962}
\newcommand{\qwenGsmRfRisk}{0.1445}
\newcommand{\qwenGsmFitRisk}{0.0817}
\newcommand{\gemmaFitGapGsm}{$[0.0032, 0.0189]$}
\newcommand{\gemmaFitGapMath}{$[0.0025, 0.0261]$}
\newcommand{\gemmaFitGapOly}{$[0.0121, 0.0406]$}
\newcommand{\qwenMathClusterAuc}{[0.00196, 0.01359]}
\newcommand{\qwenMathClusterSel}{$[-0.08897, -0.05375]$}
\newcommand{\gemmaOlyClusterAuc}{$[-0.02676, -0.00064]$}
\newcommand{\gemmaOlyClusterSel}{[0.08863, 0.13962]}
\newcommand{\clusterMinTwentyK}{[0.00030, 0.03042]}
\newcommand{\clusterLastTwentyK}{$[-0.00257, 0.01124]$}
\newcommand{\clusterDrawsTwentyK}{20,000}
\newcommand{\clusterMinTwentyKLoRange}{0.00024--0.00038}
\newcommand{\crossDraws}{2,000}
\newcommand{\transferMinimum}{-8.503}
\newcommand{\stepList}{0, 16, 48, 96, 192, 224, 256}
\newcommand{\testList}{0, 16, 256}
\newcommand{\finalStep}{256}
\newcommand{\runSeed}{82}
\newcommand{\lateList}{192, 224, 256}
\newcommand{\passes}{16}
\newcommand{\qwenOrmSpan}{0.0262}
\newcommand{\qwenPrmSpan}{0.0018}
\newcommand{\qwenRange}{[-0.0004,+0.0002]}
\newcommand{\qwenRawLast}{69.17\%}
\newcommand{\qwenFitLast}{82.50\%}
\newcommand{\qwenRawEce}{0.3009}
\newcommand{\qwenFitEce}{0.0398}
\newcommand{\qwenMinPair}{226/130}
\newcommand{\qwenMinP}{$4.1\mathrm{e}{-}7$}
\newcommand{\qwenMinAcc}{78.83\%}
\newcommand{\qwenCredit}{112/113}
\newcommand{\qwenCreditP}{$1.00$}
\newcommand{\gemmaOrmSpan}{0.0015}
\newcommand{\gemmaPrmSpan}{0.0593}
\newcommand{\gemmaRange}{[-0.0519,+0.0000]}
\newcommand{\gemmaRawLast}{58.17\%}
\newcommand{\gemmaFitLast}{84.54\%}
\newcommand{\gemmaRawEce}{0.3704}
\newcommand{\gemmaFitEce}{0.0465}
\newcommand{\gemmaMinPair}{384/128}
\newcommand{\gemmaMinP}{$9.95\mathrm{e}{-}31$}
\newcommand{\gemmaMinAcc}{72.79\%}
\newcommand{\gemmaCredit}{247/284}
\newcommand{\gemmaCreditP}{$0.118$}
\newcommand{\testCount}{2,400}
\newcommand{\checkCount}{28}
\newcommand{\qwenPenalty}{+0.012 to +0.060}
\newcommand{\qwenLength}{77.2\%}
\newcommand{\qwenGain}{+0.0118}
\newcommand{\qwenCurve}{0.8860$\pm$0.0000 $\to$ 0.8955$\pm$0.0007 $\to$ 0.8978$\pm$0.0007}
\newcommand{\qwenMinStart}{80.5\%}
\newcommand{\qwenMinEnd}{81.9\%}
\newcommand{\qwenLastStart}{82.4\%}
\newcommand{\qwenLastEnd}{82.6\%}
\newcommand{\qwenORMStart}{82.5\%}
\newcommand{\qwenORMEnd}{79.2\%}
\newcommand{\gemmaPenalty}{+0.079 to +0.243}
\newcommand{\gemmaLength}{65.0\%}
\newcommand{\gemmaGain}{+0.1402}
\newcommand{\gemmaCurve}{0.7248$\pm$0.0000 $\to$ 0.8556$\pm$0.0022 $\to$ 0.8649$\pm$0.0002}
\newcommand{\gemmaMinStart}{60.2\%}
\newcommand{\gemmaMinEnd}{79.6\%}
\newcommand{\gemmaLastStart}{86.6\%}
\newcommand{\gemmaLastEnd}{83.2\%}
\newcommand{\gemmaORMStart}{83.0\%}
\newcommand{\gemmaORMEnd}{71.6\%}
\newcommand{\scaleRank}{8}
\newcommand{\scaleTrain}{1,024}
\newcommand{\scaleSeeds}{82, 83, 84}
\newcommand{\scaleSteps}{0, 64, 128, 256, 384}
\newcommand{\scaleTests}{0, 128, 384}
\newcommand{\scaleFinal}{384}
\newcommand{\scaleCal}{400}
\newcommand{\scaleDraws}{5,000}
\newcommand{\scaleChecks}{60}
\newcommand{\scaleMax}{+0.00033}

\newcommand{\riskRise}[2]{\ifdim#2pt>#1pt 1\else 0\fi}
\newcommand{\minPrmRises}{\the\numexpr
  \riskRise{\valLC}{\valBDU}+\riskRise{\valNU}{\valBFA}+\riskRise{\valQM}{\valBGG}+
  \riskRise{\valTE}{\valBHM}+\riskRise{\valVW}{\valBIS}+\riskRise{\valYO}{\valBJY}\relax}
\newtheorem{theorem}{Theorem}
\newtheorem{corollary}{Corollary}
\newtheorem{proposition}{Proposition}
\newcommand{\Sid}{\v{S}id\'ak}
\newcommand{\ind}{\mathbf{1}}
\newcommand{\E}{\mathbb E}
\newcommand{\risk}{\mathrm{AURC}}
\makeatletter
\newcommand{\widetable}[3]{\par\medskip\begingroup\centering\captionsetup{hypcap=false}%
\begin{minipage}{\linewidth}\centering\def\@captype{table}\caption{#2}\label{tab:#1}#3\end{minipage}\par\endgroup\medskip}
\makeatother
\icmltitlerunning{Decision Boundaries and Selective Risk in Reasoning Verification}
\begin{document}
\twocolumn[
\icmltitle{Decision Boundaries and Selective Risk in Reasoning Verification}
\icmlsetsymbol{equal}{*}
\begin{icmlauthorlist}
\icmlauthor{\AuthorZhong}{equal,zgc,casia}
\icmlauthor{\AuthorXu}{equal,cuhk}
\end{icmlauthorlist}
\icmlaffiliation{zgc}{\AffiliationZGC}
\icmlaffiliation{casia}{\AffiliationCASIA}
\icmlaffiliation{cuhk}{\AffiliationCUHK}
\icmlkeywords{selective prediction, reasoning, calibration}
\vskip 0.3in
]
\printAffiliationsAndNotice{\icmlEqualContribution}
\raggedbottom
\begin{abstract}

A reasoning verifier may confidently reject a correct proof even when it ranks every correct proof above every flawed one. We study policies that defer verdicts nearest a score threshold and trust both tails. Moving the threshold changes which verdicts are wrong and when errors enter the risk--coverage curve. At a smooth Bayes crossing, the direct penalty in area under this curve (AURC) is cubic in the displacement. Under stronger regularity, reordering has a linear effect whenever the two tails differ in weighted Bayes error. Reordering accounts for \orderLow{}--\orderHigh{} of the observed AURC reduction from fitting outcome verifiers on two model families. The initial comparison with process verifiers found no AURC gap large enough to declare a winner. Training on \scaleTrain{} PRM800K traces raises minimum-step AUROC by $\gemmaGain{}$ on Gemma and $\qwenGain{}$ on Qwen. Even then, fitting the cut reduces selective risk in both families. Reordering accounts for most of the estimated gain, although only Qwen's interval excludes an equal split. Adding log length lowers accuracy on both.

\end{abstract}

\section{Introduction}
If a verifier scores every valid solution above every invalid one, search succeeds whenever a valid candidate is available. Yet a threshold inside the valid region rejects some correct solutions with high confidence, and a reviewer who inspects only borderline cases will miss those errors.

The distinction matters when deciding how to spend a fixed budget for inference or review \citep{snell2025scaling,cobbe2021gsm8k}. Step supervision tells a model where a derivation first goes wrong \citep{lightman2024verify,uesato2022process,wang2024mathshepherd}, but gives no guarantee that the score at the end of the derivation has the right decision threshold.

In comparing outcome reward models (ORMs) and process reward models (PRMs), we ask two questions. Does better separation of valid and invalid traces by signed score (AUROC) imply lower average error across retained prefixes (AURC)? How much can moving the cut alone change that error?

We order verdicts by distance from the cut, treating confident rejections and confident acceptances alike, whereas in a search ranking even a very confident rejection places a candidate last. To compare two review queues, we measure error among the verdicts trusted at a fixed budget and then average error over budgets, two comparisons that can disagree even on a single head.
\begin{figure*}[t]
\centering
\includegraphics{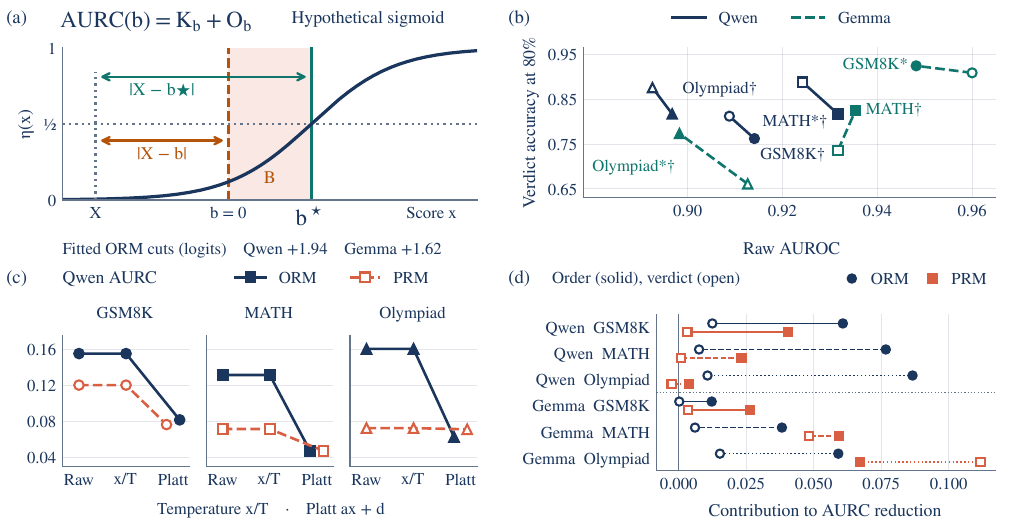}

\caption{(a) The hypothetical posterior illustrates disagreement band $B$. The fitted ORM cuts come from held-out logits. (b) Lines connect last step (open) to ORM (filled) on the calibration panel. Stars ($*$) mark paired \ciLevel{} DeLong intervals excluding zero for AUROC; daggers ($\dagger$) mark paired \ciLevel{} problem-cluster intervals excluding zero for \selAt{}. (c) Fits reuse Qwen margins. (d) Each segment joins the order and verdict contributions to the AURC reduction for one head. A negative contribution increases risk.}

\label{fig:raw}
\end{figure*}

A cut can reverse the confidence order of two traces without changing either verdict. As the cut moves right, a rejected trace looks more certain while an accepted trace looks less certain. We show that the cumulative effect of these exchanges can dominate the direct cost of wrong verdicts even arbitrarily close to the accuracy-optimal cut.

We use two controls to separate a change of scale from a change of origin. Temperature scaling can improve probability estimates without moving the queue at all, whereas a positive affine map with an intercept can move the origin without changing any pairwise comparison of signed scores. This lets us test a decision policy without changing what the verifier learned about the relative quality of solutions.

We first hold the margins of \modelNames{} fixed on \cleanN{} ProcessBench traces from \clusterN{} problems (Figure~\ref{fig:raw}). Crossing the original and fitted orders with the two sets of verdicts isolates the contribution of each change. We then train on \scaleTrain{} traces per seed and ask whether better discrimination removes the need to move the cut. Comparing the minimum and last margins of the same process verifier separates the effect of aggregation from the effect of changing the training labels. On Gemma the two rules benefit from fitting for different reasons.

\section{Selective Risk Under Two-Sided Confidence}\label{sec:theory}
Let $Y=1$ denote a valid chain and let $X$ have density $f$. Suppose $\eta(x)=\Pr(Y=1\mid X=x)$ crosses $1/2$ once, from below, at $b^\star$, allowing weak inequalities on either side of the crossing. Under symmetric loss the Bayes verdict given $X$ is $\ind\{X\ge b^\star\}$. Write
\[
 e_b=\ind\{\ind\{X\ge b\}\ne Y\},\qquad D_b=|X-b|.
\]
For an independent draw $X'$ define
$G_b(x)=\Pr(|X'-b|\ge |x-b|)$.
Since small values of $G_b$ indicate high confidence, we retain the set $A_c^b=\{x:G_b(x)\le c\}$, which has probability $c$ for $0<c\le1$. Its risk is
\[
 R_b(c)=\E[e_b\ind\{X\in A_c^b\}]/c.
\]
Let $B$ be the interval between the cuts, $s(x)=|2\eta(x)-1|$, and $w=\int_B sf\,dx$.
For $U=G_b(X)$, the population identity of \citet{zhou2025aurc} gives $\risk(b)=\int_0^1R_b(c)\,dc=\E[e_b(-\log U)]$. We split that risk at the Bayes cut and bound the cost of displacing it.

\begin{theorem}[Boundary penalty]\label{thm:decomp}
Write $\delta=|b-b^\star|$. Then $\risk(b)=K_b+O_b$, with
\begin{align*}
 K_b&=\E[e_{b^\star}(-\log U)],\\
 O_b&=\E[\ind\{X\in B\}s(X)(-\log U)].
\end{align*}
Always $0\le O_b\le w(1-\log w)$ by continuity at zero. If $\eta$ is $\ell$-Lipschitz, $f\le M$ and $2M\delta<1$, then
\[
 O_b\le\frac{2\ell M^2}{3(1-2M\delta)}\delta^3.
\]
If $f$ is also continuous and $\eta$ differentiable at $b^\star$,
\[
 O_b=\tfrac23\eta'(b^\star)f(b^\star)^2\delta^3+o(\delta^3).
\]
\end{theorem}
\paragraph{Why the cubic rate?}
The disagreement band has mass $O(\delta)$ and conditional excess loss $O(\delta)$, but scores in this band lie so close to the new cut that they enter only near full coverage. Their logarithmic weights contribute a third factor of order $\delta$, sharpening the generic $O(\delta^2\log(1/\delta))$ bound. The Bayes errors in $K_b$ can also change rank, so the bound applies only to $O_b$ (Appendix~\ref{app:proofs}).

\subsection{When reordering dominates}
Let $m=b^\star$, $h=b-m$ and $q(x)=\min\{\eta(x),1-\eta(x)\}$. For $u>0$, write $f_\pm=f(m\pm u)$, $\eta_\pm=\eta(m\pm u)$ and $G_\star(u)=\Pr(|X-m|\ge u)$.

\begin{theorem}[Sensitivity to the confidence order]\label{thm:rank}
Suppose $f>0$ on $\mathbb R$, both $f$ and $\eta$ are continuously differentiable, $|(\log f)'|\le M$ for some $M>0$ and $\eta'$ is bounded. Then
\begin{align*}
K_b-K_m&=\kappa h+O(\delta^2),\\
\kappa=K'(m)&=2\int_0^\infty\frac{f_+f_-}{G_\star(u)}
  [\eta_--(1-\eta_+)]\,du .
\end{align*}
If $\kappa\ne0$, the magnitude of the reordering effect is $\Theta(\delta)$ and dominates the $O(\delta^3)$ verdict penalty. Moving against the derivative strictly lowers AURC for sufficiently small shifts.
\end{theorem}

A rightward shift gives more weight to the left member of each equidistant pair. If $\kappa\ne0$, the linear term $\kappa h$ dominates the quadratic remainder, so any AURC minimizer $b_{\mathrm{opt}}$ differs from $m$. A local risk reduction costs $\eta'(m)f(m)\delta^2+o(\delta^2)$ in accuracy.

\paragraph{Order can dominate even under symmetry.}
Asymmetries at different radii can cancel. For a logistic posterior $\eta(x)=\sigma(a(x-m))$, $a>0$, equal-distance errors match, so $\kappa=0$ for any admissible $f$ and $m$ minimizes risk at every coverage. With $W_m(u)=f_+f_-/G_\star(u)$, the paired derivative in Appendix~\ref{app:rankproof} gives $K''(m)=4\int_0^\infty\frac{f_+f_-}{G_\star(u)}\eta'(m+u)\,du>0$. Recovering $m$ from a raw cut $m+h$ thus saves $\Theta(\delta^2)$ in ranking risk. On the disagreement band, excess loss scales with distance to $m$ and the log weight with distance to the ordering cut. Hence the attribution in Section~\ref{sec:ranking} gives $A=-\Theta(\delta^2)$ and $V=-\Theta(\delta^3)$, so $A/D\to100\%$ as $\delta\to0$ even without tail asymmetry.

\subsection{Ranking and selective risk}

\begin{corollary}[Constructive reversal]\label{cor:flip}
For each $0<\epsilon<(1-\log 2)/2$, two scores on a common balanced binary-label distribution can have AUROCs $1$ and $1-\epsilon$ and respective AURCs $(1-\log 2)/2$ and $\epsilon$. The perfect ranker uses an endpoint cut and predicts almost every case negative.
\end{corollary}

The perfect score is uniform on $[-1,1]$, with label determined by its sign. Placing the cut at the upper endpoint makes every positive example an error, but those errors occur only in the least confident half. The other score has the correct cut and a sign corrupted independently of its magnitude, so its error rate is constant across coverage. The extreme threshold makes the reversal explicit without assuming either score resembles the margins of a trained verifier.

\paragraph{Finite samples.}
For confidence order $\pi_i$ and verdict policy $j$, averaging all nonempty prefix risks gives
\[
 R_{ij}=\sum_{k=1}^n w_k e^j_{\pi_i(k)},\qquad
 w_k=\frac1n\sum_{m=k}^n\frac1m.
\]
In the error vector $e^j$, early mistakes receive more weight because they enter more prefixes of the confidence ranking.

For example, swapping an error at position $k$ with a correct verdict at position $h>k$ reduces AURC by
\[
 w_k-w_h=\frac1n\sum_{m=k}^{h-1}\frac1m.
\]
This swap preserves accuracy on the entire set and on any prefix containing both positions, yet it can change the average risk appreciably if the earlier rank is close to the front. This distinction matters when a fixed review budget covers only a small fraction of the list.

\subsection{Which transformations matter?}
\begin{proposition}[Temperature and intercept]\label{prop:invariance}
For $T>0$, $\sigma((x-b)/T)$ preserves verdicts at probability $1/2$ and confidence ranks by absolute deviation from $1/2$. A Platt fit $\sigma(ax+d)$ with $a>0$ gives cut $\hat b=-d/a$. For correctly specified unpenalized logistic regression with consistent coefficients and positive limiting slope, $\hat b\to b^\star$ and $O_{\hat b}\to0$ in probability.
\end{proposition}

Our trace fits minimize mean binary log loss with fixed $10^{-4}$ ridge on both coefficients, so this consistency claim need not apply. For scores on opposite sides of both cuts, confidence order reverses when the cut passes their midpoint, even if neither verdict changes.

For two scores satisfying $x_1<b<x_2$, the distances to the cut differ by $2b-x_1-x_2$. As $b$ increases, the negative verdict moves up the confidence ranking relative to the positive one, whereas two verdicts that remain on the same side of the cut cannot reverse in this way. In particular, knowing only which verdicts flipped is insufficient to reconstruct the change in selective risk.

\section{Evaluation Design}\label{sec:setup}

We evaluate binary judgments of entire reasoning traces on ProcessBench \citep{zheng2024processbench}. A trace with a reasoning error is invalid even if its final answer is correct. We use GSM8K ($n=\nGrade$), MATH ($n=\nMath$) and OlympiadBench ($n=\nOlympiad$) \citep{cobbe2021gsm8k,hendrycks2021math}.

The ORM judges the entire solution. The PRM judges each step given its prefix. We use its last margin for the head comparison and the minimum over steps to detect errors at any prefix. Each margin subtracts the INVALID logit from the VALID logit. A nonnegative value predicts validity.

\paragraph{Training.}

For the fixed-margin comparison we fit \modelNames{} \citep{qwen2026qwen35,gemmateam2026gemma4} with separate rank-\adapterRank{} LoRA adapters \citep{hu2022lora}. Each uses \trainN{} PRM800K traces, \updatesN{} AdamW updates, batch size \batchN{} and learning rate $4\times10^{-6}$. With disjoint problems across training, calibration and testing, ORM learns trace validity while PRM weights steps equally within traces.

We fit one map per head on \calSize{} held-out traces and apply it unchanged to all subsets. This prevents differences in the evaluation labels from entering the cut. The test subsets can still differ in topic and prevalence of valid chains.

\paragraph{Training at larger scale.}
For each seed in $\{\scaleSeeds{}\}$ we train separate rank-\scaleRank{} LoRA adapters on \scaleTrain{} traces from the official PRM800K training file \texttt{phase2\_train.jsonl}. We evaluate calibration and WikiText-2 retention at steps \scaleSteps{}. At steps \scaleTests{} we also score \testCount{} ProcessBench traces. At each checkpoint we fit a separate Platt map for each score on \scaleCal{} calibration traces. The initial scores come from the backbone without adaptation.

\paragraph{What the comparisons isolate.}
Within a checkpoint, moving the cut keeps the margins fixed. Across checkpoints, both the margins and their fitted cuts can change. We compare each head to its own starting point because the outcome and process prompts already differ before training. Appendix~\ref{app:pilot} reports a separate single-seed experiment that repeats the smaller training sample.

\paragraph{Frozen comparison.}

The original comparison used a fixed rule across all family and subset pairs. Winning required a common sign for fitted ORM minus PRM AURC, magnitude at least $\gapThreshold{}$ and paired \ciLevel{} row intervals excluding zero in that direction in all \nCells{} cells.

\begin{table*}[t]
\centering

\caption{\textbf{Fixed-margin comparison.} Raw and Platt columns give AURC before and after fitting. Intervals are paired \ciLevel{} trace bootstrap intervals for the change. Sel. gives fitted accuracy at $80\%$ coverage. Gap is fitted ORM minus last-step PRM AURC. Each pair shares its test traces with Table~\ref{tab:effects}.}

\label{tab:primary}
\begingroup\small\setlength{\tabcolsep}{1.8pt}
\begin{tabular*}{\linewidth}{@{\extracolsep{\fill}}lllrrrrrr@{}}
\toprule
Model / seed & Subset & Head & AUROC & Raw & Platt & $\Delta$AURC 95\% CI & Sel. & Gap \\
\midrule
Qwen \valBSB{} & GSM8K & ORM & \valBTG{} & \valBTH{} & \valBTI{} & $[\valBTJ{}, \valBTK{}]$ & \valBTL{} & \valBTM{} \\
 &  & PRM & \valBTO{} & \valBTP{} & \valBTQ{} & $[\valBTR{}, \valBTS{}]$ & \valBTT{} &  \\
 & MATH & ORM & \valBTU{} & \valBTV{} & \valBTW{} & $[\valBTX{}, \valBTY{}]$ & \valBTZ{} & $\valBUA{}$ \\
 &  & PRM & \valBUB{} & \valBUC{} & \valBUD{} & $[\valBUE{}, \valBUF{}]$ & \valBUG{} &  \\
 & OlympiadBench & ORM & \valBUH{} & \valBUI{} & \valBUJ{} & $[\valBUK{}, \valBUL{}]$ & \valBUM{} & $\valBUN{}$ \\
 &  & PRM & \valBUO{} & \valBUP{} & \valBUQ{} & $[\valBUR{}, \valBUS{}]$ & \valBUT{} &  \\
\addlinespace
Gemma \valBSB{} & GSM8K & ORM & \valBUV{} & \valBUW{} & \valBUX{} & $[\valBUY{}, \valBUZ{}]$ & \valBVA{} & \valBVB{} \\
 &  & PRM & \valBVD{} & \valBVE{} & \valBVF{} & $[\valBVG{}, \valBVH{}]$ & \valBVI{} &  \\
 & MATH & ORM & \valBVJ{} & \valBVK{} & \valBVL{} & $[\valBVM{}, \valBVN{}]$ & \valBVO{} & \valBVP{} \\
 &  & PRM & \valBVQ{} & \valBVR{} & \valBVS{} & $[\valBVT{}, \valBVU{}]$ & \valBVV{} &  \\
 & OlympiadBench & ORM & \valBVW{} & \valBVX{} & \valBVY{} & $[\valBVZ{}, \valBWA{}]$ & \valBWB{} & \valBWC{} \\
 &  & PRM & \valBWD{} & \valBWE{} & \valBWF{} & $[\valBWG{}, \valBWH{}]$ & \valBWI{} &  \\\bottomrule\end{tabular*}\endgroup

\end{table*}
\paragraph{Scoring and calibration.}

We sort by absolute transformed margin, breaking ties by a seeded hash of the trace identifier, and round the retained count to the nearest integer. Expected calibration error (ECE) weights the absolute difference between predicted and observed validity in each probability bin by its frequency.

We use paired DeLong and bootstrap intervals for AUROC \citep{delong1988comparing} and Holm adjustment for multiple tests \citep{holm1979simple}. Paired resampling keeps heads together and reselects the best process rule for oracle comparisons.

Retained accuracy divides the number of correct retained verdicts by the number retained, so deferred cases do not enter the denominator. Under retained-and-correct credit, a deferred case receives zero credit, so every input contributes a paired binary observation even if one policy keeps it and the other defers it. The resulting McNemar test and the interval for a single policy's retained accuracy answer different questions.

\section{What Changes When the Cut Moves?}\label{sec:ranking}
Table~\ref{tab:primary} compares heads at the same training budget. Signed ranking and review quality disagree most sharply when a head places too many errors on one side of the cut. The raw margin then treats those errors as confident predictions and passes them over for review.

\begin{table*}[t]
\centering
\caption{\textbf{Boundary interventions and kept error modes.} Accuracy and \selAt{} are percentages. Changes are Platt minus raw, with retained accuracy in percentage points. The fitted AURC gap is ORM minus PRM. Full $p$ gives paired McNemar tests of full accuracy, Holm-adjusted across six cells per head. Kept FA reports false acceptances among \selAt{} retained traces (Raw$\to$Platt).}
\label{tab:effects}
\begingroup\small\setlength{\tabcolsep}{1.8pt}
\begin{tabular*}{\linewidth}{@{\extracolsep{\fill}}lllrrrrrrl@{}}
\toprule
Family & Subset & Head & Acc. (\%) & Sel. (\%) & $\Delta$Sel. (pp) & $\Delta$AURC & Full $p$ & ORM $-$ PRM & Kept FA \\
\midrule
Qwen & GSM8K & ORM & 72.5$\to$80.8 & 76.25$\to$86.88 & $+10.625$ & $-0.0732$ & $\rawHolmA{}$ & \valAAN{} & 75$\to$37 \\
 &  & PRM & 77.8$\to$82.0 & 81.25$\to$86.56 & $+5.312$ & $-0.0436$ & \rawHolmB{} &  & 57$\to$37 \\
Qwen & MATH & ORM & 78.7$\to$83.7 & 81.75$\to$90.62 & $+8.875$ & $-0.0843$ & $\rawHolmC{}$ & $\valAAQ{}$ & 144$\to$59 \\
 &  & PRM & 83.4$\to$84.5 & 88.88$\to$90.62 & $+1.750$ & $-0.0242$ & \rawHolmD{} &  & 73$\to$41 \\
Qwen & OlympiadBench & ORM & 77.4$\to$82.8 & 81.75$\to$88.62 & $+6.875$ & $-0.0973$ & $\rawHolmE{}$ & $\valAAT{}$ & 133$\to$45 \\
 &  & PRM & 82.5$\to$80.1 & 87.62$\to$86.88 & $-0.750$ & $-0.0013$ & \rawHolmF{} &  & 54$\to$17 \\
\addlinespace
Gemma & GSM8K & ORM & 88.0$\to$89.2 & 92.50$\to$93.44 & $+0.937$ & $-0.0124$ & \rawHolmH{} & \valABG{} & 23$\to$20 \\
 &  & PRM & 85.5$\to$90.8 & 90.94$\to$94.69 & $+3.750$ & $-0.0299$ & $\rawHolmI{}$ &  & 29$\to$16 \\
Gemma & MATH & ORM & 77.9$\to$83.9 & 82.50$\to$89.50 & $+7.000$ & $-0.0443$ & $\rawHolmJ{}$ & \valABJ{} & 135$\to$78 \\
 &  & PRM & 68.5$\to$85.7 & 73.62$\to$91.75 & $+18.125$ & $-0.1076$ & $\rawHolmK{}$ &  & 207$\to$52 \\
Gemma & OlympiadBench & ORM & 73.3$\to$82.5 & 77.38$\to$88.38 & $+11.000$ & $-0.0744$ & $\rawHolmL{}$ & \valABM{} & 165$\to$63 \\
 &  & PRM & 60.8$\to$85.5 & 66.12$\to$91.00 & $+24.875$ & $-0.1788$ & $\rawHolmM{}$ &  & 267$\to$24 \\
\bottomrule\end{tabular*}\endgroup

\end{table*}

\subsection{Moving the verdict boundary}\label{sec:fit}
\begin{figure*}[t]
\centering
\includegraphics{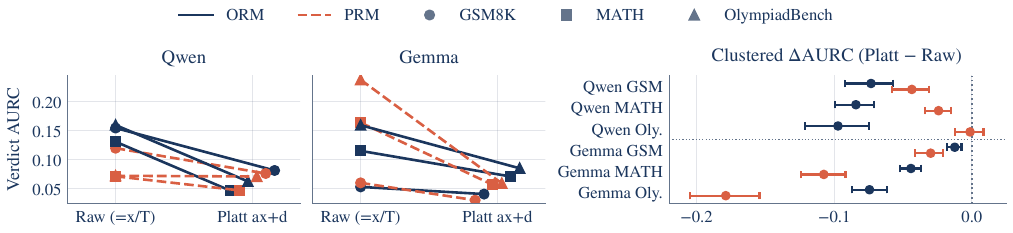}
\caption{Temperature scaling leaves AURC unchanged. The left and middle panels compare raw and Platt risks. Paired \ciLevel{} problem-cluster intervals for Platt minus raw AURC (right) fall below zero in all ORM cells and all PRM cells except Qwen OlympiadBench.}
\label{fig:calibration}
\end{figure*}

\paragraph{Temperature control.}
Each head reuses one fit from \calSize{} disjoint PRM800K rows across all subsets, and with identical weights, $x/T$ preserves verdicts and ranks (Figure~\ref{fig:calibration}). Mean ECE falls by \eceDrop{} across twelve cells but rises in four of six Qwen cells. Tables~\ref{tab:refits} and~\ref{tab:bridge} separate fit uncertainty from differences across panels.

\paragraph{Moving the cut and failure modes.}
At the raw zero cut, \selAt{} errors are mostly false acceptances (FA), \qwenOrmFaShareRaw{} for Qwen ORM, \qwenPrmFaShareRaw{} for Qwen PRM, \gemmaOrmFaShareRaw{} for Gemma ORM and \gemmaPrmFaShareRaw{} for Gemma PRM (Table~\ref{tab:effects}). Across all \cleanN{} traces, shifting the threshold reduces kept FA for both heads in both families (\qwenOrmFaRaw{}$\to$\qwenOrmFaFit{} Qwen ORM, \qwenPrmFaRaw{}$\to$\qwenPrmFaFit{} Qwen PRM, \gemmaOrmFaRaw{}$\to$\gemmaOrmFaFit{} Gemma ORM, \gemmaPrmFaRaw{}$\to$\gemmaPrmFaFit{} Gemma PRM) while increasing false rejections (FR). Gemma PRM on OlympiadBench shows the largest \selAt{} gain ($\plattRawGain{}$ percentage points, retained-and-correct $p_{\rm Holm}=\plattRawHolm{}$). The paired full-accuracy test gives $p_{\rm Holm}=\plattFullHolm{}$. Conversely, Qwen PRM on OlympiadBench overshoots (\olyPrmFaRaw{}$\to$\olyPrmFaFit{} FA vs.\ \olyPrmFrRaw{}$\to$\olyPrmFrFit{} FR), losing full accuracy (\olyRawAcc{} to \olyFitAcc{}) and \selAt{} (\olyRawSel{} to \olyFitSel{}) even as AURC falls from \olyRawRisk{} to \olyFitRisk{}.

\paragraph{Why the split?}
Moving one early error later reduces risk at every intervening prefix, a gain that can outweigh new mistakes near the cut. Full accuracy counts each mistake equally, and \selAt{} ignores moves entirely inside its retained prefix.

\paragraph{Comparing fitted heads.}
AUROC and AURC favor different heads in five of six raw comparisons and two fitted ones (Qwen GSM8K and Gemma MATH). Nominal fitted AURC contrasts favor PRM on all three Gemma subsets (\gemmaFitGapGsm{} GSM8K, \gemmaFitGapMath{} MATH, \gemmaFitGapOly{} OlympiadBench; Table~\ref{tab:comparisons}, Figure~\ref{fig:differences}), yet the prespecified cross-family gate remained \mbox{\gapVerdict{}} ($\maxGap{}<\gapThreshold{}$). An intercept alone matched Platt within $\shiftBound{}$ AURC on seed \runSeed{}, although we conducted no formal test of equivalence.

On Gemma GSM8K, ORM and PRM start at \exampleOrmRaw{} and \examplePrmRaw{} AURC, respectively, and fitting reduces their risks to \exampleOrmPlatt{} and \examplePrmPlatt{}. PRM gains more than ORM and takes the lead, illustrating how the relative ranking of the heads can change without clearing the prespecified threshold.

\paragraph{Paired AUROC and marginal cluster contrasts.}
Against last-step PRM, paired DeLong intervals favor ORM on Qwen MATH and PRM on Gemma GSM8K and OlympiadBench. On the same calibration panel, marginal \ciLevel{} problem-cluster intervals likewise separate AUROC and \selAt{} on Qwen MATH (AUROC \qwenMathClusterAuc{}, \selAt{} \qwenMathClusterSel{}) and Gemma OlympiadBench (AUROC \gemmaOlyClusterAuc{}, \selAt{} \gemmaOlyClusterSel{}; Figure~\ref{fig:raw}(b)).

\paragraph{Dependence within problems.}
Resampling \clusterN{} problems within subsets (\clusterDraws{} draws) gives \ciLevel{} intervals below zero for Platt minus raw AURC in \clusterOrm{}/\nCells{} ORM and \clusterPrm{}/\nCells{} PRM cells (Table~\ref{tab:paired}).

Global Platt calibration worsens min-PRM AURC relative to the raw cut in \minPrmRises{}/\nCells{} cells (Tables~\ref{tab:detail}--\ref{tab:decomposition}).

\paragraph{Order or verdict?}

We cross raw ($r$) and fitted ($f$) orders and verdicts without assuming either cut is optimal. For change $D=R_{ff}-R_{rr}$, the symmetric two-factor Shapley attribution gives
\[
 A=0.5[(R_{fr}-R_{rr})+(R_{ff}-R_{rf})],\quad V=D-A.
\]
Order ($A$) and verdicts ($V$) split the interaction $I=R_{ff}-R_{fr}-R_{rf}+R_{rr}$ equally, so $A-V=R_{fr}-R_{rf}$. Order accounts for \orderLow{} to \orderHigh{} of the ORM reduction, with cluster intervals favoring order in \diffWins{}/\nCells{} cells (Tables~\ref{tab:crossed} and~\ref{tab:attribution}). Neither policy identifies $b^\star$.

\paragraph{A crossed example.}
Starting from \qwenGsmRawRisk{} AURC for Qwen GSM8K ORM, the fitted order alone lowers risk to \qwenGsmFrRisk{} with raw verdicts. Keeping the raw order and changing only the verdicts lowers risk to \qwenGsmRfRisk{}, while changing both gives \qwenGsmFitRisk{}. All four risks use identical labels and margins. The first change preserves even the number of errors and illustrates the cost of placing those errors early.

\paragraph{Why the head matters.}
On Qwen OlympiadBench, reordering last-step verdicts lowers risk but the verdict changes offset much of that gain. A share computed by dividing by the small net change would be unstable. On Gemma OlympiadBench, correcting verdicts contributes more than changing the order (Table~\ref{tab:process}). The local expansion places no restriction on the ratio for these finite displacements.

\paragraph{Which cut to fit?}
We compare Platt with thresholds chosen to maximize full or retained accuracy or minimize AURC on calibration traces. We search every observed score and pairwise midpoint, including exact ties, and one representative of each intervening and exterior interval. Among equally good candidates we choose the closest to Platt, then the lower cut. We include Platt itself. Appendix~\ref{app:objectives} reports the resulting policies on each subset.

On Qwen GSM8K, fitting for calibration AURC puts the cut below Platt for ORM and leaves more false acceptances among the retained traces. Maximizing calibration accuracy instead raises the cut and reduces retained false acceptances, at the cost of more false rejections. On Gemma OlympiadBench the PRM cut chosen for retained accuracy improves held-out AURC over Platt while reducing retained accuracy. Optimizing a particular coverage on one sample need not improve that same coverage on another.

\section{What Survives Further Training?}\label{sec:budget}
\begin{table*}[t]
\centering
\caption{\textbf{Discrimination and the value of moving the cut.} $\Delta$AUROC compares step \scaleFinal{} with initialization. The remaining columns compare fitted and raw cuts at step \scaleFinal{} on the same margins. We report reductions as positive ($-D=R_{rr}-R_{ff}$) and joint \ciLevel{} intervals in brackets. The order share is unchanged by this sign convention. We omit ORM shares because the interval for the denominator spans zero.}
\label{tab:scaled}
\begingroup\small\begin{tabular*}{\linewidth}{@{\extracolsep{\fill}}llrrr@{}}
\toprule
Family & Head & $\Delta$AUROC & AURC reduction $-D$ & Order share $A/D$\\
\midrule
Qwen & Min & $+0.0118$ & $+0.0802\,[+0.0663, +0.0921]$ & $0.842\,[0.791, 0.918]$\\
Qwen & Last & $+0.0024$ & $+0.1610\,[+0.1441, +0.1773]$ & $0.511\,[0.436, 0.574]$\\
Qwen & ORM & $+0.0013$ & $+0.0037\,[-0.0149, +0.0221]$ & NA\\
Gemma & Min & $+0.1402$ & $+0.0371\,[+0.0104, +0.0480]$ & $0.723\,[0.479, 0.839]$\\
Gemma & Last & $-0.0214$ & $+0.1997\,[+0.1816, +0.2170]$ & $0.138\,[0.073, 0.202]$\\
Gemma & ORM & $-0.0032$ & $-0.0062\,[-0.0248, +0.0109]$ & NA\\
\bottomrule\end{tabular*}\endgroup

\end{table*}

\paragraph{Learning to recognize a bad prefix.}
The minimum step score improves most on Gemma. At steps \scaleTests{}, its mean AUROC follows \gemmaCurve{} on Gemma and \qwenCurve{} on Qwen (mean $\pm$ standard error across seeds). Platt accuracy rises from \gemmaMinStart{} to \gemmaMinEnd{} on Gemma and from \qwenMinStart{} to \qwenMinEnd{} on Qwen (Table~\ref{tab:learning}). The largest gain comes early. Later updates improve the minimum only slightly, even on Gemma.

\paragraph{How much does the cut still matter?}
A higher AUROC tells us that a randomly chosen valid trace more often outranks an invalid one. It does not tell us whether the errors that remain lie close enough to the cut for a reviewer to catch them. We therefore compare the raw and fitted queues again after \scaleFinal{} updates (Table~\ref{tab:scaled}).

We resample the \scaleCal{} calibration units and \clusterN{} test problems independently in a joint bootstrap with \scaleDraws{} draws. Refitting the cut in each draw propagates uncertainty in the boundary to the order and verdict components. The intervals describe sampling variation conditional on the trained adapters. The standard errors in Table~\ref{tab:learning} instead describe variation across seeds.

For the minimum, moving the cut reduces AURC in both families. The order contribution exceeds the verdict contribution at both point estimates. Only Qwen's interval lies entirely above one half. Gemma's interval also allows an even split, so the strength of evidence differs despite agreement in direction.

\paragraph{Same adapter, different errors.}
Gemma's last margin gives the largest reduction in the table, yet most of it comes from changing verdicts. Taking the minimum instead gives every earlier prefix a chance to determine the verdict. A low early margin can keep a trace on the rejection side of both cuts while changing its priority relative to accepted traces. The crossed comparison counts this change even when the two policies reject exactly the same trace. On Qwen the last margin gives a nearly even split. Neither ORM shows a clear reduction.

\paragraph{Can length explain the gain?}
Long traces offer more opportunities for one low score. If the main transfer problem were a systematic drift of the minimum with step count $L$, a natural correction would fit $ax+d+c\log L$ on PRM800K. This correction lets two solutions with identical minimum scores receive different verdicts solely because one has more steps.

On ProcessBench the correction lowers final accuracy from \qwenMinEnd{} to \qwenLength{} on Qwen and from \gemmaMinEnd{} to \gemmaLength{} on Gemma. AURC rises in every subset, by \qwenPenalty{} on Qwen and \gemmaPenalty{} on Gemma. Thus the extra term harms both the verdicts and the queue. A single log-length adjustment fails to capture how the relation between prefix scores and correctness changes across datasets. This leaves open nonlinear effects of length and differences in problem difficulty.

\paragraph{Calibration overfitting.}
The outcome models illustrate a different failure. Calibration loss falls in both families while ProcessBench Platt accuracy drops from \gemmaORMStart{} to \gemmaORMEnd{} on Gemma and from \qwenORMStart{} to \qwenORMEnd{} on Qwen. Their small changes in AUROC cannot describe this loss of accuracy at the fitted boundary. The last margin shows why this diagnosis must be specific to the model. Gemma's Platt accuracy falls from \gemmaLastStart{} to \gemmaLastEnd{} even as calibration loss improves. Its AUROC also falls, so no change of cut can recover the original ranking. On Qwen the same rule moves from \qwenLastStart{} to \qwenLastEnd{}, with little evidence of a comparable decline. Selecting a checkpoint by source loss can therefore favor a worse decision rule on the target distribution.

\paragraph{Retention.}
All \scaleChecks{}/\scaleChecks{} WikiText-2 checks pass. The largest increase in token loss is $\scaleMax{}$ nats against a limit of $\guard{}$. Stable loss on unrelated prose can coexist with a substantial change in which mathematical solutions the verifier accepts.

\section{Related Work}\label{sec:related}

\paragraph{Process and outcome verifiers.}
Explicit reasoning steps expose intermediate claims that a verifier can check \citep{wei2022chain}. Outcome supervision labels a whole solution \citep{cobbe2021gsm8k}, whereas process supervision labels each step \citep{uesato2022process}. Human step labels made process supervision competitive at scale \citep{lightman2024verify}, and automated step labels followed \citep{wang2024mathshepherd,luo2024omegaprm,setlur2025rewarding}. ProcessBench measures step-error identification directly \citep{zheng2024processbench}, and studies of verifier training stress the importance of label construction \citep{zhang2025lessons}. Generative and value-based verifiers blur the line \citep{zhang2025generative,yu2024ovm,hosseini2024vstar}. We hold scores fixed and vary the cut.

\paragraph{Test-time verification.}

Best-of-$N$ with a verifier, self-consistency and search all depend on the verifier's ordering \citep{cobbe2021gsm8k,wang2023selfconsistency,yao2023tree,brown2024monkeys,snell2025scaling,wu2025inference}. Reward models are also optimised against, which makes their errors exploitable \citep{stiennon2020summarize,gao2023scaling,ouyang2022training,christiano2017deep,lambert2025rewardbench}. Self-verification is not a free substitute \citep{huang2024cannot}. Our review policy ranks the reliability of both positive and negative judgments.

\paragraph{Selective prediction and abstention.}
The reject option dates to \citet{chow1970optimum}. Work on consistent surrogates and optimal selection \citep{herbei2006classification,bartlett2008reject,cortes2016rejection,elyaniv2010foundations,franc2023optimal,heng2026abstain} complements empirical studies of selective networks \citep{geifman2017selective,geifman2019selectivenet,geifman2019bias}. Confidence scores can use softmax probabilities or features \citep{hendrycks2017baseline,jiang2018trust}. Selective question answering often targets response correctness or uncertainty \citep{kamath2020selective,kadavath2022know,lin2022teaching,tian2023just,xiong2024can,kuhn2023semantic}, whereas our review policy also retains confident negative verdicts.

\paragraph{Risk and coverage.}
\citet{zhou2025aurc} express population AURC as a logarithmically reweighted risk. Theorem~\ref{thm:decomp} separates the excess loss relative to Bayes verdicts in that same order and gives its cubic local rate. To account for the sensitivity of comparisons to metric choice \citep{traub2024overcoming}, we pair AURC with full and fixed-coverage accuracy because each places different weights on errors.

\paragraph{Calibration.}
Platt scaling fits a two-parameter sigmoid \citep{platt1999probabilistic}, a model that isotonic, beta and Dirichlet maps generalize \citep{zadrozny2001obtaining,niculescu2005predicting,kull2017beta,kull2019dirichlet}. Temperature scaling is the one-parameter special case popularised by \citet{guo2017calibration}. Calibration metrics and their limits are studied in \citep{naeini2015obtaining,kumar2019verified,gupta2022top,minderer2021revisiting,gneiting2007strictly,zhang2020mixnmatch,ovadia2019trust}. Slope errors can change probability calibration while preserving decisions and confidence order.

Calibration of a reject score \citep{ni2019calibration} bears directly on decisions when the cost of abstaining determines the cutoff, whereas our policy fixes the review budget instead.

\section{Limitations}
\paragraph{Dependence and scope.}

The seeds vary both training and calibration samples. Their spread cannot isolate optimization noise. The same test problems recur across checkpoints, so additional evaluations do not increase the number of independent problems. The Gemma rerun in Table~\ref{tab:clean} also changes the learning rate.

\paragraph{Why the raw score can mislead.}
A large positive margin on an invalid proof creates two distinct problems for a reviewer. The verdict is wrong and the proof looks too certain to inspect. Increasing the threshold can bring that same proof into the review set before the predicted label ever changes. A measurement of flips alone would miss this gain. Conversely, a correctly rejected proof can move ahead of a correct acceptance with no change in risk. Counting exchanges alone would also be misleading. The crossed risks weight each exchange by the errors involved and by its position in the queue.

\paragraph{What length can tell us.}
The length correction assumes that each proportional increase in step count warrants the same shift in log odds. In practice, splitting a valid argument into shorter steps adds opportunities for a low margin without introducing a new mathematical claim. A longer proof may instead contain a genuinely difficult inference. To distinguish these cases one could score alternative segmentations of the same proof while holding its validity fixed.

\paragraph{What remains unidentified.}
The data do not locate a Bayes threshold or guarantee a monotone posterior; a single cut cannot cover disjoint rejection regions, and asymmetric error costs would shift the optimal threshold.

\paragraph{Transfer across generators.}
Test and calibration resampling condition on the trained heads and do not capture retraining or generator shift; transfer requires freezing heads, refitting the intercept on new-generator traces and evaluating on disjoint problems.

\paragraph{What the order share measures.}
Crossed risks compare two observed policies that may both lie far from Bayes. Path shares can differ when flips occur at opposite queue ends, and dividing the interaction equally is a convention; small risk differences can destabilize shares, so we report raw risks alongside them.

\section{Conclusion}

A cut determines which errors appear early in a review queue. Near a Bayes threshold, weighted asymmetry can make reordering a first-order effect even though flipping verdicts costs only third order in AURC. Training improves the minimum score's discrimination in both families, yet moving its cut still reduces selective risk. On Gemma, changing only how we aggregate step margins changes which component explains most of the gain. A verifier comparison should report the cut and the errors retained at the intended review budget alongside signed ranking quality.

\clearpage
\section*{Impact Statement}

A teacher who inspects only borderline solutions may miss a correct proof that a verifier confidently rejects. Conversely, accepting a flawed proof can introduce a false example into later training. Moving the cut changes which students receive review even if the total workload stays fixed. An evaluation for classroom use should count both errors, sample decisions far from the threshold and allow appeals. Our mathematical trace experiments do not measure the effects of such decisions on students.

\section*{AI Disclosure Statement}
We used AI coding and writing assistants for prose editing, \LaTeX{} formatting and code refactoring; AI review suggestions also proposed candidate proof strategies (including the cubic boundary-rate bound and constructive reversal) and alternative decompositions (including the symmetric two-factor Shapley framing) during revision. The authors independently derived, verified and checked all final statements, proofs and citations, and used deterministic Python replay scripts to verify all frozen numerical derivations, confidence intervals and empirical tables against archived model outputs.
\bibliography{references}
\bibliographystyle{icml2027}

\clearpage
\onecolumn
\appendix
\setcounter{table}{0}\renewcommand{\thetable}{A\arabic{table}}
\setcounter{figure}{0}\renewcommand{\thefigure}{A\arabic{figure}}
\section{Proofs}\label{app:proofs}
\subsection{Proof of Theorem~\ref{thm:decomp}}
If $b>b^\star$, the decisions differ only for $b^\star\le x<b$. There the difference of errors is $2Y-1$ and its conditional mean is $2\eta(x)-1$. For the opposite shift the difference on the disagreement interval is $1-2Y$. The crossing condition gives in either case
\[
 \E[e_b-e_{b^\star}\mid X=x]=s(x)\ind\{x\in B\}.
\]
Multiplying by the same acceptance indicator preserves this conditional equality. Thus
\[
 R_b(c)=\frac{\E[e_{b^\star}\ind\{U\le c\}]}c+
 \frac1c\int_{B\cap A_c^b}s(x)f(x)\,dx .
\]
Both summands are nonnegative. Tonelli's theorem permits integration in either order. For $0<u\le1$, $\int_0^1\ind\{u\le c\}\,dc/c=-\log u$. Continuity of the distance distribution gives uniform $U$ and $\E[-\log U]=1$, establishing finiteness and the identity. The restricted integral in the second numerator is at most both $c$ and $w$. For $w>0$ the resulting upper bound is
\[
 \int_0^1\min(1,w/c)\,dc=w+w\log(1/w).
\]
When $w=0$ the offset is zero. Under the Lipschitz assumption $\eta(b^\star)=1/2$, so $s(x)\le2\ell|x-b^\star|$ and $w\le\ell M\delta^2$. Substitution in the generic bound gives only $O(\delta^2\log(1/\delta))$.

\paragraph{Local geometry.}
For $x\in B$ put $t=|x-b^\star|$ and $r=|x-b|=\delta-t$. The probability mass of points closer to the new cut is
\[
 z=1-G_b(x)=\Pr(|X'-b|<r)=\int_{b-r}^{b+r} f(y)\,dy\le2Mr\le2M\delta.
\]
For $2M\delta<1$, $-\log G_b(x)=-\log(1-z)\le z/(1-z)\le 2Mr/(1-2M\delta)$. Therefore
\[
 O_b\le\frac{4\ell M^2}{1-2M\delta}\int_0^\delta t(\delta-t)\,dt
 =\frac{2\ell M^2}{3(1-2M\delta)}\delta^3.
\]
If $f$ is continuous at $b^\star$, every point in the interval of integration defining $z$ lies within $2\delta$ of $b^\star$, so $z=2r[f(b^\star)+o(1)]$ uniformly on $B$. Expanding $-\log(1-z)=z+O(z^2)$ gives the same leading term. Differentiability and the crossing imply $\eta'(b^\star)\ge0$ and $s(x)=2t[\eta'(b^\star)+o(1)]$ uniformly. With $f(x)=f(b^\star)+o(1)$, integration yields
\[
 O_b=[4\eta'(b^\star)f(b^\star)^2+o(1)]\int_0^\delta t(\delta-t)\,dt
 =\tfrac23\eta'(b^\star)f(b^\star)^2\delta^3+o(\delta^3).
\]
The argument covers shifts in either direction. \hfill$\square$

\subsection{Proof of Theorem~\ref{thm:rank}}\label{app:rankproof}
For fixed $x>b$, $G_b(x)=1-\int_{2b-x}^{x} f(y)\,dy$ has derivative $2f(2b-x)$. For $x<b$ the limits reverse and the derivative changes sign. From any endpoint $y$, either outward tail has mass at least $\int_0^\infty f(y)e^{-Mt}dt=f(y)/M$. Consequently $L_b(x)=-\log G_b(x)$ is continuous at $b=x$ and piecewise differentiable with
\[
 \partial_b L_b(x)=-2\,\mathrm{sign}(x-b)f(2b-x)/G_b(x),\qquad |\partial_b L_b(x)|\le 2M .
\]
The uniform Lipschitz bound controls difference quotients, so dominated convergence allows differentiation of $K_b=\E[q(X)L_b(X)]$. Pairing $x=b-u$ and $x=b+u$ gives
\[
 K'(b)=2\int_0^\infty W_b(u)[q(b-u)-q(b+u)]\,du,\qquad
 W_b(u)=\frac{f(b-u)f(b+u)}{G_b(b+u)}.
\]
At $m$ the crossing gives the stated integral. With $u$ fixed the denominator has derivative $f(b-u)-f(b+u)$. Applying the tail bounds at both endpoints yields $|\partial_b\log W_b|\le3M$ and $W_b(u)\le M e^{M|h|}f(m-u)$. On any bounded neighborhood of $m$ this integrable envelope controls the weight and its derivative. Since $q$ is Lipschitz, the integral for $K'$ is locally Lipschitz in $b$. Integration gives the quadratic remainder. Combining with Theorem~\ref{thm:decomp} proves the dominance claim. \hfill$\square$

\paragraph{Cancellation without symmetry.}
Take standard logistic $f$, $m=0$, $t=\tanh x$ and $c=\int_0^\infty W_0(u)\tanh^4u\,du/\int_0^\infty W_0(u)\tanh^2u\,du$. Then $0<c<1$. The posterior $\eta(x)=1/2+[t+0.08t^2(t^2-c)]/4$ is increasing because the perturbation has derivative in $t$ of magnitude at most $0.48$. The even perturbation makes the errors asymmetric but integrates to zero in the expression for $\kappa$.

\subsection{Proof of Corollary~\ref{cor:flip}}
Let $X$ be uniform on $[-1,1]$ and $Y=\ind\{X\ge0\}$. At $b=1$ the accepted set at coverage $c$ extends from $-1$ to $2c-1$. Its error rate is zero up to half coverage and $1-1/(2c)$ thereafter. Integration gives $(1-\log 2)/2$. For the second score, conditional on $Y$, draw the correct sign with probability $1-\epsilon$ and independent uniform magnitude on $[0,1]$. The sign verdict has risk $\epsilon$ at every coverage. A positive beats a negative with probability $(1-\epsilon)^2+\epsilon(1-\epsilon)=1-\epsilon$, counting same-sign orderings symmetrically. This gives the reversal on a common label distribution. \hfill$\square$

\subsection{Proof of Proposition~\ref{prop:invariance}}
The probability exceeds or equals one half exactly when $x\ge b$. Its distance from one half is $\sigma(|x-b|/T)-1/2$, strictly increasing in $|x-b|$. Hence the acceptance sets and errors agree for every coverage. For finite samples this requires consistent handling of ties. For the affine map use $ax+d=a(x-\hat b)$. Under the stated consistency assumptions the continuous mapping theorem gives $\hat b\to b^\star$ in probability because the limiting slope is positive. Then $w\le\Pr_X(X\in B)\to0$ by continuity of the score distribution, and the upper bound gives the conclusion.

For a nondecreasing posterior, $s(x)$ on the disagreement band is bounded by $2|\eta(\hat b)-1/2|$ up to endpoints. Multiplying by band probability bounds $w$. This additional monotonicity need not follow from a single crossing. Under misspecification, the population score equations $\E[Y-p]=\E[X(Y-p)]=0$ do not enforce a crossing at $\hat b$. \hfill$\square$

\subsection{Length and the minimum step score}
An invalidity flag at any step creates more opportunities for false alarms on long traces. Consider the \Sid{} correction \citep{sidak1967rectangular} on step quantiles $U_i=F_0(X_i)$ under a continuous clean-step CDF $F_0$.

\begin{proposition}[Stylized \Sid{} control]\label{prop:sidak}
Conditional on length $L$, valid chains have independent uniform quantiles. Conditional on $L$ and first-error position, invalid chains have one informative quantile there with common continuous CDF $H(u)\ge u$, independent of the remaining mutually independent uniform draws. Flagging $\min_i U_i<a$ gives false-positive rate $1-(1-a)^L$. For target $\alpha\in(0,1)$, set
$a_L=1-(1-\alpha)^{1/L}$ and flag when $\min_i U_i<a_L$ (for continuous $H$). Then the false-positive rate is $\alpha$ and the true-positive rate exceeds it by
\[
 J_L=(1-\alpha)^{1-1/L}\{H(a_L)-a_L\}.
\]
For $H(u)=u^\kappa$, $0<\kappa<1$, and $\lambda=-\log(1-\alpha)$,
\[
 J_L\sim(1-\alpha)(\lambda/L)^\kappa .
\]
Replacing $a_L$ by $\rho a_L$ for fixed $\rho>0$ still gives $J_L\to0$, with limiting false-positive rate $1-(1-\alpha)^\rho$.
\end{proposition}

Only one survival factor changes under the alternative, and the informative step rarely triggers a flag as the cutoff shrinks. Propagating errors can supply several such steps, and dependent clean steps can invalidate the null formula.

\subsection{Proof of Proposition~\ref{prop:sidak}}
The no-flag probabilities at level $a$ are $(1-a)^L$ and $(1-a)^{L-1}(1-H(a))$ for valid and invalid chains respectively. Their difference equals $(1-a)^{L-1}(H(a)-a)$. Substitution of $a_L$ proves the exact result. Concavity of $z\mapsto1-(1-\alpha)^z$ gives $a_L\ge\alpha/L$, while $1-e^{-z}\le z$ gives $a_L\le\lambda/L$. Therefore
\[
 (1-\alpha)\{(\alpha/L)^\kappa-\lambda/L\}\le J_L\le(\lambda/L)^\kappa .
\]
Since $La_L\to\lambda$, $a_L/a_L^\kappa\to0$ and $(1-a_L)^{L-1}\to1-\alpha$, the asymptotic equivalent follows. For sufficiently large $L$, $\rho a_L<1$. The null survival probability tends to $\exp(-\rho\lambda)$ and the new difference is bounded above by $(\rho\lambda/L)^\kappa$ and below by zero. \hfill$\square$

\section{Supplementary Tables}\label{app:tables}

\widetable{sweep}{\textbf{Exploratory sweep (seed 79).} Bold marks best point estimates per subset and family. ECE uses each rule's own $T$. Intervals are Wilson \ciLevel{} for \selAt{}. Column Credit $p$ reports Holm-adjusted McNemar tests comparing retained-and-correct credit for ORM and last step across \nCells{} cells.}{\begingroup\small\setlength{\tabcolsep}{1.8pt}
\begin{tabular*}{\linewidth}{@{\extracolsep{\fill}}lllrrrrrr@{}}
\toprule
Family & Subset & Score & AUROC & \selAt & Interval & AURC & ECE & Credit $p$ \\
\midrule
Qwen & GSM8K & Outcome & \textbf{\valN{}} & \valO{} & [\valR{}, \valS{}] & \valP{} & \valQ{} & \valT{} \\
 &  & Last step & \valU{} & \valV{} & [\valY{}, \valZ{}] & \valW{} & \valX{} &  \\
 &  & Minimum & \valAA{} & \textbf{\valAB{}} & [\valAE{}, \valAF{}] & \textbf{\valAC{}} & \textbf{\valAD{}} &  \\
 &  & \v{S}id\'ak & \valAG{} & \valAH{} & [\valAK{}, \valAL{}] & \valAI{} & \valAJ{} &  \\
\addlinespace
Qwen & MATH & Outcome & \textbf{\valAP{}} & \valAQ{} & [\valAT{}, \valAU{}] & \valAR{} & \valAS{} & $\valAV{}$ \\
 &  & Last step & \valAW{} & \textbf{\valAX{}} & [\valBA{}, \valBB{}] & \textbf{\valAY{}} & \textbf{\valAZ{}} &  \\
 &  & Minimum & \valBC{} & \valBD{} & [\valBG{}, \valBH{}] & \valBE{} & \valBF{} &  \\
 &  & \v{S}id\'ak & \valBI{} & \valBJ{} & [\valBM{}, \valBN{}] & \valBK{} & \valBL{} &  \\
\addlinespace
Qwen & OlympiadBench & Outcome & \textbf{\valBR{}} & \valBS{} & [\valBV{}, \valBW{}] & \valBT{} & \valBU{} & \valBX{} \\
 &  & Last step & \valBY{} & \textbf{\valBZ{}} & [\valCC{}, \valCD{}] & \textbf{\valCA{}} & \textbf{\valCB{}} &  \\
 &  & Minimum & \valCE{} & \valCF{} & [\valCI{}, \valCJ{}] & \valCG{} & \valCH{} &  \\
 &  & \v{S}id\'ak & \valCK{} & \valCL{} & [\valCO{}, \valCP{}] & \valCM{} & \valCN{} &  \\
\addlinespace
Gemma & GSM8K & Outcome & \valCT{} & \textbf{\valCU{}} & [\valCX{}, \valCY{}] & \textbf{\valCV{}} & \textbf{\valCW{}} & \valCZ{} \\
 &  & Last step & \textbf{\valDA{}} & \valDB{} & [\valDE{}, \valDF{}] & \valDC{} & \valDD{} &  \\
 &  & Minimum & \valDG{} & \valDH{} & [\valDK{}, \valDL{}] & \valDI{} & \valDJ{} &  \\
 &  & \v{S}id\'ak & \valDM{} & \valDN{} & [\valDQ{}, \valDR{}] & \valDO{} & \valDP{} &  \\
\addlinespace
Gemma & MATH & Outcome & \textbf{\valDV{}} & \textbf{\valDW{}} & [\valDZ{}, \valEA{}] & \textbf{\valDX{}} & \valDY{} & $\valEB{}$ \\
 &  & Last step & \valEC{} & \valED{} & [\valEG{}, \valEH{}] & \valEE{} & \valEF{} &  \\
 &  & Minimum & \valEI{} & \valEJ{} & [\valEM{}, \valEN{}] & \valEK{} & \textbf{\valEL{}} &  \\
 &  & \v{S}id\'ak & \valEO{} & \valEP{} & [\valES{}, \valET{}] & \valEQ{} & \valER{} &  \\
\addlinespace
Gemma & OlympiadBench & Outcome & \valEX{} & \valEY{} & [\valFB{}, \valFC{}] & \valEZ{} & \valFA{} & $\valFD{}$ \\
 &  & Last step & \textbf{\valFE{}} & \valFF{} & [\valFI{}, \valFJ{}] & \valFG{} & \valFH{} &  \\
 &  & Minimum & \valFK{} & \textbf{\valFL{}} & [\valFO{}, \valFP{}] & \textbf{\valFM{}} & \textbf{\valFN{}} &  \\
 &  & \v{S}id\'ak & \valFQ{} & \valFR{} & [\valFU{}, \valFV{}] & \valFS{} & \valFT{} &  \\
\bottomrule\end{tabular*}\endgroup
}
\widetable{gaps}{Lowest process AURC minus outcome AURC with paired bootstrap intervals. The minimizing process method can vary by subset and resample.}{\begingroup\small\setlength{\tabcolsep}{1.8pt}
\begin{tabular*}{\linewidth}{@{\extracolsep{\fill}}llrr@{}}
\toprule
Family & Subset & Gap & Interval \\
\midrule
Qwen & GSM8K & $\valAM{}$ & $[\valAN{}, \valAO{}]$ \\
Qwen & MATH & $\valBO{}$ & $[\valBP{}, \valBQ{}]$ \\
Qwen & OlympiadBench & $\valCQ{}$ & $[\valCR{}, \valCS{}]$ \\
Gemma & GSM8K & \valDS{} & $[\valDT{}, \valDU{}]$ \\
Gemma & MATH & \valEU{} & [\valEV{}, \valEW{}] \\
Gemma & OlympiadBench & $\valFW{}$ & $[\valFX{}, \valFY{}]$ \\
\bottomrule\end{tabular*}\endgroup
}
\widetable{history}{Preliminary comparisons of outcome (O) with length-normalized log likelihood (L). Area denotes AUROC, Sel. denotes selective accuracy and Risk denotes AURC. Dashes indicate unavailable endpoints.}{\begingroup\small\setlength{\tabcolsep}{1.8pt}
\begin{tabular*}{\linewidth}{@{\extracolsep{\fill}}llrrrrrrr@{}}
\toprule
Panel & Family & $n$ & Area O & Area L & Sel. O & Sel. L & Risk O & Risk L \\
\midrule
Ranking & Qwen & \valGF{} & \valGG{} & \valGH{} & \valGI{} & \valGJ{} & \valGK{} & \valGL{} \\
Ranking & Gemma & \valGM{} & \valGN{} & \valGO{} & \valGP{} & \valGQ{} & \valGR{} & \valGS{} \\
Initial & Qwen & \valGT{} & \valGU{} & \valGV{} & \valGW{} & \valGX{} & \valGY{} & \valGZ{} \\
Initial & Gemma & \valHA{} & \valHB{} & \valHC{} & \valHD{} & \valHE{} & \valHF{} & \valHG{} \\
Repeat & Qwen & \valHH{} & \valHI{} & \valHJ{} & \valHK{} & \valHL{} & \valHM{} & \valHN{} \\
Repeat & Gemma & \valHO{} & \valHP{} & \valHQ{} & \valHR{} & \valHS{} & \valHT{} & \valHU{} \\
\bottomrule\end{tabular*}\endgroup
}

\widetable{clean}{\textbf{Gemma rerun with redrawn splits.}
Raw and fitted \selAt{} in percent. Gains (pp) and risk changes use fitted minus raw. Holm adjusts full-verdict tests across subsets per head. Gap is fitted ORM minus PRM. Min gives raw and fitted minimum AURC.}{\begingroup\small\setlength{\tabcolsep}{1.8pt}
\begin{tabular*}{\linewidth}{@{\extracolsep{\fill}}llrrrrrrrrr@{}}
\toprule
Subset & Head & Raw & Fit & Gain & $\Delta$AURC & Full $p$ & $x+b$ & Platt & Gap & Min \\
\midrule
GSM8K & ORM & \cleanGsmKOrmRaw{} & \cleanGsmKOrmFit{} & \cleanGsmKOrmGain{} & $\cleanGsmKOrmDelta{}$ & $\cleanGsmKOrmHolm{}$ & \cleanGsmKOrmShift{} & \cleanGsmKOrmRisk{} &  &  \\
 & PRM & \cleanGsmKPrmRaw{} & \cleanGsmKPrmFit{} & \cleanGsmKPrmGain{} & $\cleanGsmKPrmDelta{}$ & $\cleanGsmKPrmHolm{}$ & \cleanGsmKPrmShift{} & \cleanGsmKPrmRisk{} & \cleanGsmKPrmGap{} & \cleanGsmKPrmMinRaw{}$\to$\cleanGsmKPrmMin{} \\
MATH & ORM & \cleanMathOrmRaw{} & \cleanMathOrmFit{} & \cleanMathOrmGain{} & $\cleanMathOrmDelta{}$ & $\cleanMathOrmHolm{}$ & \cleanMathOrmShift{} & \cleanMathOrmRisk{} &  &  \\
 & PRM & \cleanMathPrmRaw{} & \cleanMathPrmFit{} & \cleanMathPrmGain{} & $\cleanMathPrmDelta{}$ & $\cleanMathPrmHolm{}$ & \cleanMathPrmShift{} & \cleanMathPrmRisk{} & \cleanMathPrmGap{} & \cleanMathPrmMinRaw{}$\to$\cleanMathPrmMin{} \\
OlympiadBench & ORM & \cleanOlympiadbenchOrmRaw{} & \cleanOlympiadbenchOrmFit{} & \cleanOlympiadbenchOrmGain{} & $\cleanOlympiadbenchOrmDelta{}$ & $\cleanOlympiadbenchOrmHolm{}$ & \cleanOlympiadbenchOrmShift{} & \cleanOlympiadbenchOrmRisk{} &  &  \\
 & PRM & \cleanOlympiadbenchPrmRaw{} & \cleanOlympiadbenchPrmFit{} & \cleanOlympiadbenchPrmGain{} & $\cleanOlympiadbenchPrmDelta{}$ & $\cleanOlympiadbenchPrmHolm{}$ & \cleanOlympiadbenchPrmShift{} & \cleanOlympiadbenchPrmRisk{} & \cleanOlympiadbenchPrmGap{} & \cleanOlympiadbenchPrmMinRaw{}$\to$\cleanOlympiadbenchPrmMin{} \\
\bottomrule\end{tabular*}\endgroup
}
\paragraph{Replication protocol.}

We retrained Gemma with AdamW (learning rate \cleanLRText{}, weight decay $\cleanWD{}$). The new PRM800K splits share \cleanTrainOverlap{}/\cleanTrainN{} training traces and \cleanCalOverlap{}/\cleanCalN{} calibration traces with the initial sweep. All \cleanN{} ProcessBench test traces are unchanged. The scoring completion rate was $\cleanValid{}$ and the truncation rate was $\cleanTrunc{}$.

For both heads, the largest absolute change under $x/T$ in accuracy, \selAt{}, AUROC or AURC was $\cleanNull{}$. The largest absolute AURC difference between $x+b$ and Platt rounds to $\cleanShift{}$. The fitted head gaps are small, but the experiment does not establish equivalence.

\widetable{calibration}{Calibration screen, seed 82 from Table~\ref{tab:primary}. Cut in logit units. Raw, own-$T$ and Platt share weights. Risk is AURC.}{\begingroup\small\setlength{\tabcolsep}{1.8pt}
\begin{tabular*}{\linewidth}{@{\extracolsep{\fill}}lllrrrrrrr@{}}
\toprule
Family & Subset & Head & $\hat b$ & Raw risk & Temp. & Platt & Raw sel. & Temp. & Platt \\
\midrule
Qwen & GSM8K & ORM & \valKE{} & \valKF{} & \valKG{} & \valKH{} & \valKI{} & \valKJ{} & \valKK{} \\
Qwen & GSM8K & PRM & \valKL{} & \valKM{} & \valKN{} & \valKO{} & \valKP{} & \valKQ{} & \valKR{} \\
Qwen & MATH & ORM & \valMW{} & \valMX{} & \valMY{} & \valMZ{} & \valNA{} & \valNB{} & \valNC{} \\
Qwen & MATH & PRM & \valND{} & \valNE{} & \valNF{} & \valNG{} & \valNH{} & \valNI{} & \valNJ{} \\
Qwen & OlympiadBench & ORM & \valPO{} & \valPP{} & \valPQ{} & \valPR{} & \valPS{} & \valPT{} & \valPU{} \\
Qwen & OlympiadBench & PRM & \valPV{} & \valPW{} & \valPX{} & \valPY{} & \valPZ{} & \valQA{} & \valQB{} \\
Gemma & GSM8K & ORM & \valSG{} & \valSH{} & \valSI{} & \valSJ{} & \valSK{} & \valSL{} & \valSM{} \\
Gemma & GSM8K & PRM & \valSN{} & \valSO{} & \valSP{} & \valSQ{} & \valSR{} & \valSS{} & \valST{} \\
Gemma & MATH & ORM & \valUY{} & \valUZ{} & \valVA{} & \valVB{} & \valVC{} & \valVD{} & \valVE{} \\
Gemma & MATH & PRM & \valVF{} & \valVG{} & \valVH{} & \valVI{} & \valVJ{} & \valVK{} & \valVL{} \\
Gemma & OlympiadBench & ORM & \valXQ{} & \valXR{} & \valXS{} & \valXT{} & \valXU{} & \valXV{} & \valXW{} \\
Gemma & OlympiadBench & PRM & \valXX{} & \valXY{} & \valXZ{} & \valYA{} & \valYB{} & \valYC{} & \valYD{} \\
\bottomrule\end{tabular*}\endgroup
}
\widetable{comparisons}{Fitted AURC and retained accuracy contrasts use ORM minus last-step PRM. Full and credit tests use Holm adjustment across cells.}{\begingroup\small\setlength{\tabcolsep}{1.8pt}
\begin{tabular*}{\linewidth}{@{\extracolsep{\fill}}llrrrrr@{}}
\toprule
Family & Subset & Risk gap & Interval & Full $p$ & Credit $p$ & Sel. interval \\
\midrule
Qwen & GSM8K & \valKS{} & $[\valKT{}, \valKU{}]$ & \valKV{} & \valKW{} & $[\valKX{}, \valKY{}]$ \\
Qwen & MATH & $\valNK{}$ & $[\valNL{}, \valNM{}]$ & \valNN{} & \valNO{} & $[\valNP{}, \valNQ{}]$ \\
Qwen & OlympiadBench & $\valQC{}$ & $[\valQD{}, \valQE{}]$ & \valQF{} & \valQG{} & $[\valQH{}, \valQI{}]$ \\
Gemma & GSM8K & \valSU{} & [\valSV{}, \valSW{}] & \valSX{} & \valSY{} & $[\valSZ{}, \valTA{}]$ \\
Gemma & MATH & \valVM{} & [\valVN{}, \valVO{}] & \valVP{} & \valVQ{} & $[\valVR{}, \valVS{}]$ \\
Gemma & OlympiadBench & \valYE{} & [\valYF{}, \valYG{}] & \valYH{} & \valYI{} & $[\valYJ{}, \valYK{}]$ \\
\bottomrule\end{tabular*}\endgroup
}
\clearpage
\widetable{crossbench}{\textbf{Held-out OlympiadBench calibration transfer.} G fits on GSM8K, M on MATH and G+M on both. Changes are Platt minus raw on 1,000 OlympiadBench traces. Intervals use \crossDraws{} paired percentile draws of 561 problems. Selective accuracy changes are in percentage points.}{\begingroup\small\setlength{\tabcolsep}{1.8pt}
\begin{tabular*}{\linewidth}{@{\extracolsep{\fill}}lllrrrr@{}}\toprule
Panel & Fit & Head & Cut & Raw AURC & $\Delta$AURC [95\% CI] & $\Delta$Sel@80 [95\% CI] \\
\midrule
Qwen 82 & G & ORM & $3.387$ & 0.1601 & $-0.0858\ [-0.1163,-0.0576]$ & $4.50\ [0.98,7.69]$ \\
 &  & PRM & $1.901$ & 0.0726 & $0.0169\ [0.0021,0.0304]$ & $-5.63\ [-8.35,-3.30]$ \\
 &  & min-PRM & $-0.095$ & 0.0979 & $-0.0022\ [-0.0028,-0.0016]$ & $0.37\ [0.12,1.22]$ \\
\addlinespace
 & M & ORM & $2.841$ & 0.1601 & $-0.0934\ [-0.1218,-0.0672]$ & $6.37\ [3.33,9.10]$ \\
 &  & PRM & $1.026$ & 0.0726 & $-0.0001\ [-0.0115,0.0099]$ & $-1.00\ [-2.92,0.75]$ \\
 &  & min-PRM & $-0.884$ & 0.0979 & $-0.0212\ [-0.0297,-0.0134]$ & $6.37\ [4.41,8.53]$ \\
\addlinespace
 & G+M & ORM & $3.008$ & 0.1601 & $-0.0913\ [-0.1204,-0.0642]$ & $5.87\ [2.76,8.87]$ \\
 &  & PRM & $1.290$ & 0.0726 & $0.0045\ [-0.0081,0.0157]$ & $-2.00\ [-4.15,-0.24]$ \\
 &  & min-PRM & $-0.637$ & 0.0979 & $-0.0168\ [-0.0221,-0.0118]$ & $4.37\ [2.92,6.32]$ \\
\midrule
Gemma 82 & G & ORM & $4.762$ & 0.1599 & $-0.0801\ [-0.1048,-0.0538]$ & $9.75\ [5.99,13.17]$ \\
 &  & PRM & $6.224$ & 0.2383 & $-0.1543\ [-0.1895,-0.1211]$ & $17.50\ [12.21,22.41]$ \\
 &  & min-PRM & $-8.503$ & 0.1340 & $0.2753\ [0.2389,0.3120]$ & $-41.12\ [-45.21,-36.60]$ \\
\addlinespace
 & M & ORM & $3.920$ & 0.1599 & $-0.0892\ [-0.1122,-0.0649]$ & $11.00\ [7.47,14.09]$ \\
 &  & PRM & $4.628$ & 0.2383 & $-0.1747\ [-0.2051,-0.1459]$ & $23.00\ [18.68,27.00]$ \\
 &  & min-PRM & $-0.041$ & 0.1340 & $0.0017\ [0.0011,0.0023]$ & $-0.12\ [-1.15,0.13]$ \\
\addlinespace
 & G+M & ORM & $4.202$ & 0.1599 & $-0.0864\ [-0.1099,-0.0613]$ & $10.50\ [7.02,13.81]$ \\
 &  & PRM & $4.970$ & 0.2383 & $-0.1707\ [-0.2024,-0.1409]$ & $22.12\ [17.22,26.38]$ \\
 &  & min-PRM & $-1.725$ & 0.1340 & $0.1028\ [0.0843,0.1225]$ & $-16.62\ [-19.60,-13.99]$ \\
\midrule
Gemma 97 & G & ORM & $4.820$ & 0.1608 & $-0.0797\ [-0.1047,-0.0537]$ & $10.50\ [6.70,14.18]$ \\
 &  & PRM & $6.229$ & 0.2387 & $-0.1533\ [-0.1886,-0.1204]$ & $17.38\ [12.36,22.56]$ \\
 &  & min-PRM & $-8.525$ & 0.1305 & $0.2758\ [0.2382,0.3126]$ & $-41.25\ [-45.19,-36.62]$ \\
\addlinespace
 & M & ORM & $3.936$ & 0.1608 & $-0.0898\ [-0.1132,-0.0657]$ & $11.38\ [8.08,14.70]$ \\
 &  & PRM & $4.598$ & 0.2387 & $-0.1736\ [-0.2040,-0.1450]$ & $23.00\ [19.07,27.01]$ \\
 &  & min-PRM & $-0.056$ & 0.1305 & $0.0016\ [0.0010,0.0022]$ & $-0.13\ [-0.64,0.37]$ \\
\addlinespace
 & G+M & ORM & $4.224$ & 0.1608 & $-0.0868\ [-0.1107,-0.0621]$ & $10.88\ [7.48,14.47]$ \\
 &  & PRM & $4.946$ & 0.2387 & $-0.1697\ [-0.2017,-0.1400]$ & $22.00\ [17.95,26.45]$ \\
 &  & min-PRM & $-1.745$ & 0.1305 & $0.1024\ [0.0838,0.1221]$ & $-16.88\ [-19.45,-13.98]$ \\
\bottomrule\end{tabular*}\endgroup
}

\paragraph{Retrospective transfer.}
Each source fit uses only its own benchmark labels. No normalized test problem occurs in either source. All nine fits per rule share target problems and resamples. We chose this analysis after inspecting the original panel. The minimum has its own fit. For Gemma seed \runSeed{}, fitting on GSM8K moves its cut far below zero ($\transferMinimum{}$) and more than triples its observed OlympiadBench AURC (Table~\ref{tab:crossbench}).

\widetable{detail}{Calibration weights. Minimum is raw. Temp uses head-specific $T$. Sel. intervals refer to retained verdict accuracy.}{\begingroup\small\setlength{\tabcolsep}{1.8pt}
\begin{tabular*}{\linewidth}{@{\extracolsep{\fill}}lllrrrrrr@{}}
\toprule
Family & Subset & Method & Accuracy & AUROC & Sel. & AURC & ECE & Sel. interval \\
\midrule
Qwen & GSM8K & MIN PRM & \valKZ{} & \valLA{} & \valLB{} & \valLC{} & \valLD{} & [\valLE{}, \valLF{}] \\
Qwen & GSM8K & ORM PLATT & \valLG{} & \valLH{} & \valLI{} & \valLJ{} & \valLK{} & [\valLL{}, \valLM{}] \\
Qwen & GSM8K & ORM RAW & \valLN{} & \valLO{} & \valLP{} & \valLQ{} & \valLR{} & [\valLS{}, \valLT{}] \\
Qwen & GSM8K & ORM TEMP & \valLU{} & \valLV{} & \valLW{} & \valLX{} & \valLY{} & [\valLZ{}, \valMA{}] \\
Qwen & GSM8K & PRM PLATT & \valMB{} & \valMC{} & \valMD{} & \valME{} & \valMF{} & [\valMG{}, \valMH{}] \\
Qwen & GSM8K & PRM RAW & \valMI{} & \valMJ{} & \valMK{} & \valML{} & \valMM{} & [\valMN{}, \valMO{}] \\
Qwen & GSM8K & PRM TEMP & \valMP{} & \valMQ{} & \valMR{} & \valMS{} & \valMT{} & [\valMU{}, \valMV{}] \\
Qwen & MATH & MIN PRM & \valNR{} & \valNS{} & \valNT{} & \valNU{} & \valNV{} & [\valNW{}, \valNX{}] \\
Qwen & MATH & ORM PLATT & \valNY{} & \valNZ{} & \valOA{} & \valOB{} & \valOC{} & [\valOD{}, \valOE{}] \\
Qwen & MATH & ORM RAW & \valOF{} & \valOG{} & \valOH{} & \valOI{} & \valOJ{} & [\valOK{}, \valOL{}] \\
Qwen & MATH & ORM TEMP & \valOM{} & \valON{} & \valOO{} & \valOP{} & \valOQ{} & [\valOR{}, \valOS{}] \\
Qwen & MATH & PRM PLATT & \valOT{} & \valOU{} & \valOV{} & \valOW{} & \valOX{} & [\valOY{}, \valOZ{}] \\
Qwen & MATH & PRM RAW & \valPA{} & \valPB{} & \valPC{} & \valPD{} & \valPE{} & [\valPF{}, \valPG{}] \\
Qwen & MATH & PRM TEMP & \valPH{} & \valPI{} & \valPJ{} & \valPK{} & \valPL{} & [\valPM{}, \valPN{}] \\
Qwen & OlympiadBench & MIN PRM & \valQJ{} & \valQK{} & \valQL{} & \valQM{} & \valQN{} & [\valQO{}, \valQP{}] \\
Qwen & OlympiadBench & ORM PLATT & \valQQ{} & \valQR{} & \valQS{} & \valQT{} & \valQU{} & [\valQV{}, \valQW{}] \\
Qwen & OlympiadBench & ORM RAW & \valQX{} & \valQY{} & \valQZ{} & \valRA{} & \valRB{} & [\valRC{}, \valRD{}] \\
Qwen & OlympiadBench & ORM TEMP & \valRE{} & \valRF{} & \valRG{} & \valRH{} & \valRI{} & [\valRJ{}, \valRK{}] \\
Qwen & OlympiadBench & PRM PLATT & \valRL{} & \valRM{} & \valRN{} & \valRO{} & \valRP{} & [\valRQ{}, \valRR{}] \\
Qwen & OlympiadBench & PRM RAW & \valRS{} & \valRT{} & \valRU{} & \valRV{} & \valRW{} & [\valRX{}, \valRY{}] \\
Qwen & OlympiadBench & PRM TEMP & \valRZ{} & \valSA{} & \valSB{} & \valSC{} & \valSD{} & [\valSE{}, \valSF{}] \\
Gemma & GSM8K & MIN PRM & \valTB{} & \valTC{} & \valTD{} & \valTE{} & \valTF{} & [\valTG{}, \valTH{}] \\
Gemma & GSM8K & ORM PLATT & \valTI{} & \valTJ{} & \valTK{} & \valTL{} & \valTM{} & [\valTN{}, \valTO{}] \\
Gemma & GSM8K & ORM RAW & \valTP{} & \valTQ{} & \valTR{} & \valTS{} & \valTT{} & [\valTU{}, \valTV{}] \\
Gemma & GSM8K & ORM TEMP & \valTW{} & \valTX{} & \valTY{} & \valTZ{} & \valUA{} & [\valUB{}, \valUC{}] \\
Gemma & GSM8K & PRM PLATT & \valUD{} & \valUE{} & \valUF{} & \valUG{} & \valUH{} & [\valUI{}, \valUJ{}] \\
Gemma & GSM8K & PRM RAW & \valUK{} & \valUL{} & \valUM{} & \valUN{} & \valUO{} & [\valUP{}, \valUQ{}] \\
Gemma & GSM8K & PRM TEMP & \valUR{} & \valUS{} & \valUT{} & \valUU{} & \valUV{} & [\valUW{}, \valUX{}] \\
Gemma & MATH & MIN PRM & \valVT{} & \valVU{} & \valVV{} & \valVW{} & \valVX{} & [\valVY{}, \valVZ{}] \\
Gemma & MATH & ORM PLATT & \valWA{} & \valWB{} & \valWC{} & \valWD{} & \valWE{} & [\valWF{}, \valWG{}] \\
Gemma & MATH & ORM RAW & \valWH{} & \valWI{} & \valWJ{} & \valWK{} & \valWL{} & [\valWM{}, \valWN{}] \\
Gemma & MATH & ORM TEMP & \valWO{} & \valWP{} & \valWQ{} & \valWR{} & \valWS{} & [\valWT{}, \valWU{}] \\
Gemma & MATH & PRM PLATT & \valWV{} & \valWW{} & \valWX{} & \valWY{} & \valWZ{} & [\valXA{}, \valXB{}] \\
Gemma & MATH & PRM RAW & \valXC{} & \valXD{} & \valXE{} & \valXF{} & \valXG{} & [\valXH{}, \valXI{}] \\
Gemma & MATH & PRM TEMP & \valXJ{} & \valXK{} & \valXL{} & \valXM{} & \valXN{} & [\valXO{}, \valXP{}] \\
Gemma & OlympiadBench & MIN PRM & \valYL{} & \valYM{} & \valYN{} & \valYO{} & \valYP{} & [\valYQ{}, \valYR{}] \\
Gemma & OlympiadBench & ORM PLATT & \valYS{} & \valYT{} & \valYU{} & \valYV{} & \valYW{} & [\valYX{}, \valYY{}] \\
Gemma & OlympiadBench & ORM RAW & \valYZ{} & \valZA{} & \valZB{} & \valZC{} & \valZD{} & [\valZE{}, \valZF{}] \\
Gemma & OlympiadBench & ORM TEMP & \valZG{} & \valZH{} & \valZI{} & \valZJ{} & \valZK{} & [\valZL{}, \valZM{}] \\
Gemma & OlympiadBench & PRM PLATT & \valZN{} & \valZO{} & \valZP{} & \valZQ{} & \valZR{} & [\valZS{}, \valZT{}] \\
Gemma & OlympiadBench & PRM RAW & \valZU{} & \valZV{} & \valZW{} & \valZX{} & \valZY{} & [\valZZ{}, \valAAA{}] \\
Gemma & OlympiadBench & PRM TEMP & \valAAB{} & \valAAC{} & \valAAD{} & \valAAE{} & \valAAF{} & [\valAAG{}, \valAAH{}] \\
\bottomrule\end{tabular*}\endgroup
}
\clearpage
\widetable{decomposition}{\textbf{Discrimination and boundary shifts.}
PRM uses the last step. $\Delta$ is ORM minus min-PRM. The two \ciLevel{} intervals use DeLong and percentile bootstrap (\bootDraws{} paired row resamples), respectively. The last four columns report intercept-only and Platt AURC followed by the two components of Platt AURC. All fits use the same \calSize{} disjoint calibration rows per family.}{\begingroup\small\setlength{\tabcolsep}{1.8pt}
\begin{tabular*}{\linewidth}{@{\extracolsep{\fill}}lllrrrrrrr@{}}
\toprule
Family & Subset & Head & AUROC & DeLong & Bootstrap & $x+b$ & Platt & $\hat K_b^{\rm emp}$ & $\hat O_b^{\rm emp}$ \\
\midrule
Qwen & GSM8K & ORM & \valBCW{} & [\valBCX{}, \valBCY{}] & [\valBCZ{}, \valBDA{}] & \valBDB{} & \valBDC{} & \valBDD{} & \valBDE{} \\
 &  & PRM & \valBDF{} & [\valBDG{}, \valBDH{}] & [\valBDI{}, \valBDJ{}] & \valBDK{} & \valBDL{} & \valBDM{} & \valBDN{} \\
 &  & min-PRM & \valBDO{} & [\valBDP{}, \valBDQ{}] & [\valBDR{}, \valBDS{}] & \valBDT{} & \valBDU{} & \valBDV{} & \valBDW{} \\
 &  & $\Delta$ & \valBDX{} & [\valBDY{}, \valBDZ{}] & [\valBEA{}, \valBEB{}] & --- & --- & --- & --- \\
Qwen & MATH & ORM & \valBEC{} & [\valBED{}, \valBEE{}] & [\valBEF{}, \valBEG{}] & \valBEH{} & \valBEI{} & \valBEJ{} & \valBEK{} \\
 &  & PRM & \valBEL{} & [\valBEM{}, \valBEN{}] & [\valBEO{}, \valBEP{}] & \valBEQ{} & \valBER{} & \valBES{} & \valBET{} \\
 &  & min-PRM & \valBEU{} & [\valBEV{}, \valBEW{}] & [\valBEX{}, \valBEY{}] & \valBEZ{} & \valBFA{} & \valBFB{} & \valBFC{} \\
 &  & $\Delta$ & \valBFD{} & [\valBFE{}, \valBFF{}] & [\valBFG{}, \valBFH{}] & --- & --- & --- & --- \\
Qwen & OlympiadBench & ORM & \valBFI{} & [\valBFJ{}, \valBFK{}] & [\valBFL{}, \valBFM{}] & \valBFN{} & \valBFO{} & \valBFP{} & \valBFQ{} \\
 &  & PRM & \valBFR{} & [\valBFS{}, \valBFT{}] & [\valBFU{}, \valBFV{}] & \valBFW{} & \valBFX{} & \valBFY{} & \valBFZ{} \\
 &  & min-PRM & \valBGA{} & [\valBGB{}, \valBGC{}] & [\valBGD{}, \valBGE{}] & \valBGF{} & \valBGG{} & \valBGH{} & \valBGI{} \\
 &  & $\Delta$ & \valBGJ{} & [\valBGK{}, \valBGL{}] & [\valBGM{}, \valBGN{}] & --- & --- & --- & --- \\
Gemma & GSM8K & ORM & \valBGO{} & [\valBGP{}, \valBGQ{}] & [\valBGR{}, \valBGS{}] & \valBGT{} & \valBGU{} & \valBGV{} & \valBGW{} \\
 &  & PRM & \valBGX{} & [\valBGY{}, \valBGZ{}] & [\valBHA{}, \valBHB{}] & \valBHC{} & \valBHD{} & \valBHE{} & \valBHF{} \\
 &  & min-PRM & \valBHG{} & [\valBHH{}, \valBHI{}] & [\valBHJ{}, \valBHK{}] & \valBHL{} & \valBHM{} & \valBHN{} & \valBHO{} \\
 &  & $\Delta$ & \valBHP{} & [\valBHQ{}, \valBHR{}] & [\valBHS{}, \valBHT{}] & --- & --- & --- & --- \\
Gemma & MATH & ORM & \valBHU{} & [\valBHV{}, \valBHW{}] & [\valBHX{}, \valBHY{}] & \valBHZ{} & \valBIA{} & \valBIB{} & \valBIC{} \\
 &  & PRM & \valBID{} & [\valBIE{}, \valBIF{}] & [\valBIG{}, \valBIH{}] & \valBII{} & \valBIJ{} & \valBIK{} & \valBIL{} \\
 &  & min-PRM & \valBIM{} & [\valBIN{}, \valBIO{}] & [\valBIP{}, \valBIQ{}] & \valBIR{} & \valBIS{} & \valBIT{} & \valBIU{} \\
 &  & $\Delta$ & \valBIV{} & [\valBIW{}, \valBIX{}] & [\valBIY{}, \valBIZ{}] & --- & --- & --- & --- \\
Gemma & OlympiadBench & ORM & \valBJA{} & [\valBJB{}, \valBJC{}] & [\valBJD{}, \valBJE{}] & \valBJF{} & \valBJG{} & \valBJH{} & \valBJI{} \\
 &  & PRM & \valBJJ{} & [\valBJK{}, \valBJL{}] & [\valBJM{}, \valBJN{}] & \valBJO{} & \valBJP{} & \valBJQ{} & \valBJR{} \\
 &  & min-PRM & \valBJS{} & [\valBJT{}, \valBJU{}] & [\valBJV{}, \valBJW{}] & \valBJX{} & \valBJY{} & \valBJZ{} & \valBKA{} \\
 &  & $\Delta$ & \valBKB{} & [\valBKC{}, \valBKD{}] & [\valBKE{}, \valBKF{}] & --- & --- & --- & --- \\
\bottomrule\end{tabular*}\endgroup
}
\widetable{paired}{\textbf{Paired discrimination and clustered risk changes.}
The first three numeric columns report ORM minus last-step PRM AUROC and nominal \ciLevel{} intervals. The final two columns give problem-clustered \ciLevel{} intervals for Platt minus raw AURC within each head. Negative values favor Platt.}{\begingroup\small\setlength{\tabcolsep}{1.8pt}
\begin{tabular*}{\linewidth}{@{\extracolsep{\fill}}llrrrrr@{}}
\toprule
Family & Subset & $\Delta$AUC & DeLong & Row bootstrap & ORM $\Delta$AURC & PRM $\Delta$AURC \\
\midrule
Qwen & GSM8K & \valAXZ{} & $[\valAYA{}, \valAYB{}]$ & $[\valAYC{}, \valAYD{}]$ & $[\valAYF{}, \valAYG{}]$ & $[\valAYI{}, \valAYJ{}]$ \\
Qwen & MATH & \valAYT{} & [\valAYU{}, \valAYV{}] & [\valAYW{}, \valAYX{}] & $[\valAYZ{}, \valAZA{}]$ & $[\valAZC{}, \valAZD{}]$ \\
Qwen & OlympiadBench & \valAZN{} & $[\valAZO{}, \valAZP{}]$ & $[\valAZQ{}, \valAZR{}]$ & $[\valAZT{}, \valAZU{}]$ & $[\valAZW{}, \valAZX{}]$ \\
Gemma & GSM8K & $\valBAH{}$ & $[\valBAI{}, \valBAJ{}]$ & $[\valBAK{}, \valBAL{}]$ & $[\valBAN{}, \valBAO{}]$ & $[\valBAQ{}, \valBAR{}]$ \\
Gemma & MATH & \valBBB{} & $[\valBBC{}, \valBBD{}]$ & $[\valBBE{}, \valBBF{}]$ & $[\valBBH{}, \valBBI{}]$ & $[\valBBK{}, \valBBL{}]$ \\
Gemma & OlympiadBench & $\valBBV{}$ & $[\valBBW{}, \valBBX{}]$ & $[\valBBY{}, \valBBZ{}]$ & $[\valBCB{}, \valBCC{}]$ & $[\valBCE{}, \valBCF{}]$ \\
\bottomrule\end{tabular*}\endgroup
}
\widetable{crossed}{\textbf{ORM risk under crossed policies.}
$R_{ij}$ uses confidence order $i$ and verdicts $j$ ($r$ raw, $f$ Platt). The first four numbers split $R_{rr}$ and $R_{ff}$ into $\hat K_b^{\rm emp}$ and $\hat O_b^{\rm emp}$. Order and verdict contributions sum to $R_{ff}-R_{rr}$ before rounding.}{\begingroup\small\setlength{\tabcolsep}{1.8pt}
\begin{tabular*}{\linewidth}{@{\extracolsep{\fill}}llrrrrrrrr@{}}
\toprule
Family & Subset & Raw $\hat K_b^{\rm emp}$ & Raw $\hat O_b^{\rm emp}$ & Fit $\hat K_b^{\rm emp}$ & Fit $\hat O_b^{\rm emp}$ & $R_{fr}$ & $R_{rf}$ & Order & Verdict \\
\midrule
Qwen & GSM8K & \valAYK{} & \valAYL{} & \valAYM{} & \valAYN{} & \valAYO{} & \valAYP{} & $\valAYQ{}$ & $\valAYR{}$ \\
Qwen & MATH & \valAZE{} & \valAZF{} & \valAZG{} & \valAZH{} & \valAZI{} & \valAZJ{} & $\valAZK{}$ & $\valAZL{}$ \\
Qwen & OlympiadBench & \valAZY{} & \valAZZ{} & \valBAA{} & \valBAB{} & \valBAC{} & \valBAD{} & $\valBAE{}$ & $\valBAF{}$ \\
Gemma & GSM8K & \valBAS{} & \valBAT{} & \valBAU{} & \valBAV{} & \valBAW{} & \valBAX{} & $\valBAY{}$ & $\valBAZ{}$ \\
Gemma & MATH & \valBBM{} & \valBBN{} & \valBBO{} & \valBBP{} & \valBBQ{} & \valBBR{} & $\valBBS{}$ & $\valBBT{}$ \\
Gemma & OlympiadBench & \valBCG{} & \valBCH{} & \valBCI{} & \valBCJ{} & \valBCK{} & \valBCL{} & $\valBCM{}$ & $\valBCN{}$ \\
\bottomrule\end{tabular*}\endgroup
}
\paragraph{Clustered intervals.}
We group ProcessBench chains by whitespace-normalized problem text. Each draw samples as many problems with replacement as observed in the subset and includes every chain of each sampled problem. The heads and families share draws. We recompute ranks and the retained count on each draw, holding calibration fixed. The PRM interval on Qwen OlympiadBench includes zero.

\paragraph{Reading the split.}
For each distinct score, the smaller harmonic-weighted error of the two possible verdicts contributes to $\hat K_b^{\rm emp}$. The excess for the chosen verdict contributes to $\hat O_b^{\rm emp}$. This empirical oracle uses evaluation labels. Its value can depend on score ties. For a fixed confidence order, changing only verdicts leaves $\hat K_b^{\rm emp}$ unchanged. To isolate the order contribution we average $R_{fr}-R_{rr}$ and $R_{ff}-R_{rf}$. The remainder is the verdict contribution. We check the identity on the full grid of raw, temperature, intercept-only and Platt orders and verdicts for ORM, PRM and min-PRM in every cell.

\begin{figure}[t]
\centering
\includegraphics[width=\textwidth]{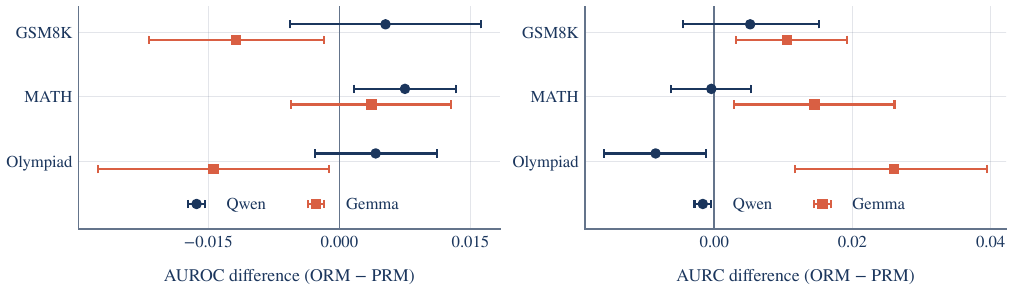}
\caption{\textbf{Calibration screen.} ORM minus last-step PRM with paired \ciLevel{} intervals. Positive AUROC favors ORM and positive fitted AURC favors PRM. AUROC uses DeLong intervals and AURC uses a problem-cluster bootstrap.}
\label{fig:differences}
\end{figure}

\clearpage
\section{Reproducibility and corpus design}\label{app:recipe}

\widetable{recipe}{Original adaptation panels. Counts are per family and adapter. The pilot trajectories repeat the calibration split's training examples at the Gemma rerun learning rate.}{\begingroup\small\setlength{\tabcolsep}{1.8pt}
\begin{tabular*}{\linewidth}{@{\extracolsep{\fill}}lrrrrrrrr@{}}
\toprule
Screen & Seed & Train & Cal. & Test & Updates & Batch & AdamW rate & Decay \\
\midrule
Sweep & \valBRP{} & \valBRQ{} & \valBRR{} & \valBRS{} & \valBRT{} & \valBRU{} & $5e-6$ & 0.1 \\
Calibration & \valBSB{} & \valBSC{} & \valBSD{} & \valBSE{} & \valBSF{} & \valBSG{} & $4e-6$ & 0.1 \\
Gemma rerun & \valBSH{} & \valBSI{} & \valBSJ{} & \valBSK{} & \valBSL{} & \valBSM{} & $3e-6$ & 0.1 \\
\midrule
\multicolumn{9}{l}{Query/value LoRA: rank \adapterRank{}, alpha \adapterScale{}, dropout \adapterDrop{}. Gradient norm cap \gradClip{}. ECE bins: 15.}\\
\multicolumn{9}{l}{WikiText-2 test: \wikiWindows{} windows of \wikiLength{} tokens. Base PPL: \qwenBase{} (Qwen), \gemmaBase{} (Gemma).}\\
\bottomrule\end{tabular*}\endgroup
}
We compared each original adapter with its backbone using identical unformatted Wikipedia text.\footnote{The original rule capped increases in both WikiText-2 and calibration loss at $\guard{}$ nats. Base perplexities were \gemmaBase{} for Gemma and \qwenBase{} for Qwen. The exploratory seed-79 Gemma ORM exceeded the Wiki limit by $\excess{}$ nats ($\wiki{}$). The calibration panel and seed-97 Gemma rerun passed both checks. Rerun Wiki changes were $\cleanOrmWiki{}$ and $\cleanPrmWiki{}$, calibration changes $\cleanOrmCal{}$ and $\cleanPrmCal{}$ for ORM and PRM. The panels reuse test traces. Table~\ref{tab:sweep} is exploratory and contributes no source refits.}

\paragraph{Training and scoring.}
In the original panels each row starts from the same family backbone with new adapters. We interleave balanced PRM800K phase-two test chains, excluding evaluation problems and separating calibration problems. We use bfloat16 backbones and separate query/value LoRA adapters (rank \adapterRank{}, scale parameter \adapterScale{}, zero dropout), fixed learning rates and gradient norm clipping at one. The margin is the single-token VALID logit minus INVALID, with ties classified valid. Prefixes are scored without truncation. The last and minimum rules reuse the same process adapter.
\paragraph{Reading across tables.}

Table~\ref{tab:sweep} uses the initial sweep. Table~\ref{tab:calibration} and Tables~\ref{tab:detail}--\ref{tab:paired} reuse one separately trained pair per family. Thus Qwen MATH minimum AUROC and Qwen GSM8K last-step retained accuracy need not match across screens. Table~\ref{tab:sweep} uses raw signed margins for ranking, with temperature per method for ECE and confidence $\sigma(|x|/T)-1/2$. The original calibration comparison uses raw, temperature and Platt scores on identical margins.

\widetable{temperatures}{Stored or replayed temperatures rounded to four decimal places. The offline minimum fit is separate from the raw minimum in Table~\ref{tab:detail}.}{\begingroup\small\setlength{\tabcolsep}{1.8pt}
\begin{tabular*}{\linewidth}{@{\extracolsep{\fill}}llrrr@{}}
\toprule
Screen & Family & Outcome & Last step & Minimum (offline only) \\
\midrule
Calibration & Gemma & 2.7968 & 3.4820 & 33.5771 \\
Calibration & Qwen & 1.7056 & 1.1849 & 2.2481 \\
Replication & Gemma & 2.9157 & 3.5074 & --- \\
\bottomrule\end{tabular*}\endgroup
}
\paragraph{Calibration and ties.}

Fit $1/T$ by binary negative log likelihood on $[0.001,1000]$ by bisection (60 iterations for the sweep, 64 otherwise). Intercept-only fits minimize unpenalized log loss with unit slope. Platt minimizes mean binary log loss on traces, plus $10^{-4}(a^2+d^2)/2$ with $a\ge10^{-8}$. Trace confidence after the sweep is absolute transformed margin. Sort descending, then by ascending SHA-256 digest of the UTF-8 string \texttt{seed:ID} using the seed in the corresponding row. Equal-width ECE uses 15 bins on traces.

\paragraph{Wikipedia retention.}
Each family's own tokenizer encodes raw WikiText-2 test text without automatic special tokens. Use the first \wikiWindows{} disjoint windows of \wikiLength{} tokens including BOS when available. Score only within-window content-to-content transitions, excluding the first content target and all window boundaries. Exponentiate pooled mean token loss. Base perplexities of \qwenBase{} (Qwen) and \gemmaBase{} (Gemma) differ sharply. The check compares each adapter to its own base on identical tokens and masks. It cannot diagnose the high Gemma baseline or compare absolute capability across tokenizers.

\clearpage
\section{Uncertainty in the policy comparison}
\widetable{attribution}{\textbf{Crossed ORM risks.} Unique counts singleton scores. $-\Delta\mathrm{AURC}=R_{rr}-R_{ff}$ gives absolute risk reduction ($100\%$ of draws improved in every cell). The next two columns give percentile \ciLevel{} intervals; unconstrained Share ($100A/D$, rounded to $0.1\%$) can exceed $100\%$ when verdicts slightly offset the order gain (unrounded Gemma GSM8K upper endpoint $\gemmaGsmkShareHi{}\%$). Order share equals $(\mathrm{First}+\mathrm{Last})/2$, while Ties averages harmonic weights within each tied absolute score before averaging the paths.}{\begingroup\small\setlength{\tabcolsep}{1.8pt}
\begin{tabular*}{\linewidth}{@{\extracolsep{\fill}}llrrrrrrrr@{}}
\toprule
Family & Subset & Unique & $-\Delta$AURC & Order $-$ verdict & Share (\%) & Order share (\%) & First & Last & Ties \\
\midrule
Qwen & GSM8K & \valBNE{} & \valBNF{} & $[\valBNG{}, \valBNH{}]$ & [\valBNI{}, \valBNJ{}] & \valBNK{} & \valBNL{} & \valBNM{} & \valBNN{} \\
Qwen & MATH & \valBNO{} & \valBNP{} & $[\valBNQ{}, \valBNR{}]$ & [\valBNS{}, \valBNT{}] & \valBNU{} & \valBNV{} & \valBNW{} & \valBNX{} \\
Qwen & OlympiadBench & \valBNY{} & \valBNZ{} & $[\valBOA{}, \valBOB{}]$ & [\valBOC{}, \valBOD{}] & \valBOE{} & \valBOF{} & \valBOG{} & \valBOH{} \\
Gemma & GSM8K & \valBPB{} & \valBPC{} & $[\valBPD{}, \valBPE{}]$ & [\valBPF{}, \valBPG{}] & \valBPH{} & \valBPI{} & \valBPJ{} & \valBPK{} \\
Gemma & MATH & \valBPL{} & \valBPM{} & $[\valBPN{}, \valBPO{}]$ & [\valBPP{}, \valBPQ{}] & \valBPR{} & \valBPS{} & \valBPT{} & \valBPU{} \\
Gemma & OlympiadBench & \valBPV{} & \valBPW{} & $[\valBPX{}, \valBPY{}]$ & [\valBPZ{}, \valBQA{}] & \valBQB{} & \valBQC{} & \valBQD{} & \valBQE{} \\
\bottomrule\end{tabular*}\endgroup
}
\paragraph{Sign and denominator.}
Use the problem draws in Table~\ref{tab:paired} (\clusterDraws{} draws, seed \resampleSeed{}). Recompute the four risks jointly, reranking all copies and preserving the original hash order. On each draw let
\[
 D=R_{ff}-R_{rr},\qquad A=0.5[(R_{fr}-R_{rr})+(R_{ff}-R_{rf})],\qquad V=D-A .
\]
Expanding gives $A-V=R_{fr}-R_{rf}$ and $A=R_{fr}-R_{rr}+I/2$ for interaction $I=R_{ff}-R_{fr}-R_{rf}+R_{rr}$. Negative $A-V$ means greater risk reduction from changing order. Every draw improved in each cell. We report $100A/D$ on improving draws only. Individual path shares span \pathRange{}, and tie-averaged shares span \tieRange{}. Neither calculation uses a score-grouped oracle.
\paragraph{Narrow discrimination contrast.}
For Qwen OlympiadBench the paired problem-cluster \ciLevel{} interval for ORM minus minimum AUROC is $\clusterMin{}$ at \clusterDraws{} draws (against the last step, $\clusterLast{}$). Expanding to \clusterDrawsTwentyK{} problem-cluster draws yields \clusterMinTwentyK{} at seed \resampleSeed{} (lower endpoint \clusterMinTwentyKLoRange{} across four seeds) for minimum PRM, and \clusterLastTwentyK{} against the last step. These are nominal intervals conditional on the trained heads.
\widetable{refits}{\textbf{Calibration-sample sensitivity.} Point coefficients for $ax+d$ and cut $\hat b=-d/a$, with bootstrap sample standard deviations and percentile \ciLevel{} intervals.}{\begingroup\small\setlength{\tabcolsep}{1.8pt}
\begin{tabular*}{\linewidth}{@{\extracolsep{\fill}}llrrrrrrr@{}}
\toprule
Family & Head & $a$ & $d$ & SD($d$) & Interval for $d$ & $\hat b$ & SD($\hat b$) & Interval for $\hat b$ \\
\midrule
Qwen & ORM & \valBOI{} & $\valBOJ{}$ & \valBOK{} & $[\valBOL{}, \valBOM{}]$ & \valBON{} & \valBOO{} & [\valBOP{}, \valBOQ{}] \\
Qwen & PRM & \valBOR{} & $\valBOS{}$ & \valBOT{} & $[\valBOU{}, \valBOV{}]$ & \valBOW{} & \valBOX{} & [\valBOY{}, \valBOZ{}] \\
Gemma & ORM & \valBQF{} & $\valBQG{}$ & \valBQH{} & $[\valBQI{}, \valBQJ{}]$ & \valBQK{} & \valBQL{} & [\valBQM{}, \valBQN{}] \\
Gemma & PRM & \valBQO{} & $\valBQP{}$ & \valBQQ{} & $[\valBQR{}, \valBQS{}]$ & \valBQT{} & \valBQU{} & [\valBQV{}, \valBQW{}] \\
\bottomrule\end{tabular*}\endgroup
}
\paragraph{Different sampling questions.}
Resample \calSize{} calibration rows with replacement \clusterDraws{} times (seed \resampleSeed{}, common indices across heads and families), refitting the penalized sigmoid each time. One intercept and cut per head apply across all subsets. These draws describe variability in the PRM800K fit. They do not propagate into the fixed-fit ProcessBench intervals or measure bias under distribution shift.
\widetable{bridge}{\textbf{Matching the screens.} The sweep uses its own temperature for ECE and confidence. Only the final two columns isolate temperature on identical margins. Dashes indicate no temperature arm in the primary calibration comparison. SEL80 denotes \selAt{}.}{\begingroup\small\setlength{\tabcolsep}{1.8pt}
\begin{tabular*}{\linewidth}{@{\extracolsep{\fill}}lllrrr@{}}
\toprule
Qwen subset & Head & Metric & Sweep & Calibration raw & Calibration temp \\
\midrule
MATH & min-PRM & AUROC & \valBXY{} & \valBXZ{} & \valBYA{} \\
MATH & min-PRM & SEL80 & \valBYB{} & \valBYC{} & \valBYD{} \\
MATH & min-PRM & AURC & \valBYE{} & \valBYF{} & \valBYG{} \\
OlympiadBench & min-PRM & SEL80 & \valBYH{} & \valBYI{} & \valBYJ{} \\
GSM8K & PRM & SEL80 & \valBYK{} & \valBYL{} & \valBYM{} \\
GSM8K & ORM & AURC & \valBYN{} & \valBYO{} & \valBYP{} \\
GSM8K & ORM & ECE & \valBYQ{} & \valBYR{} & \valBYS{} \\
\bottomrule\end{tabular*}\endgroup
}

\widetable{process}{Last-step PRM crossed risks. Better gives the percentage of fixed-fit problem bootstrap draws with lower fitted risk. Negative components reduce risk.}{\begingroup\small\setlength{\tabcolsep}{2pt}
\begin{tabular*}{\linewidth}{@{\extracolsep{\fill}}lrrrrrrrrr@{}}\toprule
Family & Subset & $R_{rr}$ & $R_{fr}$ & $R_{rf}$ & $R_{ff}$ & $D$ & $A$ & $V$ & Better \\\midrule
Qwen & GSM8K & $0.12011$ & $0.08023$ & $0.11743$ & $0.07650$ & $-0.04361$ & $-0.04041$ & $-0.00320$ & 100.0 \\
Qwen & MATH & $0.07164$ & $0.04831$ & $0.07062$ & $0.04744$ & $-0.02420$ & $-0.02325$ & $-0.00095$ & 100.0 \\
Qwen & OLYMPIAD & $0.07256$ & $0.06947$ & $0.07595$ & $0.07128$ & $-0.00127$ & $-0.00388$ & $0.00260$ & 58.7 \\
Gemma & GSM8K & $0.06032$ & $0.03328$ & $0.05619$ & $0.03039$ & $-0.02993$ & $-0.02642$ & $-0.00351$ & 100.0 \\
Gemma & MATH & $0.16434$ & $0.11666$ & $0.12784$ & $0.05677$ & $-0.10757$ & $-0.05938$ & $-0.04819$ & 100.0 \\
Gemma & OLYMPIAD & $0.23827$ & $0.20357$ & $0.15889$ & $0.05946$ & $-0.17881$ & $-0.06707$ & $-0.11174$ & 100.0 \\
\bottomrule\end{tabular*}\endgroup
}
\subsection{Thresholds selected on calibration traces}\label{app:objectives}
Tables~\ref{tab:cutsGrade}, \ref{tab:cutsMath} and \ref{tab:cutsOlympiad} use the same calibration choices. Raw and temperature share a cut. Shift fits only the intercept. Acc., Risk and Sel. optimize calibration accuracy, AURC and retained accuracy, respectively. The signed cut difference is relative to Platt. Accuracy and retained accuracy are percentages. FA and FR count retained errors. The search uses observed margins for verdict changes and pairwise midpoints for order changes. Between consecutive events we test the midpoint and outside the extremes we move one logit past the event.
\widetable{cutsGrade}{GSM8K evaluation.}{\begingroup\small\setlength{\tabcolsep}{2pt}
\begin{tabular*}{\linewidth}{@{\extracolsep{\fill}}lrrrrrrrrr@{}}\toprule
Family & Head & Fit & Cut & $\Delta b$ & AURC & Acc. & Sel. & FA & FR \\\midrule
Qwen & ORM & Raw/T & $0.0000$ & $-1.9410$ & 0.15494 & 72.50 & 76.25 & 75 & 1 \\
Qwen & ORM & Shift & $1.9408$ & $-0.0002$ & 0.08169 & 80.75 & 86.88 & 37 & 5 \\
Qwen & ORM & Platt & $1.9410$ & $+0.0000$ & 0.08169 & 80.75 & 86.88 & 37 & 5 \\
Qwen & ORM & Acc. & $2.6562$ & $+0.7152$ & 0.06349 & 82.50 & 89.06 & 28 & 7 \\
Qwen & ORM & Risk & $1.5000$ & $-0.4410$ & 0.10045 & 79.75 & 84.69 & 46 & 3 \\
Qwen & ORM & Sel. & $2.4375$ & $+0.4965$ & 0.06696 & 82.25 & 89.06 & 28 & 7 \\
Qwen & PRM & Raw/T & $0.0000$ & $-0.9968$ & 0.12011 & 77.75 & 81.25 & 57 & 3 \\
Qwen & PRM & Shift & $0.9887$ & $-0.0081$ & 0.07650 & 82.00 & 86.56 & 37 & 6 \\
Qwen & PRM & Platt & $0.9968$ & $+0.0000$ & 0.07650 & 82.00 & 86.56 & 37 & 6 \\
Qwen & PRM & Acc. & $1.9062$ & $+0.9094$ & 0.06345 & 83.75 & 89.06 & 25 & 10 \\
Qwen & PRM & Risk & $0.5625$ & $-0.4343$ & 0.09174 & 81.00 & 85.62 & 42 & 4 \\
Qwen & PRM & Sel. & $0.8750$ & $-0.1218$ & 0.07947 & 81.50 & 86.56 & 38 & 5 \\
Gemma & ORM & Raw/T & $0.0000$ & $-1.6200$ & 0.05337 & 88.00 & 92.50 & 23 & 1 \\
Gemma & ORM & Shift & $1.5646$ & $-0.0554$ & 0.04115 & 89.25 & 93.44 & 20 & 1 \\
Gemma & ORM & Platt & $1.6200$ & $+0.0000$ & 0.04095 & 89.25 & 93.44 & 20 & 1 \\
Gemma & ORM & Acc. & $1.3750$ & $-0.2450$ & 0.04248 & 88.75 & 93.44 & 20 & 1 \\
Gemma & ORM & Risk & $1.2500$ & $-0.3700$ & 0.04345 & 88.75 & 93.44 & 20 & 1 \\
Gemma & ORM & Sel. & $1.6200$ & $+0.0000$ & 0.04095 & 89.25 & 93.44 & 20 & 1 \\
Gemma & PRM & Raw/T & $0.0000$ & $-3.5298$ & 0.06032 & 85.50 & 90.94 & 29 & 0 \\
Gemma & PRM & Shift & $3.5570$ & $+0.0271$ & 0.03027 & 90.75 & 94.38 & 16 & 2 \\
Gemma & PRM & Platt & $3.5298$ & $+0.0000$ & 0.03039 & 90.75 & 94.69 & 16 & 1 \\
Gemma & PRM & Acc. & $4.0645$ & $+0.5346$ & 0.02744 & 90.75 & 95.31 & 13 & 2 \\
Gemma & PRM & Risk & $3.3096$ & $-0.2203$ & 0.03162 & 90.50 & 94.69 & 16 & 1 \\
Gemma & PRM & Sel. & $3.9375$ & $+0.4077$ & 0.02805 & 91.00 & 94.69 & 15 & 2 \\
\bottomrule\end{tabular*}\endgroup
}
\widetable{cutsMath}{MATH evaluation.}{\begingroup\small\setlength{\tabcolsep}{2pt}
\begin{tabular*}{\linewidth}{@{\extracolsep{\fill}}lrrrrrrrrr@{}}\toprule
Family & Head & Fit & Cut & $\Delta b$ & AURC & Acc. & Sel. & FA & FR \\\midrule
Qwen & ORM & Raw/T & $0.0000$ & $-1.9410$ & 0.13127 & 78.70 & 81.75 & 144 & 2 \\
Qwen & ORM & Shift & $1.9408$ & $-0.0002$ & 0.04702 & 83.70 & 90.62 & 59 & 16 \\
Qwen & ORM & Platt & $1.9410$ & $+0.0000$ & 0.04702 & 83.70 & 90.62 & 59 & 16 \\
Qwen & ORM & Acc. & $2.6562$ & $+0.7152$ & 0.04109 & 83.90 & 91.12 & 40 & 31 \\
Qwen & ORM & Risk & $1.5000$ & $-0.4410$ & 0.06011 & 83.20 & 89.38 & 76 & 9 \\
Qwen & ORM & Sel. & $2.4375$ & $+0.4965$ & 0.04142 & 83.20 & 90.75 & 48 & 26 \\
Qwen & PRM & Raw/T & $0.0000$ & $-0.9968$ & 0.07164 & 83.40 & 88.88 & 73 & 16 \\
Qwen & PRM & Shift & $0.9887$ & $-0.0081$ & 0.04744 & 84.50 & 90.62 & 41 & 34 \\
Qwen & PRM & Platt & $0.9968$ & $+0.0000$ & 0.04744 & 84.50 & 90.62 & 41 & 34 \\
Qwen & PRM & Acc. & $1.9062$ & $+0.9094$ & 0.06001 & 83.90 & 88.50 & 18 & 74 \\
Qwen & PRM & Risk & $0.5625$ & $-0.4343$ & 0.05132 & 84.20 & 90.62 & 47 & 28 \\
Qwen & PRM & Sel. & $0.8750$ & $-0.1218$ & 0.04765 & 84.50 & 90.75 & 42 & 32 \\
Gemma & ORM & Raw/T & $0.0000$ & $-1.6200$ & 0.11554 & 77.90 & 82.50 & 135 & 5 \\
Gemma & ORM & Shift & $1.5646$ & $-0.0554$ & 0.07201 & 83.90 & 89.50 & 78 & 6 \\
Gemma & ORM & Platt & $1.6200$ & $+0.0000$ & 0.07128 & 83.90 & 89.50 & 78 & 6 \\
Gemma & ORM & Acc. & $1.3750$ & $-0.2450$ & 0.07692 & 83.40 & 88.75 & 84 & 6 \\
Gemma & ORM & Risk & $1.2500$ & $-0.3700$ & 0.08002 & 83.40 & 88.12 & 89 & 6 \\
Gemma & ORM & Sel. & $1.6200$ & $+0.0000$ & 0.07128 & 83.90 & 89.50 & 78 & 6 \\
Gemma & PRM & Raw/T & $0.0000$ & $-3.5298$ & 0.16434 & 68.50 & 73.62 & 207 & 4 \\
Gemma & PRM & Shift & $3.5570$ & $+0.0271$ & 0.05627 & 85.70 & 91.75 & 52 & 14 \\
Gemma & PRM & Platt & $3.5298$ & $+0.0000$ & 0.05677 & 85.70 & 91.75 & 52 & 14 \\
Gemma & PRM & Acc. & $4.0645$ & $+0.5346$ & 0.05062 & 85.20 & 92.12 & 39 & 24 \\
Gemma & PRM & Risk & $3.3096$ & $-0.2203$ & 0.06032 & 85.80 & 91.25 & 57 & 13 \\
Gemma & PRM & Sel. & $3.9375$ & $+0.4077$ & 0.05190 & 85.40 & 92.12 & 42 & 21 \\
\bottomrule\end{tabular*}\endgroup
}
\widetable{cutsOlympiad}{OlympiadBench evaluation.}{\begingroup\small\setlength{\tabcolsep}{2pt}
\begin{tabular*}{\linewidth}{@{\extracolsep{\fill}}lrrrrrrrrr@{}}\toprule
Family & Head & Fit & Cut & $\Delta b$ & AURC & Acc. & Sel. & FA & FR \\\midrule
Qwen & ORM & Raw/T & $0.0000$ & $-1.9410$ & 0.16007 & 77.40 & 81.75 & 133 & 13 \\
Qwen & ORM & Shift & $1.9408$ & $-0.0002$ & 0.06280 & 82.80 & 88.62 & 45 & 46 \\
Qwen & ORM & Platt & $1.9410$ & $+0.0000$ & 0.06280 & 82.80 & 88.62 & 45 & 46 \\
Qwen & ORM & Acc. & $2.6562$ & $+0.7152$ & 0.06483 & 82.00 & 88.25 & 29 & 65 \\
Qwen & ORM & Risk & $1.5000$ & $-0.4410$ & 0.06943 & 82.60 & 87.88 & 59 & 38 \\
Qwen & ORM & Sel. & $2.4375$ & $+0.4965$ & 0.06314 & 82.90 & 88.38 & 33 & 60 \\
Qwen & PRM & Raw/T & $0.0000$ & $-0.9968$ & 0.07256 & 82.50 & 87.62 & 54 & 45 \\
Qwen & PRM & Shift & $0.9887$ & $-0.0081$ & 0.07128 & 80.10 & 86.88 & 17 & 88 \\
Qwen & PRM & Platt & $0.9968$ & $+0.0000$ & 0.07128 & 80.10 & 86.88 & 17 & 88 \\
Qwen & PRM & Acc. & $1.9062$ & $+0.9094$ & 0.08949 & 75.80 & 82.00 & 5 & 139 \\
Qwen & PRM & Risk & $0.5625$ & $-0.4343$ & 0.06656 & 81.70 & 87.62 & 29 & 70 \\
Qwen & PRM & Sel. & $0.8750$ & $-0.1218$ & 0.06992 & 80.80 & 87.00 & 21 & 83 \\
Gemma & ORM & Raw/T & $0.0000$ & $-1.6200$ & 0.15986 & 73.30 & 77.38 & 165 & 16 \\
Gemma & ORM & Shift & $1.5646$ & $-0.0554$ & 0.08641 & 82.50 & 88.38 & 63 & 30 \\
Gemma & ORM & Platt & $1.6200$ & $+0.0000$ & 0.08548 & 82.50 & 88.38 & 63 & 30 \\
Gemma & ORM & Acc. & $1.3750$ & $-0.2450$ & 0.09267 & 81.70 & 87.38 & 73 & 28 \\
Gemma & ORM & Risk & $1.2500$ & $-0.3700$ & 0.09686 & 81.20 & 86.75 & 80 & 26 \\
Gemma & ORM & Sel. & $1.6200$ & $+0.0000$ & 0.08548 & 82.50 & 88.38 & 63 & 30 \\
Gemma & PRM & Raw/T & $0.0000$ & $-3.5298$ & 0.23827 & 60.80 & 66.12 & 267 & 4 \\
Gemma & PRM & Shift & $3.5570$ & $+0.0271$ & 0.05930 & 85.50 & 91.00 & 24 & 48 \\
Gemma & PRM & Platt & $3.5298$ & $+0.0000$ & 0.05946 & 85.50 & 91.00 & 24 & 48 \\
Gemma & PRM & Acc. & $4.0645$ & $+0.5346$ & 0.05904 & 85.00 & 89.88 & 19 & 62 \\
Gemma & PRM & Risk & $3.3096$ & $-0.2203$ & 0.06118 & 86.00 & 91.12 & 32 & 39 \\
Gemma & PRM & Sel. & $3.9375$ & $+0.4077$ & 0.05858 & 85.60 & 90.62 & 20 & 55 \\
\bottomrule\end{tabular*}\endgroup
}
\subsection{Training on the official PRM800K split}
\widetable{learning}{Seed means across the training trajectory. We report standard errors for calibration negative log likelihood and ProcessBench AUROC. Accuracy uses either a two-parameter sigmoid or a sigmoid with log step count. NA denotes an unevaluated checkpoint or an inapplicable model. Initial AUROC is common across seeds because the backbone is fixed.}{\begingroup\small\begin{tabular*}{\linewidth}{@{\extracolsep{\fill}}llrrrrr@{}}
\toprule
Family & Head & Step & Cal. NLL & AUROC & Platt (\%) & Length (\%)\\
\midrule
Qwen & Min & 0 & 0.6823$\pm$0.0050 & 0.8860$\pm$0.0000 & 80.5 & 76.2\\
Qwen & Min & 64 & 0.7592$\pm$0.0159 & NA & NA & NA\\
Qwen & Min & 128 & 0.7765$\pm$0.0115 & 0.8955$\pm$0.0007 & 81.6 & 76.1\\
Qwen & Min & 256 & 0.7656$\pm$0.0050 & NA & NA & NA\\
Qwen & Min & 384 & 0.7517$\pm$0.0116 & 0.8978$\pm$0.0007 & 81.9 & 77.2\\
Qwen & Last & 0 & 0.4047$\pm$0.0122 & 0.9041$\pm$0.0000 & 82.4 & NA\\
Qwen & Last & 64 & 0.7959$\pm$0.0218 & NA & NA & NA\\
Qwen & Last & 128 & 0.8037$\pm$0.0160 & 0.9070$\pm$0.0004 & 82.7 & NA\\
Qwen & Last & 256 & 0.7754$\pm$0.0060 & NA & NA & NA\\
Qwen & Last & 384 & 0.7525$\pm$0.0158 & 0.9065$\pm$0.0007 & 82.6 & NA\\
Qwen & ORM & 0 & 0.4447$\pm$0.0084 & 0.9124$\pm$0.0000 & 82.5 & NA\\
Qwen & ORM & 64 & 0.3146$\pm$0.0074 & NA & NA & NA\\
Qwen & ORM & 128 & 0.2478$\pm$0.0073 & 0.9134$\pm$0.0003 & 82.1 & NA\\
Qwen & ORM & 256 & 0.1672$\pm$0.0067 & NA & NA & NA\\
Qwen & ORM & 384 & 0.1569$\pm$0.0071 & 0.9138$\pm$0.0003 & 79.2 & NA\\
Gemma & Min & 0 & 1.7122$\pm$0.0444 & 0.7248$\pm$0.0000 & 60.2 & 48.7\\
Gemma & Min & 64 & 1.0517$\pm$0.0323 & NA & NA & NA\\
Gemma & Min & 128 & 0.8585$\pm$0.0057 & 0.8556$\pm$0.0022 & 79.3 & 63.4\\
Gemma & Min & 256 & 0.8246$\pm$0.0147 & NA & NA & NA\\
Gemma & Min & 384 & 0.8051$\pm$0.0384 & 0.8649$\pm$0.0002 & 79.6 & 65.0\\
Gemma & Last & 0 & 0.7636$\pm$0.0028 & 0.9296$\pm$0.0000 & 86.6 & NA\\
Gemma & Last & 64 & 1.0723$\pm$0.0405 & NA & NA & NA\\
Gemma & Last & 128 & 0.7746$\pm$0.0259 & 0.9098$\pm$0.0016 & 83.2 & NA\\
Gemma & Last & 256 & 0.7210$\pm$0.0207 & NA & NA & NA\\
Gemma & Last & 384 & 0.6891$\pm$0.0193 & 0.9082$\pm$0.0019 & 83.2 & NA\\
Gemma & ORM & 0 & 0.3302$\pm$0.0262 & 0.9228$\pm$0.0000 & 83.0 & NA\\
Gemma & ORM & 64 & 0.2838$\pm$0.0323 & NA & NA & NA\\
Gemma & ORM & 128 & 0.2422$\pm$0.0115 & 0.9243$\pm$0.0013 & 79.2 & NA\\
Gemma & ORM & 256 & 0.1543$\pm$0.0096 & NA & NA & NA\\
Gemma & ORM & 384 & 0.1495$\pm$0.0109 & 0.9196$\pm$0.0028 & 71.6 & NA\\
\bottomrule\end{tabular*}\endgroup
}
\subsection{Single-seed pilot on repeated examples}\label{app:pilot}
\paragraph{Matched training trajectories.}
Starting with adapters disabled, we cycle through the same balanced \trainN{} training traces in fixed order for \passes{} passes (seed \runSeed{}, batch \batchN{}, AdamW rate $\cleanLR{}$). We record calibration loss at steps \stepList{} and test only at steps \testList{}. At each test checkpoint we refit temperature and Platt parameters using calibration labels alone. The first pass matches the number of updates in the fixed-margin experiment. The learning rates differ, so we compare budgets within each trajectory.

\paragraph{Two diagnostics.}
We call a head stable if the range of its chain-weighted calibration loss over steps \lateList{} is at most $0.01$ nat. We separately compare each adapter to its own backbone on cleaned WikiText-2 prose. This check measures a change in token loss on unrelated text. It cannot certify convergence of a verifier or retention of reasoning skills.

\begin{table*}[t]
\centering
\caption{\textbf{Matched training budgets on \testCount{} traces.} ORM and PRM give Platt accuracy (\%). W/L counts ORM wins and losses on discordant full verdicts with two-sided exact McNemar $p$. Raw PRM gives last-step accuracy (\%) at zero. Both ECE columns concern the PRM. Risk O and P give fitted ORM and PRM AURC.}
\label{tab:objectives}
\begingroup\small\setlength{\tabcolsep}{2pt}
\begin{tabular*}{\linewidth}{@{\extracolsep{\fill}}lrrrrrrrrrr@{}}\toprule
Family & Step & ORM & PRM & W/L & $p$ & Raw PRM & ECE raw & ECE fit & Risk O & Risk P \\\midrule
Qwen & 0 & 82.62 & 82.21 & 108/98 & $0.531$ & 82.00 & 0.0837 & 0.0495 & 0.0597 & 0.0616 \\
Qwen & 16 & 82.79 & 82.21 & 107/93 & $0.358$ & 82.12 & 0.0863 & 0.0529 & 0.0607 & 0.0614 \\
Qwen & 256 & 82.83 & 82.50 & 83/75 & $0.578$ & 69.17 & 0.3009 & 0.0398 & 0.0619 & 0.0593 \\
Gemma & 0 & 84.33 & 86.75 & 75/133 & $7.01\mathrm{e}{-}5$ & 68.79 & 0.2865 & 0.0631 & 0.0751 & 0.0550 \\
Gemma & 16 & 83.88 & 86.33 & 74/133 & $4.98\mathrm{e}{-}5$ & 68.79 & 0.2879 & 0.0643 & 0.0746 & 0.0555 \\
Gemma & 256 & 83.46 & 84.54 & 154/180 & $0.171$ & 58.17 & 0.3704 & 0.0465 & 0.0808 & 0.0618 \\
\bottomrule\end{tabular*}\endgroup

\end{table*}
\begin{figure*}[t]
\centering
\includegraphics{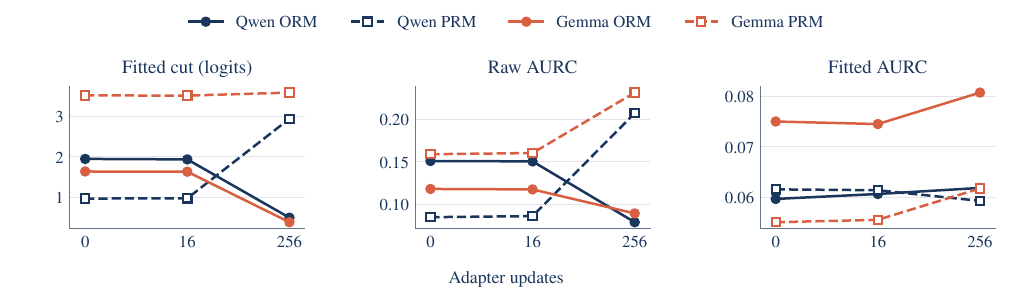}
\caption{Platt cut and test risk at each evaluated budget. Horizontal spacing is categorical. The right panel expands the fitted risk scale. Curves connect evaluations of the same head on the same traces.}
\label{fig:budget}
\end{figure*}

\paragraph{Before adaptation.}
With adapters disabled, Gemma's fitted last-step accuracy exceeds its fitted outcome accuracy. Qwen starts with a small difference in the opposite direction (Table~\ref{tab:objectives}). The prompts ask different questions even at step zero. A difference at this point cannot be attributed to the supervision received during adaptation.

\paragraph{After repeated exposure.}
At step \finalStep{}, neither family shows a significant full-accuracy difference between fitted heads. For retained-and-correct credit the ORM win/loss counts are \qwenCredit{} ($p={}$\qwenCreditP{}) on Qwen and \gemmaCredit{} ($p={}$\gemmaCreditP{}) on Gemma. These trace-level tests are descriptive because multiple solutions can share a problem. Failure to reject equality does not establish equivalence.

\paragraph{The cost of a fixed zero.}
Raw last-step accuracy falls to \qwenRawLast{} and \gemmaRawLast{}. Platt restores it to \qwenFitLast{} and \gemmaFitLast{}, respectively. ECE falls from \qwenRawEce{} to \qwenFitEce{} for Qwen and from \gemmaRawEce{} to \gemmaFitEce{} for Gemma. Temperature alone leaves every verdict and confidence rank unchanged. The large raw decline therefore overstates the loss in the usefulness of the final margin for classification.

Figure~\ref{fig:budget} shows why accuracy alone gives an incomplete account. Gemma's fitted PRM retains lower AURC than its ORM at every tested budget, even as their full accuracies draw closer. Qwen's fitted AURC ordering reverses between the first pass and the last checkpoint. We see no common progression toward one preferred head.

\paragraph{Uncertainty in the fitted cut.}
The same calibration traces determine which test errors move forward in the queue. A comparison that fixes the fitted map can therefore understate uncertainty about the policy that a new calibration sample would produce. We independently resample calibration problems and test problems, pairing the draws across checkpoints and heads. Each draw refits the sigmoid and rebuilds the entire confidence ranking before we measure AURC (Table~\ref{tab:joint}).

For Qwen the intervals for the fitted head difference include zero at all budgets. For Gemma the intervals favor the last step before adaptation and after one pass, but include zero at the final checkpoint. In contrast, the intervals for fitting the last-step cut lie below zero at every tested budget in both families. The evidence for moving the cut is more consistent than the evidence for preferring one supervision scheme.

\paragraph{Minimum as a control.}
At the final budget the raw minimum reaches \qwenMinAcc{} on Qwen and \gemmaMinAcc{} on Gemma. Fitted ORM wins and losses against it are \qwenMinPair{} ($p={}$\qwenMinP{}) and \gemmaMinPair{} ($p={}$\gemmaMinP{}), respectively (Table~\ref{tab:controls}). This comparison changes both the score aggregation and the calibration policy.

\paragraph{Stability and retention.}
Only Qwen PRM and Gemma ORM meet the stability criterion. The late loss ranges for ORM and PRM are \qwenOrmSpan{} and \qwenPrmSpan{} nats on Qwen, \gemmaOrmSpan{} and \gemmaPrmSpan{} on Gemma. All \checkCount{}/\checkCount{} WikiText-2 checks pass the $\guard{}$ nat limit. Changes span $\qwenRange{}$ for Qwen and $\gemmaRange{}$ for Gemma (Table~\ref{tab:retention}). The final budget compares equal exposure while the heads are at different stages of learning.
\widetable{joint}{Matched trajectories. Cuts are in logit units. The last three columns give joint \ciLevel{} percentile intervals for Platt minus raw AURC within heads and for the fitted head contrast. O denotes ORM and P denotes last-step PRM.}{\begingroup\small\setlength{\tabcolsep}{2pt}
\begin{tabular*}{\linewidth}{@{\extracolsep{\fill}}lrrrrrr@{}}\toprule
Family & Step & Cut O & Cut P & $\Delta$ ORM & $\Delta$ PRM & Fitted O minus P \\\midrule
Qwen & 0 & $1.949$ & $0.975$ & $[-0.1038,-0.0725]$ & $[-0.0296,-0.0142]$ & $[-0.0107,0.0128]$ \\
Qwen & 16 & $1.937$ & $0.981$ & $[-0.1033,-0.0725]$ & $[-0.0313,-0.0156]$ & $[-0.0102,0.0131]$ \\
Qwen & 256 & $0.505$ & $2.934$ & $[-0.0251,-0.0010]$ & $[-0.1629,-0.1296]$ & $[-0.0077,0.0176]$ \\
Gemma & 0 & $1.640$ & $3.509$ & $[-0.0596,-0.0143]$ & $[-0.1157,-0.0872]$ & $[0.0068,0.0401]$ \\
Gemma & 16 & $1.635$ & $3.504$ & $[-0.0592,-0.0149]$ & $[-0.1170,-0.0874]$ & $[0.0062,0.0391]$ \\
Gemma & 256 & $0.394$ & $3.577$ & $[-0.0277,0.0238]$ & $[-0.1848,-0.1523]$ & $[-0.0012,0.0472]$ \\
\bottomrule\end{tabular*}\endgroup
}
For each of \clusterDraws{} draws, sample normalized problems with replacement within calibration and independently within each test subset. Carry every trace of a sampled problem together and share multiplicities across budgets, families and heads. Fit on the resampled calibration data, pool the resampled test subsets, then recompute ranks and prefix errors. These intervals condition on the training trajectories. They differ from the fixed-fit intervals for the original comparison.
\widetable{controls}{Matched budgets. Minimum accuracy and retained accuracies are percentages. W/L against the minimum uses fitted ORM full verdicts. Credit compares fitted ORM with fitted last-step PRM, counting a retained correct verdict as one and every other outcome as zero.}{\begingroup\small\setlength{\tabcolsep}{2pt}
\begin{tabular*}{\linewidth}{@{\extracolsep{\fill}}lrrrrrrrr@{}}\toprule
Family & Step & Min. & vs. min. & $p$ & Credit W/L & $p$ & Sel. O & Sel. P \\\midrule
Qwen & 0 & 76.33 & 336/185 & $3.66\mathrm{e}{-}11$ & 136/125 & $0.536$ & 88.96 & 88.39 \\
Qwen & 16 & 76.50 & 334/183 & $3.06\mathrm{e}{-}11$ & 135/130 & $0.806$ & 88.75 & 88.49 \\
Qwen & 256 & 78.83 & 226/130 & $4.1\mathrm{e}{-}7$ & 112/113 & $1.00$ & 88.85 & 88.91 \\
Gemma & 0 & 71.50 & 482/174 & $2.35\mathrm{e}{-}34$ & 160/205 & $0.021$ & 89.53 & 91.88 \\
Gemma & 16 & 71.83 & 464/175 & $4.12\mathrm{e}{-}31$ & 157/198 & $0.034$ & 89.69 & 91.82 \\
Gemma & 256 & 72.79 & 384/128 & $9.95\mathrm{e}{-}31$ & 247/284 & $0.118$ & 88.44 & 90.36 \\
\bottomrule\end{tabular*}\endgroup
}
\clearpage
\subsection{Matched checkpoint measurements}
\widetable{metrics}{Pooled ProcessBench metrics. Retained accuracy uses the most confident $80\%$. The minimum uses the raw step margins. Temp denotes temperature scaling.}{\begingroup\small\setlength{\tabcolsep}{2pt}
\begin{tabular*}{\linewidth}{@{\extracolsep{\fill}}lrrrrrrr@{}}\toprule
Family & Step & Policy & Accuracy & Retained & AUROC & AURC & ECE \\\midrule
Qwen & 0 & min PRM & 0.76333 & 0.81458 & 0.88600 & 0.09599 & 0.12269 \\
Qwen & 0 & ORM Platt & 0.82625 & 0.88958 & 0.91242 & 0.05967 & 0.05657 \\
Qwen & 0 & ORM raw & 0.77250 & 0.80885 & 0.91242 & 0.15093 & 0.21332 \\
Qwen & 0 & ORM temp & 0.77250 & 0.80885 & 0.91242 & 0.15093 & 0.21636 \\
Qwen & 0 & PRM Platt & 0.82208 & 0.88385 & 0.90413 & 0.06157 & 0.04954 \\
Qwen & 0 & PRM raw & 0.82000 & 0.87187 & 0.90413 & 0.08463 & 0.08372 \\
Qwen & 0 & PRM temp & 0.82000 & 0.87187 & 0.90413 & 0.08463 & 0.08752 \\
Qwen & 16 & min PRM & 0.76500 & 0.81771 & 0.88624 & 0.09563 & 0.12396 \\
Qwen & 16 & ORM Platt & 0.82792 & 0.88750 & 0.91235 & 0.06065 & 0.05828 \\
Qwen & 16 & ORM raw & 0.77208 & 0.81042 & 0.91235 & 0.15047 & 0.21243 \\
Qwen & 16 & ORM temp & 0.77208 & 0.81042 & 0.91235 & 0.15047 & 0.21565 \\
Qwen & 16 & PRM Platt & 0.82208 & 0.88490 & 0.90419 & 0.06140 & 0.05294 \\
Qwen & 16 & PRM raw & 0.82125 & 0.86875 & 0.90419 & 0.08588 & 0.08627 \\
Qwen & 16 & PRM temp & 0.82125 & 0.86875 & 0.90419 & 0.08588 & 0.08917 \\
Qwen & 256 & min PRM & 0.78833 & 0.83385 & 0.89310 & 0.14650 & 0.16457 \\
Qwen & 256 & ORM Platt & 0.82833 & 0.88854 & 0.91126 & 0.06186 & 0.05801 \\
Qwen & 256 & ORM raw & 0.82417 & 0.87917 & 0.91126 & 0.07869 & 0.08771 \\
Qwen & 256 & ORM temp & 0.82417 & 0.87917 & 0.91126 & 0.07869 & 0.08859 \\
Qwen & 256 & PRM Platt & 0.82500 & 0.88906 & 0.90684 & 0.05928 & 0.03976 \\
Qwen & 256 & PRM raw & 0.69167 & 0.72448 & 0.90684 & 0.20728 & 0.30087 \\
Qwen & 256 & PRM temp & 0.69167 & 0.72448 & 0.90684 & 0.20728 & 0.24774 \\
Gemma & 0 & min PRM & 0.71500 & 0.74896 & 0.72475 & 0.21481 & 0.17498 \\
Gemma & 0 & ORM Platt & 0.84333 & 0.89531 & 0.92275 & 0.07506 & 0.11234 \\
Gemma & 0 & ORM raw & 0.77208 & 0.82292 & 0.92275 & 0.11794 & 0.20317 \\
Gemma & 0 & ORM temp & 0.77208 & 0.82292 & 0.92275 & 0.11794 & 0.19812 \\
Gemma & 0 & PRM Platt & 0.86750 & 0.91875 & 0.92961 & 0.05504 & 0.06313 \\
Gemma & 0 & PRM raw & 0.68792 & 0.74167 & 0.92961 & 0.15891 & 0.28650 \\
Gemma & 0 & PRM temp & 0.68792 & 0.74167 & 0.92961 & 0.15891 & 0.24265 \\
Gemma & 16 & min PRM & 0.71833 & 0.75417 & 0.72655 & 0.21412 & 0.17514 \\
Gemma & 16 & ORM Platt & 0.83875 & 0.89687 & 0.92307 & 0.07455 & 0.11201 \\
Gemma & 16 & ORM raw & 0.77458 & 0.82135 & 0.92307 & 0.11739 & 0.20167 \\
Gemma & 16 & ORM temp & 0.77458 & 0.82135 & 0.92307 & 0.11739 & 0.19789 \\
Gemma & 16 & PRM Platt & 0.86333 & 0.91823 & 0.92929 & 0.05552 & 0.06435 \\
Gemma & 16 & PRM raw & 0.68792 & 0.73802 & 0.92929 & 0.16031 & 0.28791 \\
Gemma & 16 & PRM temp & 0.68792 & 0.73802 & 0.92929 & 0.16031 & 0.24270 \\
Gemma & 256 & min PRM & 0.72792 & 0.77396 & 0.82355 & 0.16233 & 0.16154 \\
Gemma & 256 & ORM Platt & 0.83458 & 0.88438 & 0.92575 & 0.08080 & 0.13338 \\
Gemma & 256 & ORM raw & 0.81792 & 0.86979 & 0.92575 & 0.08909 & 0.14603 \\
Gemma & 256 & ORM temp & 0.81792 & 0.86979 & 0.92575 & 0.08909 & 0.15234 \\
Gemma & 256 & PRM Platt & 0.84542 & 0.90365 & 0.91780 & 0.06176 & 0.04646 \\
Gemma & 256 & PRM raw & 0.58167 & 0.61927 & 0.91780 & 0.23161 & 0.37039 \\
Gemma & 256 & PRM temp & 0.58167 & 0.61927 & 0.91780 & 0.23161 & 0.26430 \\
\bottomrule\end{tabular*}\endgroup
}
\widetable{retention}{Calibration loss and cleaned WikiText-2 perplexity (PPL) at every checkpoint. The last column is the natural logarithm of the adapted to base perplexity ratio.}{\begingroup\small\setlength{\tabcolsep}{2pt}
\begin{tabular*}{\linewidth}{@{\extracolsep{\fill}}lrrrrrr@{}}\toprule
Family & Head & Step & Cal. loss & Base PPL & PPL & $\Delta$ nats \\\midrule
Qwen & ORM & 0 & 0.42647 & 7.841 & 7.841 & $+0.00000$ \\
Qwen & ORM & 16 & 0.42490 & 7.841 & 7.838 & $-0.00037$ \\
Qwen & ORM & 48 & 0.41965 & 7.841 & 7.840 & $-0.00013$ \\
Qwen & ORM & 96 & 0.38755 & 7.841 & 7.841 & $-0.00005$ \\
Qwen & ORM & 192 & 0.30678 & 7.841 & 7.841 & $+0.00002$ \\
Qwen & ORM & 224 & 0.29196 & 7.841 & 7.842 & $+0.00015$ \\
Qwen & ORM & 256 & 0.28055 & 7.841 & 7.843 & $+0.00021$ \\
Qwen & PRM & 0 & 0.48651 & 7.841 & 7.841 & $+0.00000$ \\
Qwen & PRM & 16 & 0.48377 & 7.841 & 7.841 & $+0.00002$ \\
Qwen & PRM & 48 & 0.47092 & 7.841 & 7.840 & $-0.00010$ \\
Qwen & PRM & 96 & 0.41657 & 7.841 & 7.841 & $+0.00000$ \\
Qwen & PRM & 192 & 0.34379 & 7.841 & 7.840 & $-0.00020$ \\
Qwen & PRM & 224 & 0.34504 & 7.841 & 7.839 & $-0.00028$ \\
Qwen & PRM & 256 & 0.34557 & 7.841 & 7.841 & $-0.00004$ \\
Gemma & ORM & 0 & 0.44875 & 363.003 & 363.003 & $+0.00000$ \\
Gemma & ORM & 16 & 0.44351 & 363.003 & 344.827 & $-0.05137$ \\
Gemma & ORM & 48 & 0.44690 & 363.003 & 357.921 & $-0.01410$ \\
Gemma & ORM & 96 & 0.42646 & 363.003 & 356.932 & $-0.01687$ \\
Gemma & ORM & 192 & 0.41384 & 363.003 & 344.635 & $-0.05193$ \\
Gemma & ORM & 224 & 0.41467 & 363.003 & 352.043 & $-0.03066$ \\
Gemma & ORM & 256 & 0.41318 & 363.003 & 347.360 & $-0.04405$ \\
Gemma & PRM & 0 & 1.00995 & 363.003 & 363.003 & $+0.00000$ \\
Gemma & PRM & 16 & 1.00627 & 363.003 & 359.772 & $-0.00894$ \\
Gemma & PRM & 48 & 0.90766 & 363.003 & 351.575 & $-0.03199$ \\
Gemma & PRM & 96 & 0.66436 & 363.003 & 353.777 & $-0.02574$ \\
Gemma & PRM & 192 & 0.46455 & 363.003 & 345.685 & $-0.04888$ \\
Gemma & PRM & 224 & 0.43107 & 363.003 & 351.640 & $-0.03180$ \\
Gemma & PRM & 256 & 0.40522 & 363.003 & 347.964 & $-0.04231$ \\
\bottomrule\end{tabular*}\endgroup
}
For the trajectories we remove headings and empty lines, normalize spacing and punctuation and join prose with blank lines before tokenization. Each model uses \wikiWindows{} disjoint windows of \wikiLength{} tokens. We compare identical target masks within a family. Differences in preprocessing preclude comparing absolute perplexity to the unformatted diagnostic.
\end{document}